\RequirePackage{fix-cm}
\def\trclean{}
\documentclass{article}
\usepackage{leaplab}
\usepackage[table,x11names]{xcolor}

\usepackage[utf8]{inputenc} 
\usepackage[T1]{fontenc}    
\usepackage{url}            
\usepackage{booktabs}       
\usepackage{amsfonts}       
\usepackage{nicefrac}       
\usepackage{microtype}      
\usepackage{tabularx}   
\usepackage{enumitem}

\usepackage[utf8]{inputenc} 
\usepackage[T1]{fontenc}    
\usepackage{url}            
\usepackage{booktabs}       
\usepackage{amsfonts}       
\usepackage{nicefrac}       
\usepackage{microtype}      
\definecolor{citecolor}{HTML}{0071bc}
\definecolor{shadecolor}{HTML}{EFEFEF}
\definecolor{linkcolor}{HTML}{9A4D92}
\usepackage[colorlinks, linkcolor=linkcolor, colorlinks, anchorcolor=blue, citecolor=citecolor, pagebackref=True]{hyperref}

\usepackage{amsmath}
\usepackage{microtype}
\usepackage{graphicx}
\usepackage{booktabs} 
\usepackage{caption}
\usepackage{wrapfig}
\usepackage{float}

\usepackage{titletoc} 

\usepackage{subcaption}
\usepackage[export]{adjustbox}
\usepackage{footnote}
\usepackage{tablefootnote}
\usepackage{threeparttable}
\usepackage[capitalize,noabbrev]{cleveref}

\usepackage{tabularray}
\UseTblrLibrary{booktabs}
\usepackage{multirow}
\usepackage{multicol}
\usepackage{xspace}
\usepackage{mathrsfs}
\usepackage{pifont}
\usepackage{makecell}
\usepackage{CJK}

\usepackage{marvosym} 
\usepackage[most]{tcolorbox}

\definecolor{brand}{HTML}{000000}
\definecolor{xulabwine}{HTML}{5E3545}
\definecolor{titlebg}{HTML}{F7F2F3}

\hypersetup{citecolor=citecolor,linkcolor=linkcolor,filecolor=linkcolor,urlcolor=magenta}

\usepackage{titletoc}

\newenvironment{leapabstract}{\begin{tcolorbox}[
colback=titlebg,colframe=white,boxrule=0pt,arc=10pt,
left=16pt,right=16pt,top=12pt,bottom=12pt,width=\textwidth,
enlarge left by=0mm,before skip=10pt,after skip=10pt]}{\end{tcolorbox}}

\fancypagestyle{fancytitlepage}{\fancyhead{}\lhead{\color{brand}\Large\bfseries Xu Lab}\rhead{\color{brand}\itshape HKUST}\cfoot{}}

\usepackage{amssymb}
\usepackage{textcomp}
\usepackage{colortbl}
\usepackage{placeins}
\usepackage{wrapfig}
\providecommand{\rev}[1]{#1}
\definecolor{newdiffcolor}{HTML}{C68A00}
\ifdefined\trclean
  \DeclareRobustCommand{\trdiff}[1]{#1}
  \DeclareRobustCommand{\newdiff}[1]{#1}
  \newcommand{\trcolor}{}
\else
  \DeclareRobustCommand{\trdiff}[1]{\ifvmode\leavevmode\fi{\color{blue}#1}}
  \DeclareRobustCommand{\newdiff}[1]{\ifvmode\leavevmode\fi{\color{newdiffcolor}#1}}
  \newcommand{\trcolor}{\captionsetup{textfont={color=blue}}}
\fi

\definecolor{tabgrouptext}{HTML}{2F5D8A}
\newcommand{\colgroup}[1]{{\color{tabgrouptext}\bfseries #1}}
\newcommand{\rowgroup}[2]{\multirow{#1}{*}{\rotatebox[origin=c]{90}{\fontsize{7}{8}\selectfont #2}}}
\newcommand{\tabgrouprow}[2]{\multicolumn{#1}{@{}l}{\colgroup{#2}}\\}
\newcommand{\tabsetup}{\fontsize{10}{12}\selectfont\setlength{\tabcolsep}{5.6pt}\renewcommand{\arraystretch}{1.18}}
\newcolumntype{Y}[1]{>{\centering\arraybackslash\hsize=#1\hsize}X}
\newcolumntype{L}[1]{>{\raggedright\arraybackslash\hsize=#1\hsize}X}
\makeatletter
\g@addto@macro\appendix{\crefalias{section}{appendix}\crefalias{subsection}{appendix}}
\makeatother

\hypersetup{urlcolor=citecolor}
\renewcommand*{\backref}[1]{}\renewcommand*{\backrefalt}[4]{}

\titlecontents{section}[1.8em]{\addvspace{9pt}\bfseries}{\contentslabel{19.8pt}}{\hspace*{-19.8pt}}{\hfill\contentspage}
\titlecontents{subsection}[4.2em]{\addvspace{2pt}}{\contentslabel{2.4em}}{}{\hspace{0.6em}\titlerule*[0.6pc]{.}\contentspage}
\newcommand{\contentsgroup}[1]{\par\addvspace{18pt}\noindent{\large\bfseries #1}\par\addvspace{4pt}}

\newlength{\cvprcolumnwidth}
\newlength{\cvprtablewidth}
\newenvironment{sidefloat}[1]
  {\begin{minipage}[t]{\cvprcolumnwidth}\vspace{0pt}\captionsetup{type=#1}\centering}
  {\end{minipage}}
\newif\ifcolumnfloats \columnfloatsfalse
\let\reportfigure\figure \let\endreportfigure\endfigure
\renewenvironment{figure}[1][tbp]
  {\reportfigure[#1]\ifcolumnfloats\centering\begin{minipage}{\cvprcolumnwidth}\fi}
  {\ifcolumnfloats\end{minipage}\fi\endreportfigure}
\let\reporttable\table \let\endreporttable\endtable
\renewenvironment{table}[1][tbp]
  {\reporttable[#1]\ifcolumnfloats\centering\begin{minipage}{\cvprtablewidth}\fi}
  {\ifcolumnfloats\end{minipage}\fi\endreporttable}

\newcommand{\suggestion}[2]{%
  \begin{tcolorbox}[colback=titlebg,colframe=xulabwine,boxrule=0.6pt,arc=6pt,
    left=10pt,right=10pt,top=6pt,bottom=6pt,before skip=10pt,after skip=10pt]
  \textbf{\color{xulabwine}Suggestion~#1.}\ #2
  \end{tcolorbox}}

\newenvironment{glancebox}{\begin{tcolorbox}[
  colback=titlebg,colframe=xulabwine,boxrule=0.6pt,arc=10pt,
  left=16pt,right=16pt,top=10pt,bottom=10pt,width=\textwidth,
  before skip=4pt,after skip=10pt]
  {\large\bfseries\color{xulabwine}Suggestions at a Glance}\par\vspace{2pt}%
  \setlength{\parskip}{3pt}\fontsize{10}{12.5}\selectfont}
  {\end{tcolorbox}}
\newcommand{\glanceitem}[4]{\par\noindent
  \parbox[t]{\dimexpr\linewidth-2.4em\relax}{\hangindent=2em\hangafter=1
    \makebox[2em][l]{\textbf{#1.}}\textbf{#2:}~#3}%
  \hfill\parbox[t]{2em}{\raggedleft\hyperref[#4]{\textit{\S\ref*{#4}}}}\par}

\icmltitlerunning{Exploring Visual Representations for World--Action Models}

\begin{document}
\setlength{\headheight}{16pt}\addtolength{\topmargin}{-6pt}
\raggedbottom
\setcounter{topnumber}{1}
\widowpenalty=10000 \clubpenalty=10000 \csname @clubpenalty\endcsname=10000

\icmltitle{Exploring Visual Representations for World--Action Models}
\suppressfloats[t]

\icmlsetsymbol{corr}{$*$}
\makeatletter\sbox0{\@pa{hkust}\@pa{nju}\@pa{nottingham}\@pa{ant}}\makeatother
{\parindent=0pt \raggedright
\begin{icmlauthorlist}
\icmlauthor{Jiacheng Dong}{hkust,ant}
\icmlauthor{Lin-Zhuo Chen}{nju,ant}
\icmlauthor{Fangyi Xu}{ant}
\icmlauthor{Jiayi Zhang}{nottingham}
\icmlauthor{Yongkun Wen}{ant}
\icmlauthor{Kecheng Zheng}{ant}
\icmlauthor{Yinghao Xu}{hkust,corr}
\end{icmlauthorlist}\par}
\icmlaffiliation{ant}{Robbyant, Ant Group}
\icmlaffiliation{nju}{Nanjing University}
\icmlaffiliation{nottingham}{University of Nottingham}
\icmlaffiliation{hkust}{HKUST}
\par\vspace{2pt}{\parindent=0pt \raggedright\printAffiliations{\textsuperscript{$*$}\,Corresponding author (e-mail: justimyhxu@ust.hk).}\par}\vspace*{0.04in}

\begin{leapabstract}
\rev{In this paper, we study which visual representation a world--action model
should use as its state, the space in which it predicts how a scene evolves
and which actions to take. Specifically, we conduct a controlled study \trdiff{(VR4WAM)} that
varies only this space and trains \trdiff{more than 100 world--action models of} the same architecture from scratch. We first
compare single spaces, two reconstruction latents from video and image
generators and four representation latents from pretrained encoders, and
evaluate each in and out of domain: representation latents provide a better
state, predominantly out of domain. We then study how to couple a
representation latent with a second space, through aligning or input
couplings: the second space helps when it serves as a training target rather
than as an input, and as a target it lets the model attain the strengths of
both spaces. These findings yield a simple yet effective recipe, a
representation latent aligned to a second space by Feature Forcing. Pretrained
on about 24,000 hours of robot data, the recipe outperforms models pretrained
on either space alone \newdiff{and} achieves state-of-the-art results on RoboTwin,
RoboCasa, and\newdiff{, among memory-free policies,} RoboDojo.}

\par\medskip\noindent
{\small\textbf{Date:} \newdiff{December 2026}\\
\newdiff{\textbf{Code:}} \url{https://github.com/robbyant-research/VR4WAM}\\
\textbf{Project Page:} \url{https://robbyant-research.github.io/VR4WAM}\par}
\end{leapabstract}

\begin{glancebox}
\glanceitem{S1}{\trdiff{Measure out of domain}}{\trdiff{the action loss mainly tracks in-domain success, not generalization.}}{sec:measurements}
\glanceitem{S2}{\trdiff{Represent, don't reconstruct}}{\trdiff{representation latents make the better state.}}{sec:latents}
\glanceitem{S3}{\trdiff{Align to a second space}}{\trdiff{it helps as a training target rather than as an input.}}{sec:coupling}
\glanceitem{S4}{\trdiff{Pretrain with the recipe}}{\trdiff{the choice of state still matters after pretraining on 24,000 hours.}}{sec:transfer}
\end{glancebox}

\clearpage
\setcounter{tocdepth}{2}
{\setlength{\parskip}{0pt}\hypersetup{linkcolor=black}\tableofcontents}
\setcounter{tocdepth}{2}
\clearpage

\addtocontents{toc}{\protect\setcounter{tocdepth}{1}}
\section{Introduction}
\label{sec:introduction}

We perceive and act on a compact sense of the world, not on every pixel we
see: when we reach for a cup, we track our hand and the cup, not the grain of
the table. World--action models likewise act on an encoding of what they
see~\cite{zhu2025uwm,ye2026world,yuan2026fastwam}: they map each observation
into a state space, in which they predict how the scene evolves and which
actions to take. This space bounds what the model can perceive and act on,
which makes choosing it a central design decision.

Most world--action models inherit their state space from a pretrained video
generator~\cite{shen2025videovla,ye2026world,kim2026cosmospolicy,yuan2026fastwam}:
the latents of an autoencoder trained to reconstruct every
pixel~\cite{rombach2022ldm,wan2025}, which we call reconstruction latents.
This choice lets a world--action model be initialized from a strong video
model, whose weights already predict how scenes evolve in this space. Yet a
state built to reconstruct every pixel also retains details that do not
matter for the task, such as background and lighting. In contrast, encoders
trained to understand images, video, or 3D structure, or to align images with
language~\cite{simeoni2025dinov3,tschannen2025siglip2,murlabadia2026vjepa21,wang2026vggtomega},
offer representation latents. These latents now rival reconstruction latents
in image and video generation~\cite{zheng2025rae,guo2026vrae} and serve as
the state of world models that plan robot
actions~\cite{zhou2025dinowm,assran2025vjepa2}. Which of the two makes the
better state for a world--action model?

Recent studies have compared reconstruction and representation latents as
the state of world--action
models~\cite{wang2026openwam,fang2026lewam,jiang2026rewam}.
These studies, however, are limited in two respects. First, the evaluation
is not comprehensive: success is reported only in aggregate or within the
training distribution,
although the task-irrelevant factors encoded by reconstruction latents are
expected to matter mainly under distribution shift. Second, the state is
restricted to a single space, although encoders trained with different
objectives capture complementary information and no pretrained
representation performs best on every task~\cite{majumdar2023where};
\rev{how to combine two spaces effectively in a world--action model remains
rarely explored.}

We address these limitations with a controlled study \trdiff{(VR4WAM)} that varies only the
visual space of a world--action model. The same
architecture is trained from scratch on six visual spaces (two
reconstruction latents and four representation latents) and on pairs of
these spaces combined through five couplings in two families. \rev{Aligning
couplings use the second space only as a training target, either by aligning
hidden states with its features~\cite{yu2025repa} or by predicting it and
conditioning on the prediction~\cite{ghosh2026dinoforcing}; input couplings
also feed it to the model as an additional input~\cite{kouzelis2025boosting}.} \rev{Configurations are evaluated in and
out of domain on RoboTwin~2.0 and LIBERO, with out-of-domain success on LIBERO
broken down by perturbation category, and their learning speed is measured by
the pretraining action loss on held-out robot trajectories. Each combination
is compared with both of its constituent spaces; on RoboTwin, the primary
space is also paired with itself, so that the contribution of the second space
can be isolated. The study characterizes how the spaces and couplings differ:
representation latents provide a better state than reconstruction latents,
predominantly out of domain. With a representation latent as the primary
space, a second space is beneficial when it serves as a training target rather
than as an input, and as a target it lets the model attain the
strengths of both spaces. These findings yield a simple yet effective recipe: a
representation latent as the primary space, aligned to a second space by
Feature Forcing, which predicts the second space and conditions on the
prediction.}

In summary, our contributions are threefold:
\begin{itemize}
  \setlength{\itemsep}{0pt}
  \setlength{\parskip}{0pt}
  \item A controlled study of visual state spaces for world--action models,
    which evaluates six spaces separately in and out of domain and shows
    that representation latents generalize better than reconstruction
    latents (\Cref{sec:study-setup,sec:single-space}).
  \item A systematic comparison of five ways to combine two spaces, which
    shows that a representation latent should use a second space as a
    training target rather than as an input, and that Feature Forcing, which extends Dino
    Forcing~\cite{ghosh2026dinoforcing} to any second space, gives the
    best trade-off between generalization and cost (\Cref{sec:coupling}).
  \item A world--action model pretrained on about 24,000 hours of
    robot data following these findings, which outperforms models pretrained on either space alone, and
    achieves state-of-the-art results on
    \newdiff{RoboTwin~2.0, RoboCasa, and, among memory-free policies, RoboDojo} (\Cref{sec:transfer}).
\end{itemize}

\addtocontents{toc}{\protect\setcounter{tocdepth}{2}}
\section{Study Setup}
\label{sec:study-setup}

The visual space is the only variable in our study. We refer to each model
variant as a configuration: either a single visual space or a combination,
that is, a pair of spaces joined by one of the couplings described in
\Cref{sec:coupling}. On each benchmark, all configurations share the same
world--action model, training data, number of \trdiff{training steps}, and action objective.
Only the frozen encoder~$E$ differs between configurations; for a
combination, the second encoder and \rev{the way the model uses its space} differ
as well.

\subsection{The World--Action Model}
\label{sec:framework}

\begin{figure}[!t]
  \centering
  \includegraphics[width=\linewidth]{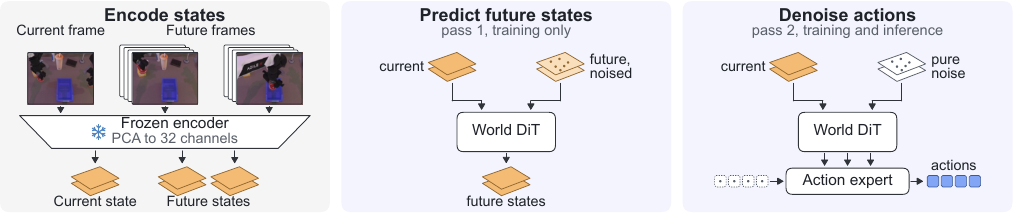}
  \caption{\textbf{The world--action model.} \trdiff{Left: a frozen encoder turns the current and future frames into
    states. Middle, in training only: the world Transformer (World DiT) denoises the future states. Right, also at
    inference: the future states are pure noise, and the action expert denoises the actions.}}
  \label{fig:model}
\end{figure}

\noindent\textbf{Visual states.} A frozen visual encoder~$E$ maps camera frames to the visual space under
study. Each training sample, which we call a window, spans 33 frames. We take
every fourth frame, $o_0,\dots,o_8$, and encode them into three states: the
current state $s_0=E(o_0)$ and two future states $s_1=E(o_{1:4})$ and
$s_2=E(o_{5:8})$. Each window also contains the 32-step action chunk~$a$ over
the same time span. Space-specific linear projections map the states into
and out of the model.

\noindent\textbf{Architecture.} Following recent mixture-of-Transformers
designs~\cite{li2026lingbotva,yuan2026fastwam}, the model consists of two
Transformers, which we call the policy backbones. The world Transformer is a
diffusion Transformer with the architecture of the Wan2.2-TI2V-5B video
generator~\cite{wan2025} (30 layers, about 5.0B parameters) and denoises
future states. The action expert (30 layers, about 1.0B parameters) denoises
actions. Both are conditioned on the language instruction and the robot's
proprioception. At every layer, action tokens attend to world tokens, but not
vice versa. To isolate the effect of the state space, we train both backbones
from scratch and keep the visual encoders and their interfaces frozen.

\noindent\textbf{Training and inference.} Both backbones are trained with flow
matching~\trdiff{\cite{lipman2023flow}}: a clean target~$x$ is noised as \mbox{$x_\sigma=(1-\sigma)x+\sigma\epsilon$},
with $\epsilon\sim\mathcal{N}(0,I)$, and the network predicts the velocity
$\epsilon-x$. \rev{As shown in \Cref{fig:model}, each} training \trdiff{step} runs two forward passes through the world
Transformer. The first pass trains the world
Transformer~$v_\theta$ to denoise the future states $\mathbf{s}=(s_1,s_2)$
given~$s_0$:
\begin{equation}
  \mathcal{L}_{\text{world}}=\mathbb{E}\,\omega(\sigma)\,\lVert v_\theta(\mathbf{s}_\sigma,\sigma\mid s_0,c)-(\epsilon-\mathbf{s})\rVert^2,
  \label{eq:world-loss}
\end{equation}
where $c$ denotes the instruction and proprioception and $\omega$ is a timestep
weight. The second pass replaces~$\mathbf{s}$ with pure
noise~$\xi$~\cite{qiu2026making}, as at inference, and trains the action
expert~$u_\phi$, which attends to the world features~$H_\theta(s_0,\xi,c)$ at
every layer, to denoise the action chunk:
\begin{equation}
  \mathcal{L}_{\text{action}}=\mathbb{E}\,\omega(\tau)\,\lVert u_\phi(a_\tau,\tau\mid H_\theta\trdiff{,c})-(\epsilon'-a)\rVert^2,
  \label{eq:action-loss}
\end{equation}
where $a_\tau=(1-\tau)a+\tau\epsilon'$\trdiff{, $\epsilon'\sim\mathcal{N}(0,I)$, and both squared norms are averaged over all elements}. Training minimizes $\mathcal{L}_{\text{world}}+\mathcal{L}_{\text{action}}$;
the couplings of \Cref{sec:coupling} add their own terms. The action expert never
sees the true future states: it conditions on world features~$H_\theta$ that
both losses train, so the model acts as an implicit inverse dynamics
model~\cite{hu2025vpp,guo2026vpp2}. At inference, the action expert denoises
the action chunk in ten steps from a single pass of the world Transformer, and
no future state is decoded into images.

\subsection{Visual Spaces}

We compare the reconstruction latents of two generators with the
representation latents of four pretrained encoders. The reconstruction
latents are those of the Wan~VAE of the Wan2.2 video
generator~\cite{wan2025} and of the autoencoder of the FLUX.2 image generator
(FLUX.2~AE)~\cite{bfl2025flux2}. The representation encoders cover four types
of pretraining: image (DINOv3~\cite{simeoni2025dinov3}), language--image
(SigLIP~2~\cite{tschannen2025siglip2}), video
(\mbox{V-JEPA}~2.1~\cite{murlabadia2026vjepa21}), and geometry
(\mbox{VGGT-$\Omega$}~\cite{wang2026vggtomega}). The features of each
representation encoder are projected to 32 channels by a frozen PCA, and the
reconstruction latents are used in their native form (\Cref{sec:interfaces}).

\subsection{Benchmarks}
\label{sec:data}
\label{sec:setup}

\noindent\textbf{Training.} On LIBERO~\cite{liu2023libero}, we train on its four task suites. On
RoboTwin~2.0~\cite{chen2026robotwin2}, we train on clean demonstrations of 50
tasks. On each benchmark, every configuration is trained from scratch with a
global batch size of 128, for 43,400 \trdiff{steps} on LIBERO and 30,000 on RoboTwin \trdiff{(\Cref{tab:training-settings})}.

\noindent\textbf{Evaluation.} We evaluate the LIBERO and RoboTwin policies in closed loop, both in domain
and out of domain. In domain, LIBERO policies are evaluated on the original
tasks and RoboTwin policies in clean scenes (clean-to-clean, C2C). Out of
domain, LIBERO policies are evaluated on LIBERO-Plus~\cite{fei2026liberoplus},
which perturbs the tasks in seven categories, and RoboTwin policies in
domain-randomized scenes (clean-to-randomized,
C2R~\cite{wang2026openwam,yuan2026qwenrobotmanip}\trdiff{; examples in Appendix~\ref{app:model-training}}).
Each policy is evaluated
at its final checkpoint: 50 trials of each of the 40 original LIBERO tasks, one
trial of each of the 10,030 LIBERO-Plus tasks, and 100 episodes of each of the
50 RoboTwin tasks per condition.

\setcounter{topnumber}{2}
\renewcommand{\topfraction}{0.75}
\section{Which Visual Space Makes a Good State?}
\label{sec:single-space}

\rev{Most world--action models use the latent space of the video generator from
which they are initialized as their state.} Is such a reconstruction latent a
good state for a model trained from scratch, or do representation latents serve
it better?
\rev{Before comparing the spaces, we establish how to measure learning speed
(\Cref{sec:measurements}) and how each space is converted into states
(\Cref{sec:interfaces}); we then compare the spaces
(\Cref{sec:latents}).}

\subsection{What the Loss Measures}
\label{sec:measurements}

\begin{figure}[!t]
  \centering
  \includegraphics[width=\linewidth]{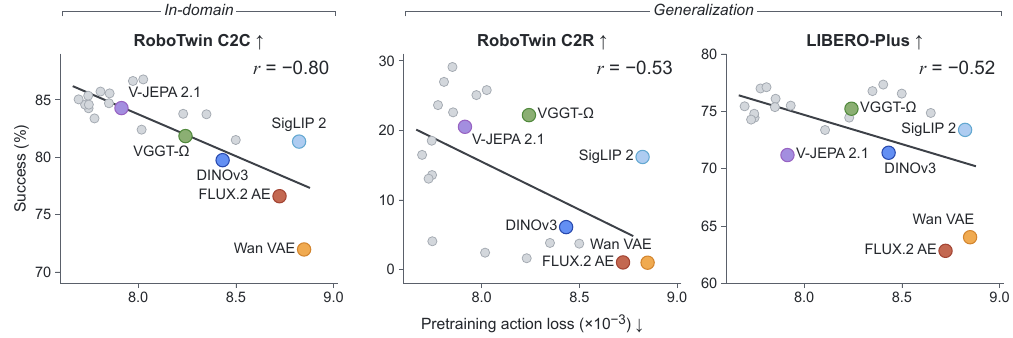}
  \caption{\textbf{The pretraining action loss mainly tracks in-domain success.}
    \trdiff{Success of each configuration's RoboTwin or \mbox{LIBERO-Plus} policy against the pretraining action loss
    of its AgiBot policy, for six single spaces and 15 flow-matching-only combinations trained from scratch;
    RoboTwin and \mbox{LIBERO-Plus} share 11 of the combinations. Colored points: single spaces; gray points:
    combinations~$A+B$. \newdiff{Line: least-squares fit;} $r$: Pearson
    correlation.}}
  \label{fig:measurement-validity}
\end{figure}

\rev{Closed-loop success is our main measure, but it requires rollouts in a
simulator or on a robot, and we measure it only at the end of training. To
compare how fast spaces learn on real-robot data, we need a second measure.}

\rev{We use the action loss on held-out robot data. Every configuration is also
trained on a 100-task subset of AgiBot World-Beta~\cite{agibot2025world}
(hereafter AgiBot), a real-robot dataset. The subset covers about 850
hours, is small enough to train every configuration, and serves as a proxy for
pretraining data. Validation trajectories of each task are held out, and each
policy is trained for 40,000 \trdiff{steps} with the same batch size. Instead of
evaluating the AgiBot policies in closed loop, we compute the action
flow-matching loss on the held-out trajectories, averaged over the 30k, 35k,
and 40k checkpoints, and refer to it as the pretraining action loss.}

\noindent\rev{\textbf{The loss mainly tracks in-domain success.} To determine
what the loss reflects, we compare it with RoboTwin \trdiff{and LIBERO-Plus}
success in \Cref{fig:measurement-validity}, over 21 configurations \trdiff{on
each benchmark}: the six single spaces and \trdiff{two-space} combinations from
\Cref{sec:coupling} \trdiff{that use no} alignment supervision, \trdiff{which we
refer to} as flow-matching-only configurations. Across them, the loss correlates
strongly with in-domain success ($r=-0.80$ in clean scenes) and more weakly with
out-of-domain success ($r=-0.53$ in randomized scenes \trdiff{and $-0.52$ on LIBERO-Plus}). FLUX.2~AE and
SigLIP~2 differ by only 1\% in loss but succeed in 1\% and 16\%
of randomized episodes. The loss is computed on held-out trajectories from the
same distribution as the training data. Like in-domain success, it therefore
reflects how well a policy fits that distribution, but not how robust the
policy is to a distribution shift.}

\rev{Accordingly, we judge generalization by out-of-domain success throughout,
and use the loss only for in-distribution comparisons: between interfaces
(\Cref{sec:interfaces}), between hyperparameter settings of a coupling
(\Cref{sec:coupling}), and between spaces in learning speed. }

\suggestion{1}{\trdiff{\textbf{Measure out of domain:} the action loss mainly tracks in-domain success, not generalization.}}

\subsection{From Encoder Features to States}
\label{sec:interfaces}

\begin{figure}[!t]
  \centering
  \includegraphics[width=\linewidth]{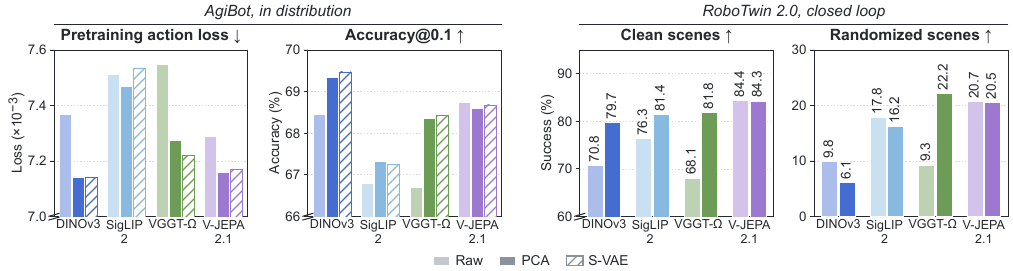}
  \caption{\textbf{PCA works as well as learned compression.}
    \trdiff{Left:} \newdiff{pretraining} action loss and Accuracy@0.1 on AgiBot for the four representation encoders, read out as raw features, a 32-channel PCA, or a learned 32-channel S-VAE.
    \trdiff{Right: RoboTwin~2.0 success in clean and randomized scenes for raw features and PCA.}}
    \label{fig:interface-comparison}
\end{figure}

\rev{We project the features of each representation encoder to 32 channels
with PCA. The projection is fitted on the training data and then frozen; the
RoboTwin policies reuse the projection fitted on AgiBot, so no RoboTwin image
is used in the fit. We prefer PCA to a learned compressor such as an
S-VAE~\cite{zhang2026both,nilaksh2026reconstruction}, because a learned
compressor adds its own design and training choices and may compress some
encoders better than others.}

\noindent\rev{\textbf{PCA works as well as learned compression.} We compared
PCA with the raw features and with a learned 32-channel S-VAE in pilot
experiments on AgiBot, using policies initialized from scratch. Since the interface affects how well a
policy fits its training data, we compare the three by in-distribution
measures: the pretraining action loss and Accuracy@0.1~\cite{dyna2026dyna2},
the fraction of predicted action steps in which every action dimension, scaled
to $[-1,1]$, lies within 0.1 of the recorded action. As \Cref{fig:interface-comparison} shows, PCA
performs as well as the S-VAE on both measures.}
\trdiff{To test whether the projection costs closed-loop success, we also compare PCA with the raw features on
RoboTwin (\Cref{fig:interface-comparison}, right). In clean scenes, PCA matches or exceeds the raw features of
every encoder. Under randomization, it stays within four points of them, except for \mbox{VGGT-$\Omega$}, where
it succeeds 13 points more often.}

\rev{For a fair comparison, all spaces share the same temporal and spatial
compression: each state covers the same frames and is mapped onto the same
grid of tokens. For Wan~VAE and FLUX.2~AE, we use the native latents, as existing
world--action models do. Their tokens therefore carry six and four times as
many channels as those of the PCA-projected representation latents. We compare
the spaces in the form in which they are used rather than at matched width;
Appendix~\ref{app:visual-profiles} lists each encoder's resolution, cameras,
and frames.}

\subsection{Reconstruction versus Representation Latents}
\label{sec:latents}

\begin{figure*}[!t]
  \centering
  \includegraphics[width=\linewidth]{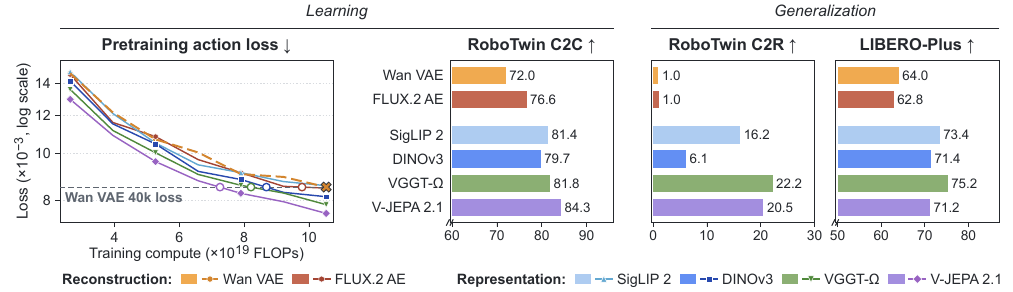}
  \caption{\textbf{Every representation latent succeeds more often than both
    reconstruction latents, most of all out of domain.}
    Left: AgiBot pretraining action loss against training compute (frozen encoders excluded); open circles mark where \newdiff{a} space reaches the loss of Wan~VAE at 40k \trdiff{steps} ($\times$). Right: RoboTwin success \trdiff{(\%)} in clean (C2C) and randomized (C2R) scenes, and LIBERO-Plus success \trdiff{(\%)}.}
  \label{fig:single-space-overview}
\end{figure*}

\begin{table}[!t]
  \centering
  \caption{\textbf{Representation latents generalize better than
  reconstruction latents.} Out-of-domain LIBERO-Plus success (\%) by perturbation category
  and overall, and in-domain success on the original LIBERO tasks. Categories: camera viewpoint,
  sensor noise, background, lighting, robot initial state, object layout, and language instruction.
  Bold: best per column.}
  \label{tab:single-space-libero}
  \tabsetup
  \begin{tabular}{@{}llccccccccc@{}}
    \toprule
    & & \multicolumn{8}{c}{\colgroup{LIBERO-Plus, out of domain}} & \colgroup{LIBERO} \\
    \cmidrule(lr){3-10}\cmidrule(l){11-11}
    & Space & Camera & Noise & Background & Light & Robot & Layout & Language
      & Overall & Original \\
    \midrule
    \rowgroup{2}{Recon.} & Wan VAE & 44.7 & 72.1 & 22.9 & 84.1 & \textbf{74.1} & 72.7 & 70.9 & 64.0 & 94.5 \\
    & FLUX.2 AE & 55.6 & 69.0 & 29.0 & 88.7 & 50.2 & 70.4 & 73.7 & 62.8 & 95.2 \\
    \midrule
    \rowgroup{4}{Represent.} & SigLIP~2 & 46.7 & 84.1 & \textbf{88.1} & \textbf{98.1} & 47.8 & 77.4 & 83.1 & 73.4 & 97.9 \\
    & DINOv3 & \textbf{68.0} & 82.3 & 56.8 & 93.0 & 44.3 & 75.8 & 80.5 & 71.4 & 97.2 \\
    & VGGT-$\Omega$ & 64.9 & \textbf{84.6} & 84.6 & 89.6 & 44.5 & \textbf{80.1} & \textbf{85.1} & \textbf{75.2} & 97.8 \\
    & V-JEPA~2.1 & 55.7 & 84.4 & 54.6 & 97.0 & 48.4 & 77.8 & 82.4 & 71.2 & \textbf{98.0} \\
    \bottomrule
  \end{tabular}

\end{table}

\noindent\rev{\textbf{Representation latents generalize better.} In domain and
out of domain, every representation latent succeeds more often than both
reconstruction latents, and the gap widens out of domain, as shown in
\Cref{fig:single-space-overview} and \Cref{tab:single-space-libero}. In
RoboTwin's randomized scenes, the reconstruction latents retain almost none of
their clean-scene success, whereas every representation latent retains part
of its own. This gap is not due to the larger width of the native
reconstruction latents: projected by PCA to 32 channels, Wan~VAE and FLUX.2~AE
still succeed in only 1.4\% and 1.9\% of randomized episodes, as
reported in \Cref{tab:matched-width}. On LIBERO-Plus, even the weakest representation
latent outperforms both reconstruction latents by \newdiff{more than} \trdiff{seven} points. Consistent with findings in image generation, multimodal
pretraining, and robotic world
models~\cite{zheng2025rae,tong2026beyond,nilaksh2026reconstruction}, a
world--action model trained from scratch therefore does not need the latents
of a video generator as its state.}

\rev{\Cref{tab:single-space-libero} breaks the gap down by perturbation. The
gap is largest under \trdiff{changes of background and sensor noise}, and
smaller under changes of \trdiff{lighting,} camera viewpoint, object layout, and language; under
changes of the robot's initial state, Wan~VAE succeeds more often than every
representation latent. We attribute the gaps to the reconstruction
objective: to \trdiff{reproduce} the image, a reconstruction latent must encode
\trdiff{background and noise}, so changes in these factors alter its state
even though the task is unchanged.}

\noindent\rev{\textbf{Most representation latents also learn faster.} The left
of \Cref{fig:single-space-overview} shows that \mbox{V-JEPA}~2.1,
\mbox{VGGT-$\Omega$}, and DINOv3 reach the loss of Wan~VAE at 40,000 \trdiff{steps}
\trdiff{with less training compute}. \mbox{V-JEPA}~2.1 needs \trdiff{only 69\% of Wan~VAE's compute} and thus learns
1.45 times as fast; \mbox{VGGT-$\Omega$} and DINOv3 learn 1.28 and
1.21 times as fast, and SigLIP~2 about as fast as the reconstruction latents.
Learning speed does not predict generalization, however: on LIBERO-Plus,
\mbox{V-JEPA}~2.1, the fastest space, ranks fourth of six, whereas SigLIP~2,
the slowest representation latent, ranks second. This is consistent with the
loss reflecting in-domain rather than out-of-domain success
(\Cref{sec:measurements}).}

\noindent\rev{\textbf{We recommend \mbox{V-JEPA}~2.1.} As \Cref{fig:single-space-overview} shows, it learns
fastest, succeeds most often in RoboTwin's clean scenes, and second most often
in its randomized scenes, behind only \mbox{VGGT-$\Omega$}, whose \trdiff{more expensive} encoder
slows each policy call from 427 to 550~ms \trdiff{(Appendix~\ref{app:speed-latency})}.
\Cref{tab:single-space-libero} shows that \newdiff{\mbox{V-JEPA}~2.1} is weaker on LIBERO-Plus. Because learning speed matters most when
training is costly, as in pretraining at scale,
\Cref{sec:coupling,sec:transfer} build on \mbox{V-JEPA}~2.1.}

\suggestion{2}{\trdiff{\textbf{Represent, don't reconstruct:} representation latents make the better state.}}

\section{\texorpdfstring{\rev{How Should Two Visual Spaces Be Coupled?}}{How Should Two Visual Spaces Be Coupled?}}
\label{sec:coupling}

Representation latents make the better state, yet no single space is best in
every condition. \rev{As \Cref{tab:single-space-libero} shows, the} recommended space, \mbox{V-JEPA}~2.1, trails far behind the best
spaces when the background or the camera viewpoint changes, and even a
reconstruction latent, Wan~VAE, outperforms it when the robot's initial state
changes. \rev{We therefore study how to couple \mbox{V-JEPA}~2.1 with a second
visual space so that the model benefits from both.}

\subsection{\texorpdfstring{\rev{Coupling Setup}}{Coupling Setup}}

\begin{figure*}[!t]
  \centering
  \includegraphics[width=\linewidth]{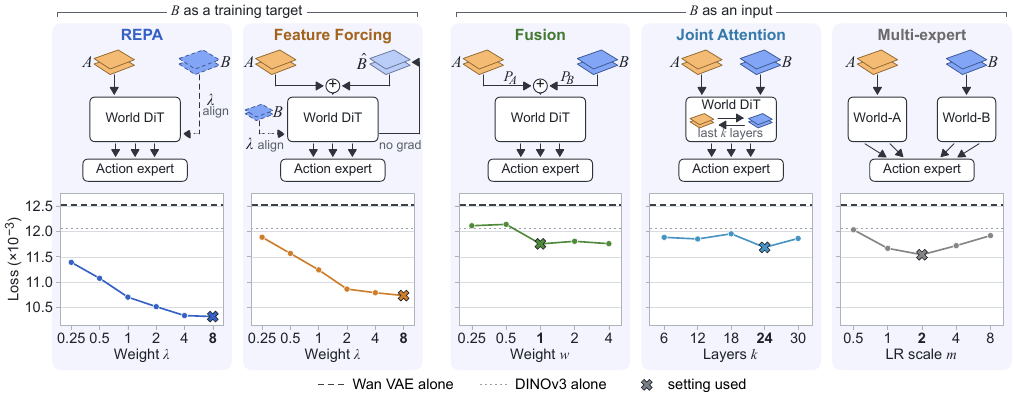}
  \caption{\textbf{The five couplings and their tuning.}
    Top: \rev{how the model of the primary space~$A$ uses the second space~$B$} (dashed: training only\trdiff{; $P_A, P_B$: projections}). Bottom: pretraining action loss of Wan~VAE~($A$) with DINOv3~($B$) \rev{in 20,000-\trdiff{step} runs} at each hyperparameter setting; $\times$: the setting used for every pair.}
  \label{fig:coupling}
\end{figure*}

The couplings differ in \rev{how the model of the primary space~$A$ uses the
second space~$B$}, and fall into two families, \rev{as illustrated \newdiff{at} the top
of \Cref{fig:coupling}}.

\noindent\textbf{Aligning couplings.} \rev{These use $B$ only as a training target: the
world Transformer learns to predict the future features of~$B$, and
$B$'s encoder does not run at inference. REPA~\cite{yu2025repa,qiu2026making}
aligns the world Transformer's hidden states with these features. Feature
Forcing, which extends Dino Forcing~\cite{ghosh2026dinoforcing} to any second
space, also lets the model condition on its own prediction of~$B$. An extra forward pass without
gradients predicts the future features,~$\hat{B}$, and the main pass adds
$\hat{B}$ to $A$'s future tokens.}

\trdiff{Let $b_i$ be the target future state of~$B$ at future token~$i$ (its 32 PCA channels or 192 Wan~VAE latent values), and $h_i$ the world Transformer's
last-layer hidden state there. REPA adds $\lambda\mathcal{L}_{\text{align}}$, computed in the second pass
of \Cref{sec:framework}, to the training objective, with
$\mathcal{L}_{\text{align}} = -\frac{1}{|F|}\sum_{i\in F}\cos\big(g(h_i),\, b_i\big)$ over the future
tokens~$F$ and a small projector~$g$. Feature Forcing also feeds back into the world Transformer the
prediction $\hat{b}_i = g(h^{0}_i)$, with $h^{0}_i$ the last-layer hidden state of the extra pass, which
runs on~$x_i$ alone (without the added term):
\begin{equation}
  \tilde{x}_i = x_i + W\,\mathrm{sg}(\hat{b}_i),
  \label{eq:feature-forcing}
\end{equation}
where $x_i$ is the embedding of $A$'s future token, $\mathrm{sg}$ stops the gradient, and $W$ is a
bias-free linear map; a small share of training
samples receives zeros or the true~$b_i$ instead (Appendix~\ref{app:feature-forcing}). In training, both
passes of \Cref{sec:framework} take such an input, each from its own extra pass, and each is aligned to~$b_i$ with weight
$\lambda/2$. At inference, one extra pass on the current frame and a pure-noise future gives
$\hat{b}_i$, so no encoder of~$B$ runs.}

\noindent\textbf{\rev{Input couplings.}} \rev{These use $B$ as both an input and a
target: the model takes $B$'s current state and predicts $B$'s future states,
so $B$'s encoder runs at inference. Fusion adds $B$'s tokens to $A$'s, and
Joint Attention lets the two token sequences attend to each other in the last
world layers, both adapting ReDi~\cite{kouzelis2025boosting}. Multi-expert
gives $B$ a world Transformer of its own, and the action expert attends to
both.}

\noindent\textbf{\rev{Hyperparameters.}} \rev{Each coupling has one hyperparameter. The
aligning couplings weight their alignment loss by~$\lambda$; Fusion weights the
world losses of $A$ and $B$ by~$w$, Joint Attention attends jointly in the
last~$k$ world layers, and Multi-expert scales the learning rate of $B$'s world
Transformer by~$m$. For a fair comparison, we select each hyperparameter once,
by the pretraining action loss of Wan~VAE coupled with DINOv3, and reuse it for
every pair in the following experiments. The bottom of
\Cref{fig:coupling} shows the loss at each setting, and
Appendix~\ref{app:couplings} gives the details.}

\noindent\textbf{\rev{Pairs.}} \rev{On RoboTwin, $A$ is the recommended space, \mbox{V-JEPA}~2.1, and
$B$ is Wan~VAE, DINOv3, SigLIP~2, \mbox{VGGT-$\Omega$}, or \mbox{V-JEPA}~2.1
itself; this self-pair separates what a coupling adds on its own from what a
different second space adds.}

\subsection{\texorpdfstring{\rev{Aligning versus Input Couplings}}{Aligning versus Input Couplings}}
\label{sec:aligning-vs-input}

\begin{figure*}[!t]
  \centering
  \includegraphics[width=\linewidth]{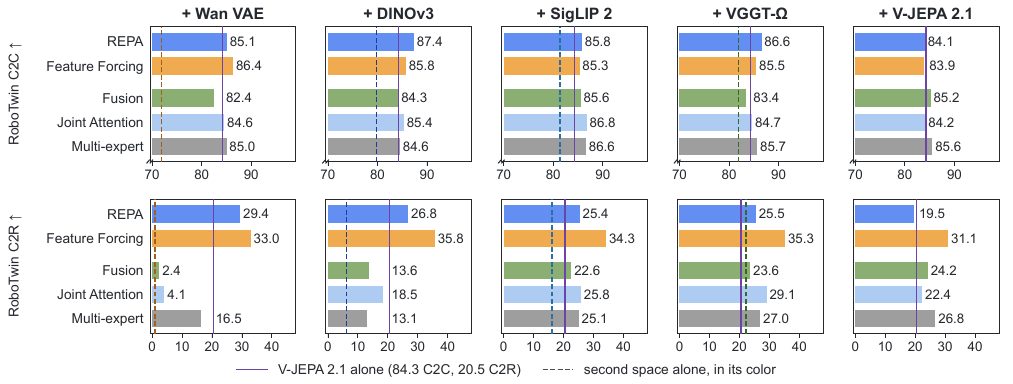}
  \caption{\textbf{Two spaces can generalize better than either alone; Feature Forcing
    generalizes best.} RoboTwin success \trdiff{(\%)} of \mbox{V-JEPA}~2.1 coupled with each second
    space and with itself; the aligning couplings are \trdiff{the top two \newdiff{bars of each panel}}.}
  \label{fig:coupling-success}
\end{figure*}

\noindent\rev{\textbf{In domain, the couplings differ little.} As
\Cref{fig:coupling-success} shows, every coupling succeeds in 82.4\% to 87.4\%
of in-domain episodes, within about three points of \mbox{V-JEPA}~2.1 alone
(84.3\%). None is pulled down by a weak second space: even with Wan~VAE, which
alone succeeds in only 72.0\%, every coupling stays above 82\%. The two
families separate only out of domain.}

\begin{figure}[!t]
  \noindent\begin{minipage}[b]{\cvprcolumnwidth}
    \centering
  \fontsize{7}{9}\selectfont\setlength{\tabcolsep}{1pt}\renewcommand{\arraystretch}{1.15}
  \begin{tabular*}{\linewidth}[b]{@{\extracolsep{\fill}}lcccccccc@{}}
    \toprule
    & \multicolumn{8}{c}{\colgroup{LIBERO-Plus, out of domain}} \\
    \cmidrule(l){2-9}
    & Cam. & Noise & Bg. & Light & Robot & Layout & Lang. & Overall \\
    \midrule
    Wan~VAE & 44.7 & 72.1 & 22.9 & 84.1 & \textbf{74.1} & 72.7 & 70.9 & 64.0 \\
    \mbox{V-JEPA}~2.1 & \textbf{55.7} & 84.4 & 54.6 & 97.0 & 48.4 & 77.8 & 82.4 & 71.2 \\
    \midrule
    REPA & 46.5 & 85.3 & 69.0 & \textbf{98.1} & 72.6 & \textbf{79.9} & 84.5 & 75.9 \\
    Feature Forcing & 48.3 & \textbf{88.4} & \textbf{73.9} & 97.0 & 73.7 & 79.5 & \textbf{84.8} & \textbf{77.3} \\
    \bottomrule
  \end{tabular*}

  \end{minipage}\hfill
  \begin{minipage}[b]{\cvprcolumnwidth}
    \includegraphics[width=\linewidth]{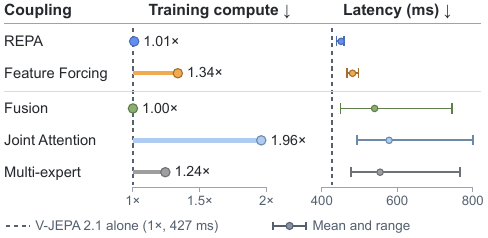}
  \end{minipage}\par
  \noindent\begin{sidefloat}{table}
    \captionsetup{position=bottom}
    \caption{\textbf{Aligned to Wan~VAE \newdiff{by Feature Forcing}, \mbox{V-JEPA}~2.1 \trdiff{matches or exceeds both spaces in
    six of seven categories}.} LIBERO-Plus success (\%) as in \Cref{tab:single-space-libero},
    with \mbox{V-JEPA}~2.1 ($A$) aligned to Wan~VAE ($B$) by REPA or Feature
    Forcing. Bold: best per column.}
    \label{tab:coupling-complement}
  \end{sidefloat}\hfill
  \begin{sidefloat}{figure}
    \captionsetup{position=bottom}
    \caption{\textbf{What the couplings cost.} Training compute is
      relative to a single space, without the frozen encoders. Latency is measured on
      one RTX 5880 Ada GPU with the encoders and averaged over four pairs with
      \mbox{V-JEPA}~2.1; whiskers show the range.}
    \label{fig:coupling-cost}
  \end{sidefloat}
\end{figure}

\noindent\rev{\textbf{Out of domain, aligning couplings improve on both
spaces.} With every second space, REPA and Feature Forcing succeed in 25.4\%
to 35.8\% of out-of-domain episodes, above \mbox{V-JEPA}~2.1 alone (20.5\%),
even with Wan~VAE, which alone succeeds in only 1.0\%. The self-pair shows
where this gain comes from. Paired with itself, \mbox{V-JEPA}~2.1 gains
nothing under REPA, so REPA's gain comes from the second space. Under Feature
Forcing, it already gains 10.6 points, so predicting a space and conditioning
on the prediction helps by itself, and a different second space adds 1.9 to
4.7 points more. LIBERO-Plus, which changes one factor at a time, shows that
the gain covers the strengths of both spaces. Comparing
\Cref{tab:coupling-complement} with \Cref{tab:single-space-libero},
\mbox{V-JEPA}~2.1 aligned to Wan~VAE by Feature Forcing \trdiff{matches} Wan~VAE where
Wan~VAE is the stronger space, with \trdiff{73.7\% against 74.1\%} under initial-state
changes\trdiff{, where \mbox{V-JEPA}~2.1 alone succeeds in only 48.4\%}, improves on itself where it is stronger, with \trdiff{73.9\% against
54.6\%} under background changes, and \trdiff{exceeds both spaces overall}.}

\noindent\rev{\textbf{Out of domain, input couplings follow the second
space.} Because they read $B$ at inference, their success rises and falls
with that of $B$ alone: averaged over the three input couplings, it grows from
7.7\% with Wan~VAE, which alone succeeds in 1.0\%, to 26.6\% with
\mbox{VGGT-$\Omega$}, which alone succeeds in 22.2\%. A weak second space
therefore pulls them down: with Wan~VAE, Fusion and Joint Attention fall to
2.4\% and 4.1\%, far below \mbox{V-JEPA}~2.1 alone. Where they do improve on
\mbox{V-JEPA}~2.1, the gain comes mostly from the coupling itself: paired with
itself, \mbox{V-JEPA}~2.1 already gains 1.9 to 6.3 points, and a different
second space adds at most 0.2 points under Fusion and Multi-expert; only Joint
Attention gains with SigLIP~2 or \mbox{VGGT-$\Omega$}. The weak second space
that did no harm in domain thus passes its failures to the policy out of
domain.}

\noindent\rev{\textbf{We recommend Feature Forcing.} It succeeds most often out
of domain in every pair, improves on \mbox{V-JEPA}~2.1 alone with every second
space, and on LIBERO-Plus slightly exceeds REPA, with \trdiff{77.3\% against 75.9\%}.
It also needs only the primary encoder at inference. The input couplings run
both encoders, so a slow second encoder slows every policy call: as
\Cref{fig:coupling-cost} shows, with \mbox{VGGT-$\Omega$} a call takes more
than one and a half times as long as under the aligning couplings \trdiff{(\Cref{tab:coupling-robotwin})}. Feature
Forcing costs a third more training compute and one extra forward pass of the
world Transformer \trdiff{at inference}, while REPA adds almost no compute and suits a tighter
budget.}

\suggestion{3}{\trdiff{\textbf{Align to a second space:} it helps as a training target rather than as an input. \newdiff{We recommend Feature Forcing;} REPA adds almost no compute and suits tight budgets.}}

\section{\texorpdfstring{\rev{Pretraining at Scale}}{Pretraining at Scale}}
\label{sec:transfer}

\rev{In \Cref{sec:single-space,sec:coupling}, every model is trained on a single benchmark.}
A pretrained world--action model, however, carries its state space into every
task it is later adapted to. \rev{We therefore pretrain at scale with the
recipe derived from our study, compare the result with \newdiff{prior methods}, and
ask whether our findings still hold.} We pretrain three
models: one on Wan~VAE, the space most world--action models inherit; one on
\mbox{V-JEPA}~2.1; and one that couples the two by Feature Forcing, with
\mbox{V-JEPA}~2.1 as the primary space. \trdiff{Since both of its spaces are also pretrained alone, we can
test whether coupling still attains the strengths of both, as it does from
scratch (\Cref{tab:coupling-complement}).}

\subsection{Pretraining and Fine-Tuning}
\begin{figure}[!t]
  \centering
  \includegraphics[width=\linewidth]{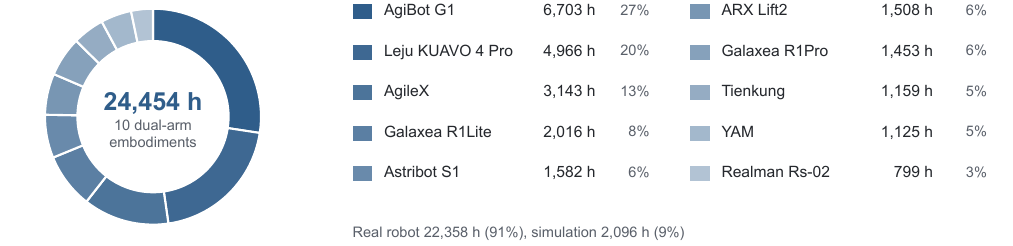}
  \caption{\trdiff{\textbf{Pretraining data: about 24,000 hours from ten dual-arm embodiments.}}}
  \label{fig:pretraining-data}
\end{figure}

\noindent\textbf{Pretraining.} \rev{\trdiff{As \Cref{fig:pretraining-data} shows, the} pretraining data cover about 24,000 hours of
bimanual manipulation from ten dual-arm robot embodiments, mostly collected by
teleoperation on real robots. RoboTwin~2.0, LIBERO,
RoboCasa~\cite{nasiriany2024robocasa}, and RoboDojo~\cite{chen2026robodojo}
are absent from them. \trdiff{A unified relative end-effector action space serves
all ten embodiments.} The three models share the architecture of
\Cref{sec:framework} and are trained from scratch with frozen visual encoders,
on the same data for \newdiff{500,000 steps}\trdiff{, with
\mbox{V-JEPA}~2.1's PCA refitted on the pretraining data and Feature Forcing at
$\lambda=8$ (Appendix~\ref{app:pretraining})}.}

\begin{figure}[!t]
  \centering
  \includegraphics[width=\linewidth]{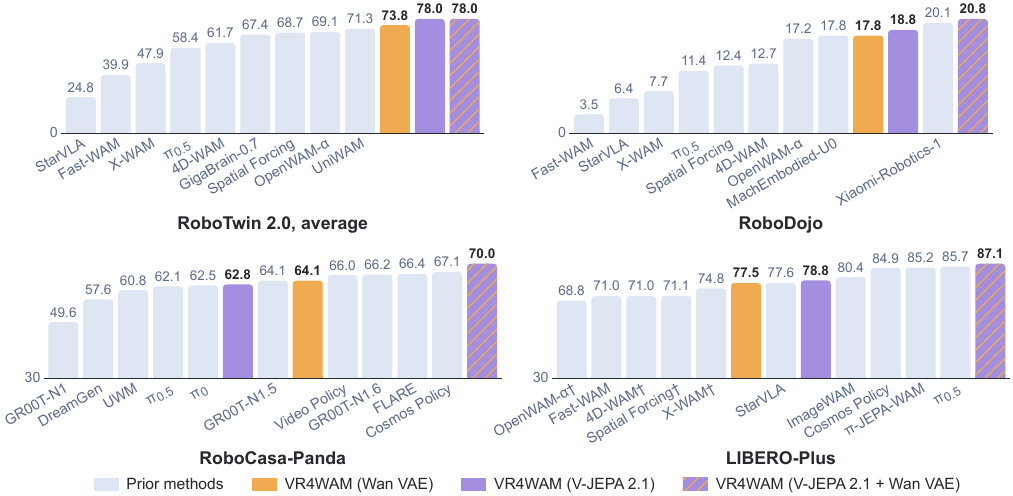}
  \caption{\textbf{\newdiff{Representation latents retain their out-of-domain advantage after pretraining}, and coupling by Feature
    Forcing still helps.} \trdiff{Fine-tuning success (\%); on RoboDojo, the leaderboard's overall score \newdiff{among memory-free policies}.
    $\dagger$: with the released LIBERO-Plus instructions (Appendix~\ref{app:released-instructions}).}}
  \label{fig:pretraining-sota}
\end{figure}

\noindent\textbf{Fine-tuning and evaluation.} \rev{Each model is fine-tuned on
RoboTwin~2.0, LIBERO, RoboCasa, and RoboDojo, the last following
OpenWAM~\cite{wang2026openwam}. It is evaluated in RoboTwin's clean and
randomized scenes, on LIBERO-Plus, on
\newdiff{RoboCasa-Panda (the 24 single-arm kitchen tasks of RoboCasa,} under the protocol of Cosmos Policy~\cite{kim2026cosmospolicy}\newdiff{; hereafter RoboCasa), and}
on 54 RoboDojo tasks\newdiff{. After task-specific fine-tuning, it is also evaluated on two dual-arm real-robot platforms: a Franka Research~3 setup, absent
from the pretraining data, and an ARX~X5 setup}.} \trdiff{\Cref{fig:pretraining-sota} compares
our models with Video Policy~\cite{liang2025videopolicy}, Cosmos
Policy~\cite{kim2026cosmospolicy}, Spatial Forcing~\cite{li2026spatialforcing},
$\pi_0$~\cite{black2024pi0}, $\pi_{0.5}$~\cite{black2025pi05},
GR00T-N1~\cite{bjorck2025gr00tn1}, GR00T-N1.5~\cite{nvidia2025gr00tn15}, \newdiff{GR00T-N1.6~\cite{nvidia2025gr00tn16},}
FLARE~\cite{zheng2025flare}, UWM~\cite{zhu2025uwm}, DreamGen~\cite{jang2025dreamgen},
StarVLA~\cite{starvla2026}, Fast-WAM~\cite{yuan2026fastwam},
X-WAM~\cite{guo2026xwam}, 4D-WAM~\cite{yang2026fourdwam},
OpenWAM-$\alpha$~\cite{wang2026openwam}, \newdiff{GigaBrain-0.7~\cite{gigabrain2026gigabrain07},
UniWAM~\cite{song2026uniwam}, ImageWAM~\cite{zhang2026imagewam},
$\pi$-JEPA-WAM~\cite{lin2026jepawam}, MachEmbodied-U0~\cite{wen2026machembodied},
and Xiaomi-Robotics-1~\cite{xiaomi2026robotics1}}. \newdiff{On RoboCasa, our models} train on 50
demonstrations per task, against 300 or 1,000 for most \newdiff{of these policies}.
\newdiff{On RoboDojo, whose score includes a memory dimension, we compare with memory-free policies,
those that, like ours, act on the current RGB observation without a memory of earlier ones.
Appendix~\ref{app:pretraining} gives the sources and protocols.}}

\begin{figure}[!t]
  \centering
  \includegraphics[width=\linewidth]{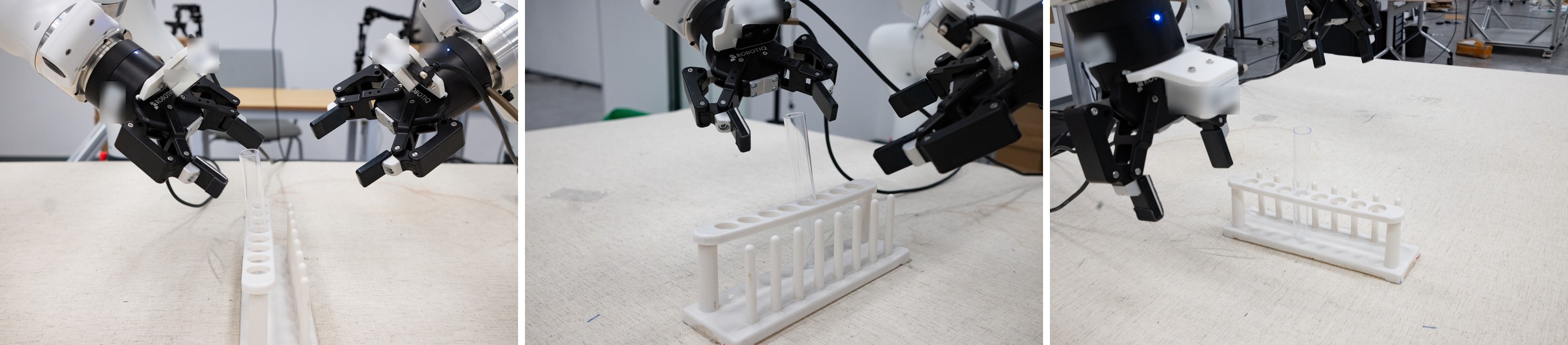}\\[1pt]
  \includegraphics[width=\linewidth]{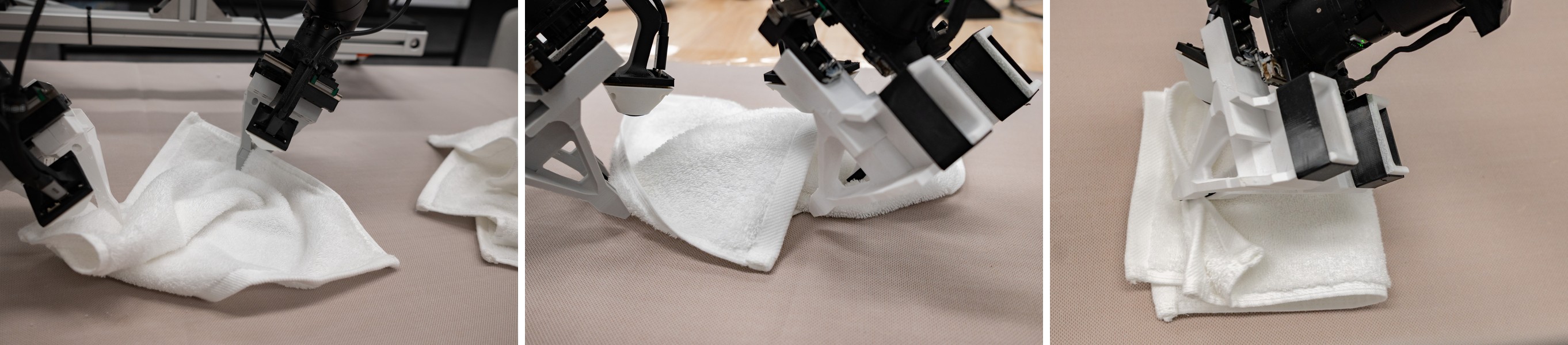}
  \caption{\trdiff{\textbf{\newdiff{The two real-robot platforms and tasks.}} Top: inserting a
  test tube into a rack \newdiff{on a dual-arm Franka Research~3}. Bottom: \newdiff{folding
  randomly crumpled towels on a dual-arm ARX~X5}.}}
  \label{fig:real-robot-photos}
\end{figure}

\noindent\trdiff{\textbf{Real-robot setup.} \newdiff{\Cref{fig:real-robot-photos} shows the two tasks, which
differ in kind. On the Franka platform, the robot inserts a test tube into a rack, a precise task
that we test from demonstrated (in domain) and new (out of domain) positions. On the ARX~X5
platform, it folds towels that an operator keeps tossing onto the table crumpled, a long-horizon
task with a deformable object. Each pretrained model is fine-tuned per task, on 46 demonstrations of tube
insertion and 488 trajectories of towel folding. We run 20 trials per tube condition and three
400-second rollouts of towel folding per model, and count the completed folds.
Appendix~\ref{app:pretraining} gives the details.}}

\subsection{\texorpdfstring{\rev{Main Results}}{Main Results}}

\noindent\rev{\newdiff{As \Cref{fig:pretraining-sota} shows, the
coupled model outperforms prior methods on all four simulation benchmarks: the best of them by 6.7
points on RoboTwin~2.0, averaged over clean and randomized scenes, and by 0.7 to 2.9 on
RoboCasa, LIBERO-Plus, and RoboDojo.} A recipe derived from a controlled study on
single benchmarks thus also yields a strong pretrained policy.}

\subsection{\texorpdfstring{\rev{Analysis}}{Analysis}}

\noindent\rev{The findings of \Cref{sec:single-space,sec:coupling} hold after
pretraining: in \Cref{fig:pretraining-sota}, \newdiff{\mbox{V-JEPA}~2.1 leads Wan~VAE on
RoboTwin~2.0, LIBERO-Plus, and RoboDojo, and the coupled model leads both single spaces on RoboCasa,
LIBERO-Plus, and RoboDojo and matches \mbox{V-JEPA}~2.1 on RoboTwin~2.0.}}

\begin{figure}[!t]
  \noindent\begin{minipage}[b]{\cvprcolumnwidth}
    \centering
  \fontsize{7}{9}\selectfont\setlength{\tabcolsep}{1pt}\renewcommand{\arraystretch}{1.15}
  \begin{tabular*}{\linewidth}[b]{@{\extracolsep{\fill}}lcccccccc@{}}
    \toprule
    & \multicolumn{8}{c}{\colgroup{LIBERO-Plus, out of domain}} \\
    \cmidrule(l){2-9}
    & Cam. & Noise & Bg. & Light & Robot & Layout & Lang. & Overall \\
    \midrule
    Wan~VAE & \newdiff{\underline{51.5}} & \newdiff{57.5} & \newdiff{85.4} & \newdiff{96.8} & \newdiff{\underline{86.1}} & \newdiff{\underline{82.8}} & \newdiff{91.7} & \newdiff{77.5} \\
    V-JEPA~2.1 & \newdiff{37.2} & \newdiff{\underline{76.8}} & \newdiff{\underline{89.2}} & \newdiff{\textbf{97.0}} & \newdiff{83.4} & \newdiff{82.0} & \newdiff{\textbf{95.8}} & \newdiff{\underline{78.8}} \\
    Coupled & \newdiff{\textbf{57.0}} & \newdiff{\textbf{89.6}} & \newdiff{\textbf{96.9}} & \newdiff{\textbf{97.0}} & \newdiff{\textbf{93.4}} & \newdiff{\textbf{87.1}} & \newdiff{\underline{95.1}} & \newdiff{\textbf{87.1}} \\
    \bottomrule
  \end{tabular*}

  \end{minipage}\hfill
  \begin{minipage}[b]{\cvprcolumnwidth}
    \includegraphics[width=\linewidth]{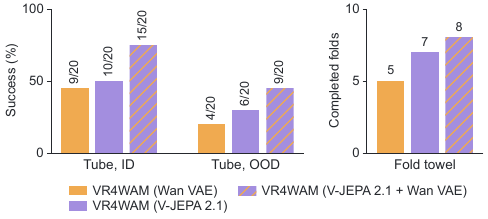}
  \end{minipage}\par
  \noindent\begin{sidefloat}{table}
    \captionsetup{position=bottom}
    \caption{\textbf{After pretraining, the coupled model \newdiff{outperforms both
    spaces by more than eight points on LIBERO-Plus}.} LIBERO-Plus success (\%), as in \Cref{tab:single-space-libero}\trdiff{;
    Coupled: \mbox{V-JEPA}~2.1 + Wan~VAE}. Bold: best;
    underlined: second best.}
    \label{tab:pretraining-libero-plus}
  \end{sidefloat}\hfill
  \begin{sidefloat}{figure}
    \captionsetup{position=bottom}
    \caption{\textbf{\newdiff{On real robots, the coupled model outperforms both single spaces in all three tests.}} \trdiff{\newdiff{Left (Franka):} successful
    insertions out of \newdiff{20} trials\newdiff{, in domain (ID) and out of domain (OOD)}. \newdiff{Right (ARX~X5): completed folds over three 400\,s rollouts.}}}
    \label{fig:pretraining-real}
  \end{sidefloat}
\end{figure}

\noindent\rev{\textbf{After pretraining, the representation latent still
generalizes better.} As when trained from scratch in \Cref{sec:latents},
\mbox{V-JEPA}~2.1 leads Wan~VAE more out of domain than in domain: \trdiff{in \Cref{tab:pretraining-before-after},} its lead on RoboTwin grows from \newdiff{3.2} points in
clean scenes\trdiff{, with \newdiff{89.0\% against 85.8\%},} to \newdiff{5.3} points in
randomized scenes. \newdiff{On LIBERO-Plus,
\mbox{V-JEPA}~2.1 leads by only 1.3 points overall, since each space
leads under different perturbations (\Cref{tab:pretraining-libero-plus}): \mbox{V-JEPA}~2.1 most under
sensor noise, and Wan~VAE most under camera-viewpoint changes.}}

\noindent\rev{\textbf{After pretraining, \trdiff{Feature Forcing} still attains the strengths
of both spaces.} \newdiff{As when trained from scratch (\Cref{tab:coupling-complement}), the coupled
model matches or exceeds both spaces in six of the seven categories of
\Cref{tab:pretraining-libero-plus}. Under camera-viewpoint changes, where Wan~VAE is the stronger
space, it succeeds in 57.0\% of trials against 51.5\%; under sensor noise, where \mbox{V-JEPA}~2.1
is stronger, in 89.6\% against 76.8\%. Overall, it exceeds both spaces by more than eight points. On
RoboCasa, it likewise exceeds both by more than five points and on RoboDojo by about two
(\Cref{fig:pretraining-sota}), and on RoboTwin it matches \mbox{V-JEPA}~2.1
(\Cref{tab:pretraining-before-after}).}}

\noindent\rev{\textbf{On \newdiff{real robots}, \newdiff{the coupled model outperforms both
single spaces}.} \newdiff{As \Cref{fig:pretraining-real} shows, in every test the coupled model
exceeds \mbox{V-JEPA}~2.1, which in turn exceeds Wan~VAE: in this order, the three models succeed in
15, 10, and 9 of 20 tube insertions in domain and in 9, 6, and 4 from new positions, and complete 8, 7, and 5
towel folds over the three rollouts.}}

\suggestion{4}{\trdiff{\textbf{Pretrain with the recipe:} the choice of state still matters after pretraining on 24,000 hours.}}

\addtocontents{toc}{\protect\setcounter{tocdepth}{1}}
\section{Related Work}
\label{sec:related-work}

\noindent\textbf{World--action models.}
World--action models learn visual dynamics together with robot actions: they
train video and action diffusion in one Transformer~\cite{zhu2025uwm,wang2026patchwam}, adapt
pretrained video generators to predict future frames and
actions~\cite{shen2025videovla,ye2026world,kim2026cosmospolicy}, organize
video and action streams as a mixture of Transformers~\cite{li2026lingbotva,cai2026internw0,miao2026internw0delta,wang2026ewam},
predict actions from the world model's hidden states without generating
future images~\cite{hu2025vpp,guo2026vpp2,yuan2026fastwam}, or reason through
latent queries aligned with future observations in
training~\cite{luo2026beingh07}. \rev{Others add
memory~\cite{yang2026memorywam,su2026worldscape2},
touch~\cite{wu2026tactilewam,tian2026vtwam,zhang2026medex}, language-level
planning~\cite{zhu2026dswam}, \newdiff{visual subgoal planning~\cite{gong2026vigar},} implicit planning~\cite{li2026wav}, visual
instructions in a JEPA latent space~\cite{liu2026jepawam}, or test-time
adaptation from human videos~\cite{feng2026wamttt}; imagine the future
asynchronously~\cite{wang2026glancewam}; or center the model on actions to
decode them faster~\cite{ye2026gigaworldpolicy}. Small visual perturbations
can break the agreement between what such a model imagines and what it
executes~\cite{li2026badwam}\newdiff{, an auxiliary self-alignment between perturbed and unperturbed
views trains for invariance to them~\cite{zou2026picawam},} and two surveys review the
field~\cite{wang2026wamfrontier,lu2026wamsurvey}.} Most \newdiff{world--action models} inherit their
generator's reconstruction latents as the state.

\noindent\textbf{Visual spaces as states.}
Generative models are moving from reconstruction
latents~\cite{rombach2022ldm,wan2025} toward representation latents: they use a
representation encoder as a training target~\cite{yu2025repa}, align the
autoencoder's latents with it~\cite{yao2025reconstruction}, or generate in a
frozen encoder's space~\cite{zheng2025rae,guo2026vrae}. \rev{Other world--action
models change what the state holds: latent subgoals instead of future
video~\cite{chen2026lawam}, a policy-derived, geometry-aware
space~\cite{zhao2026sgwam}, or object slots addressed by
identity~\cite{liu2026oawam}.} Representation latents also
serve as states of world models for forecasting and
planning~\cite{zhou2025dinowm,assran2025vjepa2,boduljak2026vfmf}, while for
robot policies no pretrained representation is best on every
task~\cite{majumdar2023where,karamcheti2023voltron}. Closest to ours, recent
studies compare reconstruction and representation latents for
action-conditioned world models used in planning and policy
evaluation~\cite{nilaksh2026reconstruction} and as the state of world--action
models~\cite{fang2026lewam,wang2026openwam,jiang2026rewam}; OpenWAM finds
representation encoders, compressed by an S-VAE, on par with or stronger than
reconstructive ones~\cite{wang2026openwam}. \rev{Like OpenWAM, we train the
world--action model from scratch, so that no generator's weights favor its own
latents, but we compare the spaces without a learned compressor and evaluate
each in and out of domain, per perturbation category.}

\noindent\textbf{Combining two visual spaces.}
A second space can serve as a training target\rev{, as in RepWAM and
\mbox{LingBot-VA}~2.0 for world--action
models~\cite{wang2026repwam,zhang2026lingbotva2},} by aligning hidden states
\trdiff{or action-stream queries} with its features~\trdiff{\cite{yu2025repa,qiu2026making,li2026spatialforcing,yan2026robustwam}} or by adding auxiliary
objectives~\cite{ma2026geosemwam}; as an additional input,
merged with the state or kept as a separate token
sequence~\cite{kouzelis2025boosting}\rev{, as when representations are added to
the reconstruction latents that a world--action model
inherits~\cite{liu2026r2wam}}; or as a target that the model
predicts and conditions on, as in Dino Forcing~\cite{ghosh2026dinoforcing}.
Distillation instead merges several encoders into one~\cite{shang2024theia}\trdiff{;
Phoenix compresses such a distilled encoder's features with a causal VAE and
concatenates them with video-VAE latents for joint future
prediction~\cite{zheng2026phoenix}}.
\rev{Unlike these works, each of which uses the second space in only one of
these ways, we study how to combine two visual spaces so that the model attains
the strengths of both and generalizes better. We compare all three ways in one
model and pair the primary space with itself to isolate the contribution of the
second space.}

\section[Discussion]{\texorpdfstring{\trdiff{Discussion}}{Discussion}}
\label{sec:discussion}

\trdiff{Most world--action models inherit their state from the video generator they start from, and we
asked which visual representation a world--action model should use as its state. We compared six visual spaces alone and pairs of them under five couplings, training the
same architecture from scratch on each and evaluating every configuration in and out of domain.}

\noindent\trdiff{\textbf{Takeaways.} Representation latents make a better state than the reconstruction
latents that world--action models inherit, most of all out of domain; the action
loss on held-out trajectories mainly tracks in-domain success, so generalization has to be measured
out of domain. A second space helps when it serves as a training target
rather than as an input: aligning couplings improve on both spaces out of domain, whereas input
couplings follow the second space and pass a weak space's failures to the policy. Feature Forcing gives the best trade-off between generalization and
cost. After pretraining on about 24,000 hours of robot data, representation latents \newdiff{retain their
out-of-domain advantage} and the coupled model \newdiff{outperforms} either space alone in simulation and on \newdiff{real
robots}. For world--action models trained from scratch, this suggests acting
on a representation latent and adding a second space as a training target rather than as an input.}

\noindent\trdiff{\textbf{Limitations and future work.} We study one architecture with frozen visual encoders,
train each configuration at a fixed budget, and reuse for every pair the hyperparameters tuned on
one pair. Generalization is measured in simulation\newdiff{; on real robots, the only out-of-domain
condition is new initial positions in tube insertion} (Appendix~\ref{app:limitations}). Our pretraining, about 24,000 hours, is far smaller than that
of video generators, and pretraining at their scale may change which spaces serve best. \newdiff{Our policies
also act on the current observation alone; we leave a memory of earlier observations, which
RoboDojo's memory dimension tests, to future work.}} Our results
also describe the representation a world--action model would want: one that is fast to learn from, as
\mbox{V-JEPA}~2.1 is; that generalizes out of domain, as representation latents do; and that withstands
every perturbation, including those under which Wan~VAE alone sometimes leads. No space we test has all
three, which makes representation encoders pretrained for world--action models themselves, and
combinations of more than two spaces, promising directions.

\noindent\trdiff{\textbf{Conclusion.} We presented a controlled study of the visual state of world--action
models that changes only this space while training the same model from scratch. Rather than inheriting
the reconstruction latents of a video generator, our findings favor a representation latent as the
state, with a second space added as a training target.}

\section*{Acknowledgements}
We thank Shangzhan~Zhang, Weiyang~Jin, Yihang~Chen, Jian~Gao, Yibin~Yan, Jiaqi~Liao, Baiqiao~Yin,
Yinchen~Tian, Siqiao~Huang, Yuran~Wang, Weili~Xu, Zehong~Shen, Chengyi~Gao, Feiyang~Liu, Qinlei~Xie, and Huan~Li for
helpful discussions and feedback.

\bibliography{references}

\begin{thebibliography}{97}
\providecommand{\natexlab}[1]{#1}
\providecommand{\url}[1]{\texttt{#1}}
\expandafter\ifx\csname urlstyle\endcsname\relax
  \providecommand{\doi}[1]{doi: #1}\else
  \providecommand{\doi}{doi: \begingroup \urlstyle{rm}\Url}\fi

\bibitem[{AgiBot-World-Contributors} et~al.(2025){AgiBot-World-Contributors},
  Bu, Cai, Chen, Cui, Ding, Feng, Gao, He, Hu, et~al.]{agibot2025world}
{AgiBot-World-Contributors}, Bu, Q., Cai, J., Chen, L., Cui, X., Ding, Y.,
  Feng, S., Gao, S., He, X., Hu, X., et~al.
\newblock {AgiBot World Colosseo}: A large-scale manipulation platform for
  scalable and intelligent embodied systems.
\newblock \emph{arXiv preprint arXiv:2503.06669}, 2025.

\bibitem[Assran et~al.(2025)Assran, Bardes, Fan, Garrido, Howes, Komeili,
  Muckley, Rizvi, Roberts, Sinha, Zholus, Arnaud, Gejji, Martin, Hogan, Dugas,
  Bojanowski, Khalidov, Labatut, Massa, Szafraniec, Krishnakumar, Li, Ma,
  Chandar, Meier, LeCun, Rabbat, and Ballas]{assran2025vjepa2}
Assran, M., Bardes, A., Fan, D., Garrido, Q., Howes, R., Komeili, M., Muckley,
  M., Rizvi, A., Roberts, C., Sinha, K., et~al.
\newblock {V-JEPA 2}: Self-supervised video models enable understanding,
  prediction and planning.
\newblock \emph{arXiv preprint arXiv:2506.09985}, 2025.

\bibitem[Bjorck et~al.(2025)Bjorck, Casta{\~n}eda, Cherniadev, Da, Ding, Fan,
  Fang, Fox, Hu, Huang, et~al.]{bjorck2025gr00tn1}
Bjorck, J., Casta{\~n}eda, F., Cherniadev, N., Da, X., Ding, R., Fan, L., Fang,
  Y., Fox, D., Hu, F., Huang, S., et~al.
\newblock {GR00T N1}: An open foundation model for generalist humanoid robots.
\newblock \emph{arXiv preprint arXiv:2503.14734}, 2025.

\bibitem[Black et~al.(2025)Black, Brown, Driess, Esmail, Equi, Finn, Fusai,
  Groom, Hausman, Ichter, et~al.]{black2024pi0}
Black, K., Brown, N., Driess, D., Esmail, A., Equi, M., Finn, C., Fusai, N.,
  Groom, L., Hausman, K., Ichter, B., et~al.
\newblock $\pi_0$: A vision-language-action flow model for general robot
  control.
\newblock In \emph{Proceedings of Robotics: Science and Systems}, 2025.

\bibitem[{Black Forest Labs}(2025)]{bfl2025flux2}
{Black Forest Labs}.
\newblock {FLUX.2}: Frontier visual intelligence.
\newblock Black Forest Labs Blog, \url{https://bfl.ai/blog/flux-2}, November
  2025.

\bibitem[Boduljak et~al.(2026)Boduljak, Lan, Rupprecht, and
  Vedaldi]{boduljak2026vfmf}
Boduljak, G., Lan, Y., Rupprecht, C., and Vedaldi, A.
\newblock {VFMF}: Dense forecasting by generating vision foundation model
  features.
\newblock In \emph{Proceedings of the 43rd International Conference on Machine
  Learning}, volume 306 of \emph{Proceedings of Machine Learning Research},
  pp.\  8732--8759. PMLR, 2026.

\bibitem[Cai et~al.(2026)Cai, Mu, Yang, Cao, Tu, Gao, Li, Zhan, Yang, Zhu,
  et~al.]{cai2026internw0}
Cai, J., Mu, Y., Yang, G., Cao, Z., Tu, Z., Gao, X., Li, K., Zhan, X., Yang,
  L., Zhu, Y., et~al.
\newblock {InternW0}: A foundational physical world model for efficient
  real-world interactions.
\newblock \emph{arXiv preprint arXiv:2609.27656}, 2026.

\bibitem[Chen et~al.(2026{\natexlab{a}})Chen, Bai, Cai, Zhang, He, Li, Yau, and
  Sartoretti]{chen2026miniwam}
Chen, J., Bai, R., Cai, Y., Zhang, Y., He, C., Li, J., Yau, W.-Y., and
  Sartoretti, G.
\newblock {MiniWAM}: Learning compact future targets for efficient world-action
  modeling.
\newblock \emph{arXiv preprint arXiv:2610.12194}, 2026{\natexlab{a}}.

\bibitem[Chen et~al.(2026{\natexlab{b}})Chen, Wang, Chen, Chen, Gao, Tang, Li,
  Liu, Yao, Li, Xu, and Yu]{chen2026lawam}
Chen, J., Wang, K., Chen, K., Chen, S., Gao, F., Tang, W., Li, Z., Liu, W.,
  Yao, Z., Li, B., et~al.
\newblock {LaWAM}: Latent world action models for efficient dynamics-aware
  robot policies.
\newblock \emph{arXiv preprint arXiv:2606.15768}, 2026{\natexlab{b}}.

\bibitem[Chen et~al.(2026{\natexlab{c}})Chen, Chen, Li, Tang, Su, Lu, Wan,
  Chen, Liu, Yan, et~al.]{chen2026robodojo}
Chen, T., Chen, Y., Li, Z., Tang, J., Su, K., Lu, H., Wan, W., Chen, B., Liu,
  S., Yan, H., et~al.
\newblock {RoboDojo}: A unified sim-and-real benchmark for comprehensive
  evaluation of generalist robot manipulation policies.
\newblock \emph{arXiv preprint arXiv:2607.04434}, 2026{\natexlab{c}}.

\bibitem[Chen et~al.(2026{\natexlab{d}})Chen, Chen, Chen, Cai, Liu, Li, Liang,
  Lin, Ge, Gu, Deng, Guo, Nian, Xie, Chen, Su, Xu, Liu, Hu, Gao, Wang, Liang,
  Qin, Yang, Luo, and Mu]{chen2026robotwin2}
Chen, T., Chen, Z., Chen, B., Cai, Z., Liu, Y., Li, Z., Liang, Q., Lin, X., Ge,
  Y., Gu, Z., et~al.
\newblock {RoboTwin 2.0}: A scalable data generator and benchmark with strong
  domain randomization for robust bimanual robotic manipulation.
\newblock In \emph{Proceedings of the 43rd International Conference on Machine
  Learning}, volume 306 of \emph{Proceedings of Machine Learning Research},
  pp.\  13673--13699. PMLR, 2026{\natexlab{d}}.

\bibitem[Cl{\'e}mente et~al.(2026)Cl{\'e}mente, Xue, Abyaneh, Ma, Yang, Cao,
  Zhang, and Zhang]{clemente2026lajepa}
Cl{\'e}mente, M., Xue, G.~Z., Abyaneh, A., Ma, L., Yang, R.~H., Cao, T., Zhang,
  Z., and Zhang, Y.
\newblock {La-JEPA}: Compact robot policies with latent world modeling.
\newblock \emph{arXiv preprint arXiv:2611.08156}, 2026.

\bibitem[{Dyna Robotics}(2026)]{dyna2026dyna2}
{Dyna Robotics}.
\newblock {Dyna-2}: A 1-million-hour scaling law for world-action models.
\newblock Research blog, \url{https://www.dyna.co/dyna-2}, August 2026.

\bibitem[Fang et~al.(2026)Fang, Duan, Wu, Wang, and Qi]{fang2026lewam}
Fang, X., Duan, B., Wu, H., Wang, J., and Qi, G.-J.
\newblock {LeWAM}: Latent evolving world action model.
\newblock \emph{arXiv preprint arXiv:2609.27455}, 2026.

\bibitem[Fei et~al.(2026)Fei, Wang, Shi, Dai, Cai, Qian, Ji, He, Zhang, Fei,
  Fu, Gong, and Qiu]{fei2026liberoplus}
Fei, S., Wang, S., Shi, J., Dai, Z., Cai, J., Qian, P., Ji, L., He, X., Zhang,
  S., Fei, Z., et~al.
\newblock {LIBERO-Plus}: A progressive robustness benchmark for
  visual-language-action models.
\newblock In \emph{Proceedings of the IEEE/CVF Conference on Computer Vision
  and Pattern Recognition (CVPR)}, pp.\  38574--38583, June 2026.

\bibitem[Feng et~al.(2026)Feng, Han, Lyu, Liu, Zheng, Wan, Liu, Han, Li, Zhang,
  Liu, Shi, Liu, Wang, Zhang, and Wang]{feng2026wamttt}
Feng, Y., Han, B., Lyu, J., Liu, K., Zheng, Y., Wan, Y., Liu, W., Han, S., Li,
  R., Zhang, Y., et~al.
\newblock {WAM-TTT}: Steering world-action models by watching human play at
  test time.
\newblock \emph{arXiv preprint arXiv:2607.06988}, 2026.

\bibitem[Ge et~al.(2026)Ge, Jiang, Wang, Gu, Xu, Chen, Liu, Shi, Hong, Cai,
  et~al.]{ge2026chimera}
Ge, C., Jiang, H., Wang, T., Gu, J., Xu, Y., Chen, Z., Liu, S., Shi, J., Hong,
  Y., Cai, Z., et~al.
\newblock {Chimera}: Designing and {Chinchilla}-scaling hybrid visual diffusion
  transformers.
\newblock \emph{arXiv preprint arXiv:2607.28611}, 2026.

\bibitem[Ghosh et~al.(2026)Ghosh, Degeorge, Couairon, Efros, Kalogeiton, and
  Picard]{ghosh2026dinoforcing}
Ghosh, A., Degeorge, L., Couairon, P., Efros, A.~A., Kalogeiton, V., and
  Picard, D.
\newblock {Dino Forcing} flow models: Do not denoise what you can predict.
\newblock \emph{arXiv preprint arXiv:2610.11751}, 2026.

\bibitem[{GigaBrain Team} et~al.(2026){GigaBrain Team}, Ye, Sun, Jin, Cheng,
  Shi, Shang, Zhang, Huang, Wang, Ding, Li, Li, Zhong, Lu, Qin, Mao, Zhu, Lv,
  Cui, Xie, Bao, Liu, Yuan, Long, Feng, Yu, Li, Yi, Li, Zhang, Li, Hu, Zhang,
  Sun, Sun, Duan, Chen, Liu, Ke, Xue, Wang, Tian, Liu, Chen, Wang, Wang, Zeng,
  Li, Nie, Li, Liu, Feng, Wang, Ye, Liu, He, Yang, and
  Zhu]{gigabrain2026gigabrain07}
{GigaBrain Team}, Ye, A., Sun, A., Jin, C., Cheng, C., Shi, C., Shang, D.,
  Zhang, D., Huang, G., Wang, G., et~al.
\newblock {GigaBrain-0.7}: Scaling embodied foundation models to emergent
  capabilities with a three-system architecture.
\newblock \emph{arXiv preprint arXiv:2608.15875}, 2026.

\bibitem[Gong et~al.(2026)Gong, Zhai, Zhang, Cui, Huang, Fu, Lyu, Li, Song,
  Lin, et~al.]{gong2026vigar}
Gong, S., Zhai, X., Zhang, Y., Cui, R., Huang, Y., Fu, Y., Lyu, D., Li, C.,
  Song, X., Lin, P., et~al.
\newblock Rethinking world-action model for compositional and in-context
  robotic manipulation.
\newblock \emph{arXiv preprint arXiv:2610.02368}, 2026.

\bibitem[Guo et~al.(2026{\natexlab{a}})Guo, Li, Li, Chen, Sun, Su, Wang, Zhang,
  Li, and Liu]{guo2026xwam}
Guo, J., Li, Q., Li, P., Chen, Z., Sun, N., Su, Y., Wang, H., Zhang, Y., Li,
  X., and Liu, H.
\newblock Unified {4D} world action modeling from video priors with
  asynchronous denoising.
\newblock \emph{arXiv preprint arXiv:2604.26694}, 2026{\natexlab{a}}.

\bibitem[Guo et~al.(2026{\natexlab{b}})Guo, Wu, and Fei]{guo2026vrae}
Guo, M., Wu, S., and Fei, H.
\newblock {V-RAE}: Rethinking video latent spaces for generation.
\newblock \emph{arXiv preprint arXiv:2608.13556}, 2026{\natexlab{b}}.

\bibitem[Guo et~al.(2026{\natexlab{c}})Guo, Yan, Zhong, Zhang, Yang, Lu, Chen,
  Wang, Deng, Yang, Yuan, Liu, Ban, Zhu, Liu, Feng, Li, and Chen]{guo2026vpp2}
Guo, Y., Yan, H., Zhong, Z., Zhang, Z., Yang, Q., Lu, Q., Chen, X., Wang,
  Y.-J., Deng, S., Yang, C., et~al.
\newblock Video prediction policy 2: Predict better, act better.
\newblock \emph{arXiv preprint arXiv:2610.10270}, 2026{\natexlab{c}}.

\bibitem[Hu et~al.(2025)Hu, Guo, Wang, Chen, Wang, Zhang, Sreenath, Lu, and
  Chen]{hu2025vpp}
Hu, Y., Guo, Y., Wang, P., Chen, X., Wang, Y.-J., Zhang, J., Sreenath, K., Lu,
  C., and Chen, J.
\newblock Video prediction policy: A generalist robot policy with predictive
  visual representations.
\newblock In \emph{Proceedings of the 42nd International Conference on Machine
  Learning}, volume 267 of \emph{Proceedings of Machine Learning Research},
  pp.\  24328--24346. PMLR, 2025.

\bibitem[Jang et~al.(2025)Jang, Ye, Lin, Xiang, Bjorck, Fang, Hu, Huang,
  Kundalia, Lin, et~al.]{jang2025dreamgen}
Jang, J., Ye, S., Lin, Z., Xiang, J., Bjorck, J., Fang, Y., Hu, F., Huang, S.,
  Kundalia, K., Lin, Y.-C., et~al.
\newblock {DreamGen}: Unlocking generalization in robot learning through video
  world models.
\newblock In \emph{Proceedings of The 9th Conference on Robot Learning}, volume
  305 of \emph{Proceedings of Machine Learning Research}, pp.\  5170--5194.
  PMLR, 2025.

\bibitem[Jiang et~al.(2026)Jiang, Liu, Wang, Sun, Chen, Wang, Wang, Chen, Yao,
  Zhao, et~al.]{jiang2026rewam}
Jiang, H., Liu, L., Wang, X., Sun, Z., Chen, Z., Wang, S., Wang, X., Chen, X.,
  Yao, J., Zhao, W., et~al.
\newblock Rethinking representations for world-action modeling.
\newblock \emph{arXiv preprint arXiv:2609.38163}, 2026.

\bibitem[Karamcheti et~al.(2023)Karamcheti, Nair, Chen, Kollar, Finn, Sadigh,
  and Liang]{karamcheti2023voltron}
Karamcheti, S., Nair, S., Chen, A.~S., Kollar, T., Finn, C., Sadigh, D., and
  Liang, P.
\newblock Language-driven representation learning for robotics.
\newblock In \emph{Proceedings of Robotics: Science and Systems}, 2023.

\bibitem[Kim et~al.(2026)Kim, Gao, Lin, Lin, Ge, Lam, Liang, Song, Liu, Finn,
  and Gu]{kim2026cosmospolicy}
Kim, M.~J., Gao, Y., Lin, T.-Y., Lin, Y.-C., Ge, Y., Lam, G., Liang, P., Song,
  S., Liu, M.-Y., Finn, C., et~al.
\newblock {Cosmos Policy}: Fine-tuning video models for visuomotor control and
  planning.
\newblock In \emph{International Conference on Learning Representations}, 2026.

\bibitem[Kouzelis et~al.(2025)Kouzelis, Karypidis, Kakogeorgiou, Gidaris, and
  Komodakis]{kouzelis2025boosting}
Kouzelis, T., Karypidis, E., Kakogeorgiou, I., Gidaris, S., and Komodakis, N.
\newblock Boosting generative image modeling via joint image-feature synthesis.
\newblock In \emph{Advances in Neural Information Processing Systems},
  volume~38, pp.\  16685--16714, 2025.

\bibitem[Li et~al.(2026{\natexlab{a}})Li, Song, Huang, Zhou, Wang, E, Wang,
  Wang, Zhou, and Li]{li2026sla}
Li, F., Song, W., Huang, Q., Zhou, Z., Wang, J., E, J., Wang, P., Wang, Y.,
  Zhou, S., and Li, H.
\newblock {SLA}: Scaling spatial-language-action model via continual
  pre-training.
\newblock \emph{arXiv preprint arXiv:2611.08373}, 2026{\natexlab{a}}.

\bibitem[Li et~al.(2026{\natexlab{b}})Li, Song, Zhao, Wang, Ding, Wang, Zeng,
  and Li]{li2026spatialforcing}
Li, F., Song, W., Zhao, H., Wang, J., Ding, P., Wang, D., Zeng, L., and Li, H.
\newblock {Spatial Forcing}: Implicit spatial representation alignment for
  vision-language-action model.
\newblock In \emph{International Conference on Learning Representations}, pp.\
  132324--132345, 2026{\natexlab{b}}.

\bibitem[Li et~al.(2026{\natexlab{c}})Li, Zhang, Luo, Yang, Wang, Zhang, Yu,
  Gao, Xue, Zhou, Zhu, Ding, Shen, and Xu]{li2026lingbotva}
Li, L., Zhang, Q., Luo, Y., Yang, S., Wang, R., Zhang, L., Yu, M., Gao, Z.,
  Xue, N., Zhou, B., et~al.
\newblock Causal world modeling for robot control.
\newblock In \emph{Proceedings of Robotics: Science and Systems},
  2026{\natexlab{c}}.

\bibitem[Li et~al.(2026{\natexlab{d}})Li, Yang, and Wang]{li2026badwam}
Li, Q., Yang, X., and Wang, X.
\newblock {BadWAM}: When world-action models dream right but act wrong.
\newblock \emph{arXiv preprint arXiv:2607.15207}, 2026{\natexlab{d}}.

\bibitem[Li et~al.(2026{\natexlab{e}})Li, Zhang, Jin, Zeng, Zhuang, Tang, Lyu,
  and Wang]{li2026wav}
Li, R., Zhang, H., Jin, J., Zeng, Q., Zhuang, Z., Tang, Y., Lyu, S., and Wang,
  D.
\newblock {World-Value-Action Model}: Implicit planning for
  vision-language-action systems.
\newblock \emph{arXiv preprint arXiv:2604.14732}, 2026{\natexlab{e}}.

\bibitem[Liang et~al.(2025)Liang, Tokmakov, Liu, Sudhakar, Shah, Ambrus, and
  Vondrick]{liang2025videopolicy}
Liang, J., Tokmakov, P., Liu, R., Sudhakar, S., Shah, P., Ambrus, R., and
  Vondrick, C.
\newblock Video generators are robot policies.
\newblock \emph{arXiv preprint arXiv:2508.00795}, 2025.

\bibitem[Lin et~al.(2026)Lin, He, Bao, Zhao, Li, Wang, Wang, Chi, and
  Zhang]{lin2026jepawam}
Lin, Y., He, J., Bao, S., Zhao, C., Li, Y., Wang, X., Wang, Y., Chi, C., and
  Zhang, J.
\newblock {JEPA-WAM}: Learning vision-language-action policies with
  joint-embedding world modeling.
\newblock \emph{arXiv preprint arXiv:2608.09381}, 2026.

\bibitem[Lipman et~al.(2023)Lipman, Chen, Ben-Hamu, Nickel, and
  Le]{lipman2023flow}
Lipman, Y., Chen, R. T.~Q., Ben-Hamu, H., Nickel, M., and Le, M.
\newblock Flow matching for generative modeling.
\newblock In \emph{International Conference on Learning Representations}, 2023.

\bibitem[Liu et~al.(2023)Liu, Zhu, Gao, Feng, Liu, Zhu, and
  Stone]{liu2023libero}
Liu, B., Zhu, Y., Gao, C., Feng, Y., Liu, Q., Zhu, Y., and Stone, P.
\newblock {LIBERO}: Benchmarking knowledge transfer for lifelong robot
  learning.
\newblock In \emph{Advances in Neural Information Processing Systems}, 2023.

\bibitem[Liu et~al.(2026{\natexlab{a}})Liu, Lyu, Deng, Zheng, Wan, Cui, Yan,
  Zhou, Li, Zhao, Zhang, and Wang]{liu2026r2wam}
Liu, K., Lyu, J., Deng, T., Zheng, Y., Wan, J., Cui, W., Yan, M., Zhou, Y., Li,
  H., Zhao, D., et~al.
\newblock What visual representations do world action models need?
\newblock \emph{arXiv preprint arXiv:2610.13024}, 2026{\natexlab{a}}.

\bibitem[Liu et~al.(2026{\natexlab{b}})Liu, Zhu, Su, Zhang, Ma, Huang, and
  Xu]{liu2026jepawam}
Liu, T., Zhu, J., Su, T., Zhang, J., Ma, C., Huang, Z., and Xu, Y.
\newblock {JEPA-WAM}: Connecting generated visual instructions to world action
  models through {JEPA} latent representations.
\newblock \emph{arXiv preprint arXiv:2609.20277}, 2026{\natexlab{b}}.

\bibitem[Liu et~al.(2026{\natexlab{c}})Liu, Sun, Li, Xie, Zhang, Chao, Dong,
  Chen, Zhang, and Ding]{liu2026oawam}
Liu, Y., Sun, P., Li, S., Xie, Y., Zhang, L., Chao, X., Dong, S., Chen, F.,
  Zhang, X.-P., and Ding, W.
\newblock {OA-WAM}: Object-addressable world action model for robust robot
  manipulation.
\newblock \emph{arXiv preprint arXiv:2605.06481}, 2026{\natexlab{c}}.

\bibitem[Lu et~al.(2026)Lu, Zhai, Wang, Zeng, Yang, Liu, Cheng, Zhang, Qiu,
  Cheng, Laptev, Xu, Riviere, Loianno, Xing, and Zuo]{lu2026wamsurvey}
Lu, Z., Zhai, H., Wang, G., Zeng, H., Yang, J., Liu, J., Cheng, L., Zhang, Y.,
  Qiu, Y., Cheng, Z., et~al.
\newblock World-action models for robot learning and control: A survey.
\newblock \emph{arXiv preprint arXiv:2609.16074}, 2026.

\bibitem[Luo et~al.(2026)Luo, Zhang, Feng, Zheng, Xu, Xu, Xi, Fu, and
  Lu]{luo2026beingh07}
Luo, H., Zhang, W., Feng, Y., Zheng, S., Xu, H., Xu, C., Xi, Z., Fu, Y., and
  Lu, Z.
\newblock {Being-H0.7}: A latent world-action model from egocentric videos.
\newblock \emph{arXiv preprint arXiv:2605.00078}, 2026.

\bibitem[Ma et~al.(2026)Ma, Peng, Yue, Cao, Wang, Zhang, and
  Ma]{ma2026geosemwam}
Ma, F., Peng, D., Yue, W., Cao, J., Wang, B., Zhang, Q., and Ma, J.
\newblock {GeoSem-WAM}: Geometry- and semantic-aware world action models.
\newblock \emph{arXiv preprint arXiv:2606.03188}, 2026.

\bibitem[Majumdar et~al.(2023)Majumdar, Yadav, Arnaud, Ma, Chen, Silwal, Jain,
  Berges, Wu, Vakil, Abbeel, Malik, Batra, Lin, Maksymets, Rajeswaran, and
  Meier]{majumdar2023where}
Majumdar, A., Yadav, K., Arnaud, S., Ma, J., Chen, C., Silwal, S., Jain, A.,
  Berges, V.-P., Wu, T., Vakil, J., et~al.
\newblock Where are we in the search for an artificial visual cortex for
  embodied intelligence?
\newblock In \emph{Advances in Neural Information Processing Systems},
  volume~36, pp.\  655--677, 2023.

\bibitem[Miao et~al.(2026)Miao, Li, Fang, Song, Wang, Zhang, Wang, Li, He, Wei,
  et~al.]{miao2026internw0delta}
Miao, X., Li, Z., Fang, B., Song, K., Wang, T., Zhang, H., Wang, Y., Li, X.,
  He, Y., Wei, X., et~al.
\newblock {InternW0-$\Delta$}: A world action model bridging predictive
  dynamics and actions with {20K+} hours of open data.
\newblock \emph{arXiv preprint arXiv:2609.31394}, 2026.

\bibitem[Mur-Labadia et~al.(2026)Mur-Labadia, Muckley, Bar, Assran, Sinha,
  Rabbat, LeCun, Ballas, and Bardes]{murlabadia2026vjepa21}
Mur-Labadia, L., Muckley, M., Bar, A., Assran, M., Sinha, K., Rabbat, M.,
  LeCun, Y., Ballas, N., and Bardes, A.
\newblock {V-JEPA 2.1}: Unlocking dense features in video self-supervised
  learning.
\newblock \emph{arXiv preprint arXiv:2603.14482}, 2026.

\bibitem[Nasiriany et~al.(2024)Nasiriany, Maddukuri, Zhang, Parikh, Lo, Joshi,
  Mandlekar, and Zhu]{nasiriany2024robocasa}
Nasiriany, S., Maddukuri, A., Zhang, L., Parikh, A., Lo, A., Joshi, A.,
  Mandlekar, A., and Zhu, Y.
\newblock {RoboCasa}: Large-scale simulation of everyday tasks for generalist
  robots.
\newblock In \emph{Proceedings of Robotics: Science and Systems}, 2024.

\bibitem[Nilaksh et~al.(2026)Nilaksh, Jha, Zholus, and
  Chandar]{nilaksh2026reconstruction}
Nilaksh, Jha, S., Zholus, A., and Chandar, S.
\newblock Reconstruction or semantics? {W}hat makes a latent space useful for
  robotic world models.
\newblock \emph{arXiv preprint arXiv:2605.06388}, 2026.

\bibitem[{NVIDIA}(2025{\natexlab{a}})]{nvidia2025gr00tn15}
{NVIDIA}.
\newblock {GR00T N1.5}: An improved open foundation model for generalist
  humanoid robots.
\newblock \url{https://research.nvidia.com/labs/gear/gr00t-n1_5/},
  2025{\natexlab{a}}.

\bibitem[{NVIDIA}(2025{\natexlab{b}})]{nvidia2025gr00tn16}
{NVIDIA}.
\newblock {GR00T N1.6}: An improved open foundation model for generalist
  humanoid robots.
\newblock \url{https://research.nvidia.com/labs/gear/gr00t-n1_6/},
  2025{\natexlab{b}}.

\bibitem[{Physical Intelligence} et~al.(2025){Physical Intelligence}, Black,
  Brown, Darpinian, Dhabalia, Driess, Esmail, Equi, Finn, Fusai,
  et~al.]{black2025pi05}
{Physical Intelligence}, Black, K., Brown, N., Darpinian, J., Dhabalia, K.,
  Driess, D., Esmail, A., Equi, M., Finn, C., Fusai, N., et~al.
\newblock $\pi_{0.5}$: A vision-language-action model with open-world
  generalization.
\newblock In \emph{Proceedings of The 9th Conference on Robot Learning}, volume
  305 of \emph{Proceedings of Machine Learning Research}, pp.\  17--40. PMLR,
  2025.

\bibitem[Qiu et~al.(2026)Qiu, Li, Chen, Ge, Ge, and Liu]{qiu2026making}
Qiu, L., Li, Y., Chen, Y., Ge, Y., Ge, Y., and Liu, X.
\newblock Making foresight actionable: Repurposing representation alignment in
  world action models.
\newblock \emph{arXiv preprint arXiv:2606.12217}, 2026.

\bibitem[Rombach et~al.(2022)Rombach, Blattmann, Lorenz, Esser, and
  Ommer]{rombach2022ldm}
Rombach, R., Blattmann, A., Lorenz, D., Esser, P., and Ommer, B.
\newblock High-resolution image synthesis with latent diffusion models.
\newblock In \emph{Proceedings of the IEEE/CVF Conference on Computer Vision
  and Pattern Recognition (CVPR)}, pp.\  10684--10695, June 2022.

\bibitem[Shang et~al.(2024)Shang, Schmeckpeper, May, Minniti, Kelestemur,
  Watkins, and Herlant]{shang2024theia}
Shang, J., Schmeckpeper, K., May, B.~B., Minniti, M.~V., Kelestemur, T.,
  Watkins, D., and Herlant, L.
\newblock {Theia}: Distilling diverse vision foundation models for robot
  learning.
\newblock In \emph{8th Annual Conference on Robot Learning}, 2024.

\bibitem[Shen et~al.(2025)Shen, Wei, Du, Liang, Lu, Yang, Zheng, and
  Guo]{shen2025videovla}
Shen, Y., Wei, F., Du, Z., Liang, Y., Lu, Y., Yang, J., Zheng, N., and Guo, B.
\newblock {VideoVLA}: Video generators can be generalizable robot manipulators.
\newblock In \emph{Advances in Neural Information Processing Systems},
  volume~38, 2025.

\bibitem[Sim\'{e}oni et~al.(2025)Sim\'{e}oni, Vo, Seitzer, Baldassarre, Oquab,
  Jose, Khalidov, Szafraniec, Yi, Ramamonjisoa, et~al.]{simeoni2025dinov3}
Sim\'{e}oni, O., Vo, H.~V., Seitzer, M., Baldassarre, F., Oquab, M., Jose, C.,
  Khalidov, V., Szafraniec, M., Yi, S., Ramamonjisoa, M., et~al.
\newblock {DINOv3}.
\newblock \emph{arXiv preprint arXiv:2508.10104}, 2025.

\bibitem[Song et~al.(2026)Song, Chen, Wang, Zhou, Gong, Fan, Zhou, E, Yan, Li,
  Yu, Huang, Wang, Chen, Zhou, and Li]{song2026uniwam}
Song, W., Chen, J., Wang, J., Zhou, S., Gong, X., Fan, Z., Zhou, Z., E, J.,
  Yan, H., Li, F., et~al.
\newblock {UniWAM}: Unified world-action model.
\newblock \emph{arXiv preprint arXiv:2610.02054}, 2026.

\bibitem[{StarVLA Community}(2026)]{starvla2026}
{StarVLA Community}.
\newblock {StarVLA}: A {Lego}-like codebase for vision-language-action model
  developing.
\newblock \emph{arXiv preprint arXiv:2604.05014}, 2026.

\bibitem[Su et~al.(2026)Su, Liu, Jin, Dou, Hu, Li, Liu, Xu, Fang, Zhang, Yang,
  Yang, Gao, Yan, Li, and Wu]{su2026worldscape2}
Su, H., Liu, Z., Jin, X., Dou, H., Hu, C., Li, B., Liu, Z., Xu, R., Fang, J.,
  Zhang, X., et~al.
\newblock {WorldScape Policy 2.0}: Empowering steerable world action modeling
  with reasoning-augmented memory and in-context learning.
\newblock \emph{arXiv preprint arXiv:2607.18840}, 2026.

\bibitem[{Team Wan} et~al.(2025){Team Wan}, Wang, Ai, Wen, Mao, Xie, Chen, Yu,
  Zhao, Yang, et~al.]{wan2025}
{Team Wan}, Wang, A., Ai, B., Wen, B., Mao, C., Xie, C.-W., Chen, D., Yu, F.,
  Zhao, H., Yang, J., et~al.
\newblock {Wan}: Open and advanced large-scale video generative models.
\newblock \emph{arXiv preprint arXiv:2503.20314}, 2025.

\bibitem[Tian et~al.(2026)Tian, Zheng, Zheng, Gu, Zang, Qin, Li, Li, Ding, and
  Zhao]{tian2026vtwam}
Tian, S., Zheng, Y., Zheng, Y., Gu, S., Zang, Y., Qin, Y., Li, W., Li, H.,
  Ding, W., and Zhao, D.
\newblock {VT-WAM}: Visual-tactile world action model for contact-rich
  manipulation.
\newblock \emph{arXiv preprint arXiv:2607.02503}, 2026.

\bibitem[Tong et~al.(2026)Tong, Fan, Nguyen, Brown, Zhou, Qian, Zheng,
  Vallaeys, Han, Fergus, et~al.]{tong2026beyond}
Tong, S., Fan, D., Nguyen, J., Brown, E., Zhou, G., Qian, S., Zheng, B.,
  Vallaeys, T., Han, J., Fergus, R., et~al.
\newblock Beyond language modeling: An exploration of multimodal pretraining.
\newblock \emph{arXiv preprint arXiv:2603.03276}, 2026.

\bibitem[Tschannen et~al.(2025)Tschannen, Gritsenko, Wang, Naeem,
  Alabdulmohsin, Parthasarathy, Evans, Beyer, Xia, Mustafa,
  et~al.]{tschannen2025siglip2}
Tschannen, M., Gritsenko, A., Wang, X., Naeem, M.~F., Alabdulmohsin, I.,
  Parthasarathy, N., Evans, T., Beyer, L., Xia, Y., Mustafa, B., et~al.
\newblock {SigLIP 2}: Multilingual vision-language encoders with improved
  semantic understanding, localization, and dense features.
\newblock \emph{arXiv preprint arXiv:2502.14786}, 2025.

\bibitem[Wang et~al.(2026{\natexlab{a}})Wang, Wen, Liu, Xue, Chen, Lin, Chang,
  Guo, Zhuo, Chong, et~al.]{wang2026ewam}
Wang, H., Wen, J., Liu, J., Xue, S., Chen, Z., Lin, M., Chang, Y., Guo, X.,
  Zhuo, Y., Chong, Z., et~al.
\newblock {EWAM}: Emergent depth-wise specialization in a unified embodied
  model -- from semantic understanding through visual foresight to action.
\newblock \emph{arXiv preprint arXiv:2609.39973}, 2026{\natexlab{a}}.

\bibitem[Wang et~al.(2026{\natexlab{b}})Wang, Chen, Zhang, Karaev,
  Sch\"{o}nberger, Labatut, Bojanowski, Novotny, Vedaldi, and
  Rupprecht]{wang2026vggtomega}
Wang, J., Chen, M., Zhang, S., Karaev, N., Sch\"{o}nberger, J., Labatut, P.,
  Bojanowski, P., Novotny, D., Vedaldi, A., and Rupprecht, C.
\newblock {VGGT-$\Omega$}.
\newblock In \emph{Proceedings of the IEEE/CVF Conference on Computer Vision
  and Pattern Recognition (CVPR)}, 2026{\natexlab{b}}.

\bibitem[Wang et~al.(2026{\natexlab{c}})Wang, Zhang, Yang, Luo, Shen, Wu,
  Jiang, and Xu]{wang2026repwam}
Wang, J., Zhang, Q., Yang, S., Luo, Y., Shen, Y., Wu, Z., Jiang, Y.-G., and Xu,
  Y.
\newblock {RepWAM}: World action modeling with representation visual-action
  tokenizers.
\newblock \emph{arXiv preprint arXiv:2606.13674}, 2026{\natexlab{c}}.

\bibitem[Wang et~al.(2026{\natexlab{d}})Wang, An, Zhang, Dai, Xu, Cui, Wang,
  Yang, Chen, Zhou, and Lu]{wang2026glancewam}
Wang, L., An, Z., Zhang, M., Dai, C., Xu, Y., Cui, C., Wang, J., Yang, Z.,
  Chen, Y., Zhou, L., et~al.
\newblock {GlanceWAM}: Sparse test-time imagination for world-action models.
\newblock \emph{arXiv preprint arXiv:2608.23927}, 2026{\natexlab{d}}.

\bibitem[Wang et~al.(2026{\natexlab{e}})Wang, Shi, Fu, He, Liu, Yang, Zhou,
  Fei, Gong, Fu, Shou, Huang, Qiu, and Jiang]{wang2026wamfrontier}
Wang, S., Shi, J., Fu, Z., He, X., Liu, F., Yang, C., Zhou, Y., Fei, Z., Gong,
  J., Fu, J., et~al.
\newblock World action models: The next frontier in embodied {AI}.
\newblock \emph{arXiv preprint arXiv:2605.12090}, 2026{\natexlab{e}}.

\bibitem[Wang et~al.(2026{\natexlab{f}})Wang, Xie, Jia, Xu, Zhang, and
  Yu]{wang2026patchwam}
Wang, T., Xie, Z., Jia, H., Xu, J., Zhang, T., and Yu, K.
\newblock An action is worth one patch: Unified world-action modeling with
  {PatchWAM}.
\newblock \emph{arXiv preprint arXiv:2609.25961}, 2026{\natexlab{f}}.

\bibitem[Wang et~al.(2026{\natexlab{g}})Wang, Huang, Li, Zhang, Liang, Jin,
  Chen, Chi, Zhou, Yu, et~al.]{wang2026openwam}
Wang, Y., Huang, S., Li, M., Zhang, C., Liang, J., Jin, W., Chen, Y., Chi, X.,
  Zhou, D., Yu, Q., et~al.
\newblock {OpenWAM}: An open, modular exploration towards systematic
  world-action model pretraining.
\newblock \emph{arXiv preprint arXiv:2609.07398}, 2026{\natexlab{g}}.

\bibitem[Wen et~al.(2026)Wen, Wang, Shi, Wang, Feng, Zhang, Zhao, Zhang, Ye,
  Chen, Sun, Yang, Yu, Bi, Shi, Liu, Zhan, and Xie]{wen2026machembodied}
Wen, H., Wang, W., Shi, K., Wang, J., Feng, W., Zhang, Y., Zhao, Y., Zhang, X.,
  Ye, N., Chen, X., et~al.
\newblock {MachEmbodied-U0}: Unified understanding and generation model for
  embodied intelligence.
\newblock \emph{arXiv preprint arXiv:2609.25627}, 2026.

\bibitem[Wu et~al.(2026)Wu, You, Zhu, Liu, Huang, Chen, Li, Zhang, Liu, Chu,
  Li, and Zhao]{wu2026tactilewam}
Wu, S., You, L., Zhu, J., Liu, Y., Huang, K., Chen, Y., Li, J., Zhang, C., Liu,
  J., Chu, H., et~al.
\newblock {Tactile-WAM}: Touch-aware world action model with tactile asymmetric
  attention.
\newblock \emph{arXiv preprint arXiv:2606.26663}, 2026.

\bibitem[{Xiaomi Robotics Team} et~al.(2026){Xiaomi Robotics Team}, Guo, Jin,
  Li, Li, Li, Liu, Peng, Qin, Su, Sun, Sun, Suo, Wang, Wang, Wu, Xia, Zhang,
  Zhao, Chen, Chen, He, Li, Li, Li, Qu, Song, Xiang, Xie, Xu, Ye, Ye, Zhao, and
  Zhou]{xiaomi2026robotics1}
{Xiaomi Robotics Team}, Guo, J., Jin, P., Li, J., Li, P., Li, Y., Liu, F.,
  Peng, W., Qin, O., Su, Y., et~al.
\newblock {Xiaomi-Robotics-1}: Scaling vision-language-action models with over
  {100K} hours of real-world trajectories.
\newblock \emph{arXiv preprint arXiv:2607.15330}, 2026.

\bibitem[Xin et~al.(2026)Xin, Zhong, Hu, Guo, Wang, Wang, Liao, Yu, Tian, Yu,
  et~al.]{xin2026prismwam}
Xin, T., Zhong, W., Hu, B., Guo, Z., Wang, L., Wang, Y., Liao, H., Yu, H.,
  Tian, X., Yu, Z., et~al.
\newblock {PrismWAM}: Decoupling state representations in world action models.
\newblock \emph{arXiv preprint arXiv:2610.26564}, 2026.

\bibitem[Yan et~al.(2026)Yan, Li, He, Zhong, Yu, Song, Zhu, Zheng, Du, You,
  Cai, Yan, Zhao, Liu, and Li]{yan2026robustwam}
Yan, H., Li, J., He, J., Zhong, Z., Yu, M., Song, W., Zhu, J., Zheng, Y., Du,
  Y., You, J., et~al.
\newblock {Robust-WAM}: Bridging generative pretraining and semantic foresight
  in world-action models.
\newblock \emph{arXiv preprint arXiv:2608.05903}, 2026.

\bibitem[Yang et~al.(2026{\natexlab{a}})Yang, Song, Wang, Sheng, Fang, Zhou,
  He, Yan, Chen, Sun, et~al.]{yang2026fourdwam}
Yang, L., Song, W., Wang, X., Sheng, P., Fang, Z., Zhou, Z., He, J., Yan, H.,
  Chen, J., Sun, N., et~al.
\newblock {4D-WAM}: Infusing spatiotemporal awareness into world action models
  through trajectory fields.
\newblock \emph{arXiv preprint arXiv:2608.08023}, 2026{\natexlab{a}}.

\bibitem[Yang et~al.(2026{\natexlab{b}})Yang, Mu, Wei, Lu, Li, Xu, Xue, Yuan,
  Lin, Pang, and Xu]{yang2026memorywam}
Yang, S., Mu, J., Wei, T., Lu, C., Li, X., Xu, L., Xue, Z., Yuan, Z., Lin, D.,
  Pang, J., et~al.
\newblock {MemoryWAM}: Efficient world action modeling with persistent memory.
\newblock \emph{arXiv preprint arXiv:2606.20562}, 2026{\natexlab{b}}.

\bibitem[Yao et~al.(2025)Yao, Yang, and Wang]{yao2025reconstruction}
Yao, J., Yang, B., and Wang, X.
\newblock Reconstruction vs. generation: Taming optimization dilemma in latent
  diffusion models.
\newblock In \emph{Proceedings of the IEEE/CVF Conference on Computer Vision
  and Pattern Recognition (CVPR)}, pp.\  15703--15712, June 2025.

\bibitem[Ye et~al.(2026{\natexlab{a}})Ye, Wang, Ni, Huang, Zhao, Li, Li, Li,
  Lv, Liu, Cao, Li, Deng, Mei, Wang, Chen, Zhou, Wang, Chang, Li, Zhou, Ye,
  Liu, and Zhu]{ye2026gigaworldpolicy}
Ye, A., Wang, B., Ni, C., Huang, G., Zhao, G., Li, H., Li, H., Li, J., Lv, J.,
  Liu, J., et~al.
\newblock {GigaWorld-Policy}: An efficient action-centered world--action model.
\newblock \emph{arXiv preprint arXiv:2603.17240}, 2026{\natexlab{a}}.

\bibitem[Ye et~al.(2026{\natexlab{b}})Ye, Ge, Zheng, Gao, Yu, Kurian, Indupuru,
  Tan, Zhu, Xiang, Malik, Lee, Liang, Ranawaka, Gu, Xu, Wang, Hu, Narayan,
  Bjorck, Wang, Kim, Niu, Zheng, Xie, Wu, Wang, Julian, Xu, Du, Chebotar, Reed,
  Kautz, Zhu, Fan, and Jang]{ye2026world}
Ye, S., Ge, Y., Zheng, K., Gao, S., Yu, S., Kurian, G., Indupuru, S., Tan,
  Y.~L., Zhu, C., Xiang, J., et~al.
\newblock World action models are zero-shot policies.
\newblock \emph{arXiv preprint arXiv:2602.15922}, 2026{\natexlab{b}}.

\bibitem[Yu et~al.(2025)Yu, Kwak, Jang, Jeong, Huang, Shin, and
  Xie]{yu2025repa}
Yu, S., Kwak, S., Jang, H., Jeong, J., Huang, J., Shin, J., and Xie, S.
\newblock Representation alignment for generation: Training diffusion
  transformers is easier than you think.
\newblock In \emph{International Conference on Learning Representations}, 2025.

\bibitem[Yuan et~al.(2026{\natexlab{a}})Yuan, Liang, Chen, Wang, Li, Lin,
  Huang, Lei, Zhang, Zhang, Zhang, Fan, Zhou, Peng, Lv, Chen, Yang, Huang, Lin,
  Liu, Zhou, Wu, and Chen]{yuan2026qwenrobotmanip}
Yuan, H., Liang, Z., Chen, A., Wang, Y., Li, H., Lin, P., Huang, Y., Lei, Z.,
  Zhang, T., Zhang, J., et~al.
\newblock {Qwen-RobotManip} technical report: Alignment unlocks scale for
  robotic manipulation foundation models.
\newblock \emph{arXiv preprint arXiv:2606.17846}, 2026{\natexlab{a}}.

\bibitem[Yuan et~al.(2026{\natexlab{b}})Yuan, Dong, Liu, and
  Zhao]{yuan2026fastwam}
Yuan, T., Dong, Z., Liu, Y., and Zhao, H.
\newblock {Fast-WAM}: Do world action models need test-time future imagination?
\newblock \emph{arXiv preprint arXiv:2603.16666}, 2026{\natexlab{b}}.

\bibitem[Zhang et~al.(2026{\natexlab{a}})Zhang, Li, Zhang, Yang, Luo, Li, Wang,
  Wang, Shao, Xu, Zhou, Shen, Jin, Xu, Ma, Liao, Lu, Shi, Wen, Zhao, Tang,
  Wang, Li, Zhu, Cheng, Xue, Zhu, Shen, and Xu]{zhang2026lingbotva2}
Zhang, Q., Li, L., Zhang, L., Yang, S., Luo, Y., Li, S., Wang, R., Wang, J.,
  Shao, J., Xu, G., et~al.
\newblock Native video-action pretraining for generalizable robot control.
\newblock \emph{arXiv preprint arXiv:2607.08639}, 2026{\natexlab{a}}.

\bibitem[Zhang et~al.(2026{\natexlab{b}})Zhang, Zhang, Zhang, Ge, Xue, Liu,
  Ren, Kim, Zhou, Liu, Pakhomov, Zhang, Lin, and Luo]{zhang2026both}
Zhang, S., Zhang, H., Zhang, Z., Ge, C., Xue, S., Liu, S., Ren, M., Kim, S.~Y.,
  Zhou, Y., Liu, Q., et~al.
\newblock Both semantics and reconstruction matter: Making representation
  encoders ready for text-to-image generation and editing.
\newblock In \emph{International Conference on Machine Learning},
  2026{\natexlab{b}}.

\bibitem[Zhang et~al.(2026{\natexlab{c}})Zhang, Liu, Tang, Wang, Wang, Cheng,
  Lin, Wen, Li, Zhan, et~al.]{zhang2026medex}
Zhang, X., Liu, X., Tang, Q., Wang, J., Wang, R., Cheng, Z., Lin, B., Wen, H.,
  Li, M., Zhan, K., et~al.
\newblock {ME-Dex} 1.0: Bringing heterogeneous tactile sensing into world
  action modeling.
\newblock \emph{arXiv preprint arXiv:2609.21449}, 2026{\natexlab{c}}.

\bibitem[Zhang et~al.(2026{\natexlab{d}})Zhang, Zhang, Qi, Zhang, Lin, Zhang,
  Mu, Yang, Zeng, and Jin]{zhang2026imagewam}
Zhang, Y., Zhang, W., Qi, Z., Zhang, H., Lin, H., Zhang, J., Mu, Y., Yang, X.,
  Zeng, W., and Jin, X.
\newblock {ImageWAM}: Do world action models really need video generation, or
  just image editing?
\newblock \emph{arXiv preprint arXiv:2606.19531}, 2026{\natexlab{d}}.

\bibitem[Zhao et~al.(2026)Zhao, Zhang, Su, Wang, Li, Yang, Tay, Ang, and
  Zhu]{zhao2026sgwam}
Zhao, R., Zhang, Z., Su, Y., Wang, W., Li, J., Yang, Z., Tay, F. E.~H., Ang,
  M.~H., and Zhu, H.
\newblock {SG-WAM}: Self-guided world modeling in geometry-aware policy space.
\newblock \emph{arXiv preprint arXiv:2608.01397}, 2026.

\bibitem[Zheng et~al.(2026{\natexlab{a}})Zheng, Ma, Tong, and
  Xie]{zheng2025rae}
Zheng, B., Ma, N., Tong, S., and Xie, S.
\newblock Diffusion transformers with representation autoencoders.
\newblock In \emph{International Conference on Learning Representations},
  2026{\natexlab{a}}.

\bibitem[Zheng et~al.(2025)Zheng, Wang, Reed, Bjorck, Fang, Hu, Jang, Kundalia,
  Lin, Magne, et~al.]{zheng2025flare}
Zheng, R., Wang, J., Reed, S., Bjorck, J., Fang, Y., Hu, F., Jang, J.,
  Kundalia, K., Lin, Z., Magne, L., et~al.
\newblock {FLARE}: Robot learning with implicit world modeling.
\newblock In \emph{Proceedings of The 9th Conference on Robot Learning}, volume
  305 of \emph{Proceedings of Machine Learning Research}, pp.\  3952--3971.
  PMLR, 2025.

\bibitem[Zheng et~al.(2026{\natexlab{b}})Zheng, Li, Wang, Li, Zheng, Su, Gu,
  Zhang, Xing, Tian, Guo, Li, Zhao, Xia, Zhang, Li, Yan, and
  Zhao]{zheng2026phoenix}
Zheng, Y., Li, C., Wang, L., Li, X., Zheng, Y., Su, X., Gu, S., Zhang, Y.,
  Xing, Z., Tian, S., et~al.
\newblock {Phoenix}: Learning scene structure representations for generalizable
  world-action models.
\newblock \emph{arXiv preprint arXiv:2611.24938}, 2026{\natexlab{b}}.

\bibitem[Zhou et~al.(2025{\natexlab{a}})Zhou, Pan, LeCun, and
  Pinto]{zhou2025dinowm}
Zhou, G., Pan, H., LeCun, Y., and Pinto, L.
\newblock {DINO-WM}: World models on pre-trained visual features enable
  zero-shot planning.
\newblock In \emph{Proceedings of the 42nd International Conference on Machine
  Learning}, volume 267 of \emph{Proceedings of Machine Learning Research},
  pp.\  79115--79135. PMLR, 2025{\natexlab{a}}.

\bibitem[Zhou et~al.(2025{\natexlab{b}})Zhou, Xu, Tie, Chen, Zhang, Chu, Zhou,
  and Sun]{zhou2025liberopro}
Zhou, X., Xu, Y., Tie, G., Chen, Y., Zhang, G., Chu, D., Zhou, P., and Sun, L.
\newblock {LIBERO-PRO}: Towards robust and fair evaluation of
  vision-language-action models beyond memorization.
\newblock \emph{arXiv preprint arXiv:2510.03827}, 2025{\natexlab{b}}.

\bibitem[Zhu et~al.(2025)Zhu, Yu, Feng, Burchfiel, Shah, and Gupta]{zhu2025uwm}
Zhu, C., Yu, R., Feng, S., Burchfiel, B., Shah, P., and Gupta, A.
\newblock Unified world models: Coupling video and action diffusion for
  pretraining on large robotic datasets.
\newblock In \emph{Proceedings of Robotics: Science and Systems}, 2025.

\bibitem[Zhu et~al.(2026)Zhu, Zhang, Su, Liu, Wang, Xie, Huang, Ma, He, Wang,
  Wang, Ding, and Xu]{zhu2026dswam}
Zhu, J., Zhang, J., Su, T., Liu, T., Wang, Z., Xie, K., Huang, Z., Ma, C., He,
  Y., Wang, T., et~al.
\newblock {DSWAM}: A dual-system world action foundation model for fine-grained
  robot manipulation.
\newblock \emph{arXiv preprint arXiv:2607.04927}, 2026.

\bibitem[Zou et~al.(2026)Zou, Yao, Jiao, Ma, Zheng, and Gao]{zou2026picawam}
Zou, Y., Yao, Y., Jiao, G., Ma, J., Zheng, G., and Gao, X.
\newblock {PICA-WAM}: Visual perturbation invariance via cross-appearance
  self-alignment in world action models.
\newblock \emph{arXiv preprint arXiv:2610.26813}, 2026.

\end{thebibliography}
\bibliographystyle{icml2025-tr}

\clearpage
\addtocontents{toc}{\protect\contentsgroup{Appendix}}
\addtocontents{toc}{\protect\setcounter{tocdepth}{2}}
\appendix
\makeatletter\setlength{\@fptop}{0pt}\setlength{\@fpsep}{20pt}\makeatother
\columnfloatsfalse
\pdfbookmark[0]{Appendix}{appendix}
{\noindent\LARGE\bfseries Appendix\par}\addvspace{4pt}

\section{Limitations}
\label{app:limitations}

\noindent\textbf{What the comparisons hold fixed.}
We study visual representations within one world--action architecture with
frozen visual encoders. \Cref{sec:single-space,sec:coupling} train both policy
backbones from scratch, each model on a single benchmark at a fixed budget, and
\Cref{sec:transfer} pretrains three models, also from scratch, on about 24,000
hours of robot data, still far less than video generators are trained on.
Each space is compared as it is used, with its encoder's own resolution,
frames, and cameras (Appendix~\ref{app:visual-profiles}); only Wan~VAE's
encoder sees all cameras and earlier frames together.
Representation latents are projected by a frozen PCA, and every pair
reuses the \rev{hyperparameters} tuned on Wan~VAE and DINOv3.
Adapting the encoders,
or pretraining at the scale of video generators, may change which spaces serve
best, alone or together, and tuning each pair may change which coupling serves
it best.

\noindent\textbf{Where generalization is measured.}
\Cref{sec:single-space,sec:coupling} measure generalization in simulation, on
the tasks each policy trains on: under the domain-randomized scenes of
RoboTwin~2.0 and the seven perturbation categories of LIBERO-Plus.
On \newdiff{real robots} (\Cref{sec:transfer}), \newdiff{out of domain means new initial positions in
tube insertion only, with 20 trials per condition}.

\section{Model, Training, and Measurement Details}
\label{app:model-training}

\Cref{tab:training-settings} lists the settings of each benchmark.

\noindent\textbf{Architecture.}
The world Transformer has width 3,072 and the action expert width 1,024; both
have 30 layers with 24 attention heads of 128 channels, so the two can attend
jointly at every layer. Space-specific input and output projections connect each
state space to the world Transformer. Both backbones read the instruction,
encoded by the frozen T5 encoder of Wan2.2~\cite{wan2025}, through
cross-attention; a linear map adds the current proprioception to this context
as one more token.

\noindent\textbf{Training and inference.}
Each training \trdiff{step} consists of two forward passes through the world
Transformer, and the two resulting flow-matching losses are summed
(\Cref{fig:model}). The first pass trains the world Transformer to predict
the future: given the clean current state~$s_0$, it denoises noised copies of
$s_1$ and $s_2$. The second pass trains the action expert under the same
conditions as at inference: $s_1$ and $s_2$ are replaced by pure
noise~\cite{qiu2026making}, and the action expert denoises~$a$ while
attending to the world Transformer at every layer. Because the true future
states are never available to the action expert, it has to infer actions from
the world Transformer's own prediction of $s_1$ and $s_2$. The model thus
acts as an implicit inverse dynamics model~\cite{hu2025vpp,guo2026vpp2}.
At inference, the policy encodes the current frames and runs the world
Transformer once, as in the second training pass, caching the keys and
values of every layer. The action expert then denoises the action chunk from
this cache in ten steps. No future state is generated iteratively or decoded
into images.

\noindent\textbf{Forward passes.}
We call the second pass the \emph{action-conditioning pass}. In it, action
tokens attend to all world tokens, current and future, in one masked
attention, while no world token attends to an action token, so the action
loss also trains the world Transformer through this pass.

\noindent\textbf{Initialization.}
A policy trained from scratch starts every weight of both backbones from
random values, including the projections and the action head; only the frozen
encoders and interfaces keep their pretrained or fitted weights. A
\emph{Wan-initialized} policy instead starts its world Transformer from
Wan2.2-TI2V-5B~\cite{wan2025} and its
action expert from Wan weights interpolated to its width. Wan initialization
favors the generator's own latents: over 50k--60k AgiBot \trdiff{steps}, it lowers
the pretraining action loss of Wan~VAE by 8.3\% and raises its Accuracy@0.1 by
3.3 points, whereas it changes the loss of the four representation latents by
$-4.1\%$ to $+1.3\%$ and their Accuracy@0.1 by $-1.2$ to $+1.4$ points. In
closed loop, with the recipe of \Cref{sec:single-space}, Wan initialization
lifts Wan~VAE from 72.0\% to 85.5\% in RoboTwin's clean scenes, from 1.0\% to
12.1\% in its randomized scenes, and from \trdiff{64.0\% to 74.4\%} on LIBERO-Plus.
Under randomization, it still trails SigLIP~2, \mbox{VGGT-$\Omega$}, and
\mbox{V-JEPA}~2.1 trained from scratch; on LIBERO-Plus, it trails only
\mbox{VGGT-$\Omega$}.

\noindent\textbf{Data splits.}
From the 114 tasks of AgiBot World-Beta with at least 520 trajectories of 33
frames or more, we draw 100 tasks and, within each, 500 training and 20
validation trajectories, uniformly at random with seed 42. All cameras and
windows of a trajectory stay in its split, so validation holds out whole
trajectories of the same tasks. Each validation trajectory contributes four
windows, one drawn at random from each quarter of its possible start frames:
80 per task and 8,000 in total, the same for every policy. Visual interfaces
and normalization statistics are fitted on training data only.

\noindent\textbf{Actions and proprioception.}
On every benchmark, a window has the 33 frames, three states, and 32-step
action chunk of \Cref{sec:framework}; at AgiBot's 30\,Hz, it covers about
1.1\,s. An AgiBot action target holds, for each step, the next achieved
end-effector pose of both arms (position and 6D rotation), the two gripper
commands, the base velocity command, and the next waist and head positions;
proprioception holds the joint, gripper, waist, and head positions. LIBERO
policies predict LIBERO's native delta end-effector and gripper actions, and
RoboTwin policies the absolute end-effector poses and grippers of the
dual-arm Aloha-AgileX robot, placed in the AgiBot layout; on both,
proprioception holds the end-effector poses and grippers. Actions and
proprioception are normalized per dimension with training statistics: to
$[-1,1]$ by their range on AgiBot and LIBERO, and to zero mean and unit
variance on RoboTwin.

\begin{figure}[!tb]
  \centering
  \includegraphics[width=\linewidth]{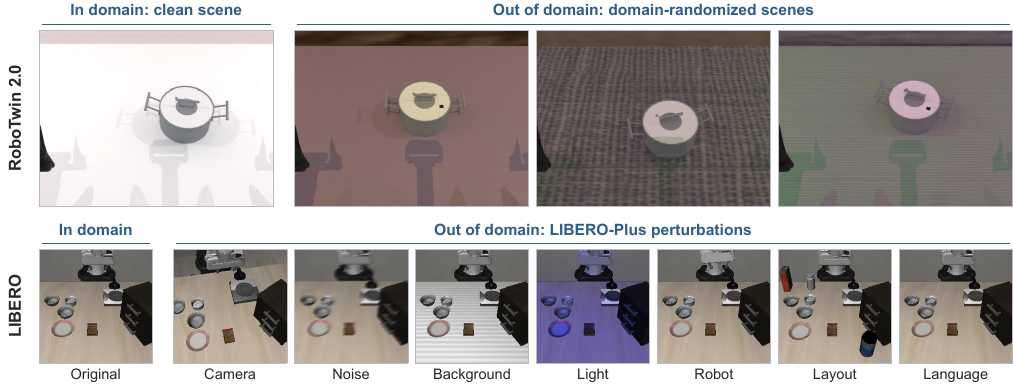}
  \caption{\trdiff{\textbf{In domain and out of domain.} Top: the head camera of the RoboTwin~2.0
    lift-pot task in a clean scene, as in training, and in three domain-randomized scenes. Bottom: the
    agent-view camera of a LIBERO task as trained and under the seven LIBERO-Plus perturbation
    categories; the language perturbation rephrases the instruction and leaves the scene unchanged.}}
  \label{fig:eval-conditions}
\end{figure}

\noindent\textbf{Evaluation and cost.}
C2R's domain-randomized scenes add clutter and vary the background, lighting,
and table height, and C2C and C2R both use RoboTwin's unseen instruction
templates\trdiff{; \Cref{fig:eval-conditions} shows both conditions for one task of each benchmark}. Each policy is evaluated at its final checkpoint: the original
LIBERO evaluation runs each of the 40 tasks for 50 trials, \newdiff{and} LIBERO-Plus runs
each of its 10,030 perturbed tasks once (1,076 to 1,601 in each of seven
categories: camera viewpoint, sensor noise, background, lighting, robot
initial state, object layout, and language instruction)\trdiff{. Following La-JEPA~\cite{clemente2026lajepa}, we use
the original task instructions on the six non-language categories, without the perturbation parameters appended by the
released evaluator (Appendix~\ref{app:released-instructions} reports results with the released instructions). A} LIBERO \newdiff{trial},
original or perturbed, ends after 400 steps, or 700 on LIBERO-Long\newdiff{.}
RoboTwin runs 100
episodes of each of the 50 tasks per condition, admitting a scene only when
its scripted expert completes the task in it. Latency is the
median wall-clock time of 60 calls of the RoboTwin evaluation policy, after
ten warmup calls, on one NVIDIA RTX 5880 Ada GPU in bf16 with batch size 1.
Each call maps a three-camera observation and its instruction to an action
chunk, running every encoder, the world Transformer, and ten action-denoising
steps. Training compute counts dense-equivalent matrix, convolution, and
attention FLOPs (a multiply--accumulate counts as two) over the global batch,
both training passes, and the backward pass, and for Feature Forcing also its
two extra forward passes, but not the frozen encoders: a single-space policy
costs $2.63\times10^{15}$ such FLOPs per \newdiff{AgiBot} \trdiff{training step} with each of the six spaces of
\Cref{sec:single-space}.

\begin{table*}[!tb]
  \centering
  \caption{\textbf{Training and evaluation settings.} Tuning settings train
    for 20,000 AgiBot \trdiff{steps};
    Appendix~\ref{app:action-measurements} gives the checkpoints each AgiBot
    result averages.}
  \label{tab:training-settings}
  \tabsetup
  \begin{tabularx}{\linewidth}{@{}lY{1}Y{1}Y{1}@{}}
    \toprule
    & AgiBot & LIBERO & RoboTwin~2.0 \\
    \midrule
    Tasks per policy & 100 & 40 & 50 \\
    Cameras & 3 & 2 & 3 \\
    Action targets & 26-dimensional & native 7-dimensional & 26-dimensional, 20 used \\
    Proprioception & 20-dimensional & 8-dimensional & 20-dimensional \\
    Actions executed per call & -- & 10 & 24 \\
    Global batch & 128 & 128 & 128 \\
    Learning rate & $10^{-4}$, 5,000 warmup, then constant & $10^{-4}$, 2,170 warmup, cosine to $10^{-6}$
      & $10^{-4}$, 1,500 warmup, cosine to $10^{-6}$ \\
    Training steps & 40,000 & 43,400 & 30,000 \\
    Training seed & 42 & 42 & 42 \\
    \bottomrule
  \end{tabularx}
\end{table*}

\subsection{Action Measurements}
\label{app:action-measurements}

Two action measurements complement closed-loop success, both on the 8,000
AgiBot validation windows: the pretraining action loss and the Accuracy@0.1 of
sampled actions.

\noindent\textbf{Pretraining action loss.}
It evaluates the action term of the training objective, with the training
weighting and reduction, on fixed windows and noise draws:
\begin{equation}
  \mathcal{L}=\frac{1}{4N}\sum_{n=1}^{N}\sum_{r=1}^{4}
  \frac{\omega(\tau_{nr})}{32D}\sum_{j=1}^{32}
  \bigl\lVert u_{\phi,j}\bigl((1-\tau_{nr})\,a_n+\tau_{nr}\,\epsilon'_{nr},
  \,\tau_{nr}\mid H_{\theta,n}\trdiff{,c_n}\bigr)-(\epsilon'_{nrj}-a_{nj})\bigr\rVert^2.
  \label{eq:pretraining-action-loss}
\end{equation}
Here $N=8{,}000$ \trdiff{is the number of} validation windows; $a_n$ is the normalized action chunk of
window $n$, 32 steps of $D=26$ dimensions, all valid in every validation
window; $u_{\phi,j}$ is the velocity that the action expert predicts for step
$j$ from the noisy chunk and the noise level, given the world features
$H_{\theta,n}$ of the action-conditioning pass on the current frames, the
instruction, and the proprioception of window~$n$, as at inference (for
Feature Forcing, with the predicted future of~$B$ in its slot;
Appendix~\ref{app:feature-forcing}). The noise
$\epsilon'_{nr}\sim\mathcal{N}(0,I)$ and the noise level
$\tau_{nr}=5\trdiff{\zeta}/(1+4\trdiff{\zeta})$, $\trdiff{\zeta}\sim\mathcal{U}(0,1)$, follow the training
distribution and are drawn four times per window from one fixed seed (1729),
identically for every policy. The weight
$\omega(\tau)\propto\exp(-2(\tau-\tfrac12)^2)-e^{-1/2}$ is that of the
training objective, normalized to mean one under this distribution. Every
configuration gives the action term the same coefficient, 1.

\noindent\textbf{Sampled actions.}
For each validation window, the policy samples a normalized 32-step chunk
with ten denoising steps from fixed noise. Accuracy@$\delta$ counts a timestep
as correct when every action dimension lies within $\delta$ of the recorded
action~\cite{dyna2026dyna2}. With prediction $\hat a_{ntd}$ and recorded action
$a_{ntd}$ at step $t$ and dimension $d$,
\begin{equation}
  \mathrm{Accuracy}@\delta=\frac{1}{32N}\sum_{n,t}
    \mathbf{1}\Bigl\{\max_{d}\,|\hat a_{ntd}-a_{ntd}|\leq\delta\Bigr\}.
  \label{eq:action-metrics}
\end{equation}
We report $\delta=0.1$: as AgiBot actions are scaled to $[-1,1]$ by their
training range, it is 5\% of a dimension's range.

\noindent\textbf{Averaging.}
Validation measurements are taken every 5,000 \trdiff{training steps}, and an AgiBot result
averages them equally over the 30k, 35k, and 40k checkpoints.
Wan-initialized AgiBot policies use 50k--60k instead, as do the from-scratch
policies compared with them, continued to 60,000 \trdiff{steps}, and coupling tuning
(Appendix~\ref{app:coupling-calibration}) uses 10k--20k; as the learning rate
is constant after warmup, a run trained longer has the same schedule within
these ranges as one that ends there. The \trdiff{step} efficiency of a space
(Appendix~\ref{app:speed-latency}) is 40,000 divided by the number of \trdiff{steps} at which
its pretraining action loss, interpolated linearly between checkpoints,
reaches that of Wan~VAE at the 40k checkpoint.

\subsection{Learning Speed and Latency of the Six Spaces}
\label{app:speed-latency}

Learning speed is measured by the pretraining action loss: a lower loss after
the same number of \trdiff{training steps} indicates faster learning. This measure is
comparable only across flow-matching-only configurations, because the
alignment supervision used by REPA and Feature Forcing can lower the loss
without a corresponding gain in success. Cost is measured by training compute
and inference latency. Training compute counts the FLOPs of training the
policy and excludes the frozen encoders, whose features can be computed once
and reused. Inference latency is the time to predict one action chunk on a
single GPU, including the encoders.

\noindent\textbf{Most representation latents also learn faster, but learning
speed does not predict generalization.} Among the representation latents,
\mbox{V-JEPA}~2.1, \mbox{VGGT-$\Omega$}, and DINOv3 reach the 40k loss of Wan~VAE in fewer
\trdiff{steps}. \mbox{V-JEPA}~2.1 needs only 27,600, a \trdiff{step} efficiency of 1.45;
\mbox{VGGT-$\Omega$} and DINOv3 reach 1.28 and 1.21. SigLIP~2 learns about as
fast as the reconstruction latents (\Cref{fig:single-space-overview}, left).
The two orderings differ: \mbox{V-JEPA}~2.1, the fastest, ranks fourth of the
six spaces on LIBERO-Plus, and SigLIP~2, the slowest representation latent,
ranks second (\Cref{tab:single-space-libero}), as the loss reflects in-domain
rather than out-of-domain success (\Cref{fig:measurement-validity}).

\noindent\textbf{Larger encoders add latency.}
Training compute is the same for every space, since the policy does not
change. At inference, the encoder
matters: a policy call takes about as long with SigLIP~2 and DINOv3, both
ViT-L encoders, as with the reconstruction latents, and about 1.4 and 1.8
times as long with \mbox{V-JEPA}~2.1 and \mbox{VGGT-$\Omega$}, both of about
1B parameters. The median latency of one call is 296 and 316~ms with Wan~VAE
and FLUX.2~AE, 315 and 312~ms with SigLIP~2 and DINOv3, and 427 and 550~ms
with \mbox{V-JEPA}~2.1 and \mbox{VGGT-$\Omega$}. Inference cost follows the
size of the encoder, not the kind of space. SigLIP~2 runs as fast as a
reconstruction latent, yet keeps most of the generalization gain of the best
and slowest space.

\FloatBarrier
\section{Visual Encoders and Interfaces}
\label{app:visual-profiles}

\noindent\textbf{State construction.}
\label{app:state-construction}
For each camera, the nine frames of a window, every fourth of its 33, form
three temporal blocks, one for the current frame and one for each of the two
future states, and each block becomes one state:
\begin{gather}
  \mathcal{T}_0=(o_0),\quad \mathcal{T}_1=(o_1,\ldots,o_4),\quad
  \mathcal{T}_2=(o_5,\ldots,o_8),\nonumber\\
  s_j=Z\!\left(P\!\left(C(E(\mathcal{T}_j))\right)\right).
  \label{eq:state-interface}
\end{gather}
Here the frozen encoder~$E$ builds the feature grid of a block
(\Cref{tab:visual-profiles}), $C$ is the interface, $P$ pools the grid onto the
tokens of the world Transformer, and $Z$ standardizes each channel with training-set
statistics. Except for Wan~VAE, each block and each camera is encoded on its
own, so no encoder sees frames outside its block or images of another camera;
\mbox{V-JEPA}~2.1 and \mbox{VGGT-$\Omega$} receive the current frame repeated into a
four-frame block, and FLUX.2~AE encodes each frame on its own and averages the
frames of each future block. Wan~VAE keeps its causal video encoding, applied
to the camera images tiled into one image per frame, so the latents of a block
also depend on earlier frames and on the other cameras.

\noindent\textbf{Readouts.}
\Cref{tab:visual-profiles} lists the encoder, input, and features of each
representation encoder. DINOv3 and SigLIP~2 normalize each of their four layers
with the encoder's final LayerNorm before concatenating them.

\begin{table*}[!htbp]
  \centering
  \caption{\textbf{How each representation encoder is read out.} Params:
  parameters of the encoder;
  input: side of the square input image in pixels; features: zero-indexed layers,
  concatenated along channels; width: channels of the raw features, which PCA
  compresses to 32; context: what the encoder processes jointly within one
  block of \Cref{eq:state-interface}; block output: how the encoder's outputs
  for the block form its grid. Wan~VAE and FLUX.2~AE keep their native latents
  and are not listed; their encoders have 0.15B and 0.03B parameters.}
  \label{tab:visual-profiles}
  \tabsetup
  \begin{tabularx}{\linewidth}{@{}lcccY{1.15}cY{0.85}c@{}}
    \toprule
    Space & Encoder & Params & Input & Features & Width & Context & Block output \\
    \midrule
    DINOv3 & ViT-L/16 & 0.30B & 224 & Layers 5, 11, 17, 23 & 4,096 & Single frame & Temporal mean \\
    SigLIP~2 & ViT-L/16 & 0.30B & 256 & Layers 5, 11, 17, 23 & 4,096 & Single frame & Temporal mean \\
    \mbox{V-JEPA}~2.1 & ViT-g/16 & 1.01B & 384 & Final layer, normalized & 1,408 & Four-frame clip & Temporal mean \\
    \mbox{VGGT-$\Omega$} & VGGT-$\Omega$-1B & 1.0B & 512 & Layer 11, frame and global & 2,048
      & Four frames as views & Temporal mean \\
    \bottomrule
  \end{tabularx}
\end{table*}

\noindent\textbf{Compressed interfaces.}
PCA keeps the leading 32 principal components of the features, with one basis
shared across cameras and temporal blocks. The S-VAE encoder and decoder each
have three Transformer layers, hidden width 768, and 12 attention heads. The
S-VAE is visual-only: it is trained for 200 epochs to reconstruct the features
alone, with a KL penalty, and policy training uses the posterior mean of its
frozen encoder and discards the decoder. On AgiBot, both interfaces are fitted
on one window from each of the 50,000 training trajectories. They compress the
encoder's native grid to 32 channels before pooling, and within each
PCA/S-VAE pair, encoder weights, readout, temporal construction, and pooling
are identical.
Raw features keep the widths of \Cref{tab:visual-profiles}.

\noindent\textbf{Spatial layout.}
AgiBot states use a $12\times10$ token canvas per temporal block: $8\times10$
positions for the head camera and $4\times5$ for each wrist camera. Wan~VAE encodes one image per frame in which the cameras are tiled in this layout, the head camera at $256\times320$ pixels above the two wrist cameras at $128\times160$ (on LIBERO, two $224\times224$ images side by side); its latents have 48 channels on a grid twice as fine in each direction, which the
world Transformer patchifies $2\times2$ onto the same tokens, so each token
carries 192 values, six times as many as with PCA. FLUX.2~AE packs its
32-channel latents $2\times2$ into 128 channels with its frozen normalization
and pools them onto each camera's grid: 128 values per token, four times as
many as with PCA. The independently trained LIBERO policies use a $7\times14$
canvas per temporal block, $7\times7$ per camera, with interfaces and
normalization fitted on LIBERO training data. The from-scratch RoboTwin
policies use the AgiBot canvas and reuse the AgiBot interfaces with their
channel statistics; their action and proprioception statistics are fitted on
the clean RoboTwin demonstrations.

\noindent\textbf{Reconstruction latents at matched width.}
The main text uses Wan~VAE and FLUX.2~AE in their native form, whose tokens
carry six and four times as many channels as those of the representation
latents. To match the width, we also pass both through the interface of the
representation latents: Wan~VAE encodes each camera on its own, like the other
encoders, and a PCA fitted on AgiBot projects both latents to 32 channels
before pooling. The RoboTwin policies are otherwise trained and evaluated as
in the main text. Both latents still fail almost every randomized episode
(\Cref{tab:matched-width}). \trdiff{Read out at full width instead, the representation encoders still
succeed in 9.3\% to 20.7\% of randomized episodes. Raw features match PCA for \mbox{V-JEPA}~2.1; for
SigLIP~2 and DINOv3, the two widest encoders (4,096 channels), they lose 5.1 and
8.9 points in clean scenes and gain 1.6 and 3.7 points under randomization; for \mbox{VGGT-$\Omega$}
(2,048 channels), they lose 13.7 and 12.9 points.}

\begin{table*}[!htbp]
  \centering
  \caption{\textbf{At matched width, reconstruction latents still fail under
  randomization.} RoboTwin success (\%) in clean (C2C) and randomized (C2R)
  scenes. Native: the latents of the main text; \trdiff{Raw: a representation encoder's features at full
  width;} PCA: projected to 32 channels
  through the interface of the representation latents. Channels: values per
  token.}
  \label{tab:matched-width}
  \tabsetup
  \begin{tabular}{@{}lllrcc@{}}
    \toprule
    & & & & \multicolumn{2}{c}{\colgroup{RoboTwin}} \\
    \cmidrule(l){5-6}
    & Space & Interface & Channels & C2C & C2R \\
    \midrule
    \rowgroup{4}{Recon.} & Wan~VAE & Native & 192 & 72.0 & 1.0 \\
    & & PCA & 32 & 70.7 & 1.4 \\
    \addlinespace[2pt]
    & FLUX.2~AE & Native & 128 & 76.6 & 1.0 \\
    & & PCA & 32 & 78.6 & 1.9 \\
    \midrule
    \rowgroup{8}{Represent.} & SigLIP~2 & Raw & 4,096 & 76.3 & 17.8 \\
    & & PCA & 32 & 81.4 & 16.2 \\
    \addlinespace[2pt]
    & DINOv3 & Raw & 4,096 & 70.8 & 9.8 \\
    & & PCA & 32 & 79.7 & 6.1 \\
    \addlinespace[2pt]
    & \mbox{VGGT-$\Omega$} & Raw & 2,048 & 68.1 & 9.3 \\
    & & PCA & 32 & 81.8 & 22.2 \\
    \addlinespace[2pt]
    & \mbox{V-JEPA}~2.1 & Raw & 1,408 & 84.4 & 20.7 \\
    & & PCA & 32 & 84.3 & 20.5 \\
    \bottomrule
  \end{tabular}
\end{table*}

\FloatBarrier
\section{Couplings}
\label{app:couplings}

Two details complete \Cref{fig:coupling} (top). REPA's projector is a
two-layer MLP with hidden width 2,048, and its alignment loss is the negative
cosine similarity between the projected hidden states of the last world
layer and the frozen features
of~$B$, averaged over the future tokens of the action-conditioning pass.
World-$B$ of Multi-expert has the depth and width of the action expert (30
layers, width 1,024), and the two world Transformers do not attend to each
other.

\begin{table*}[!tb]
  \centering
  \caption{\textbf{Only REPA and Feature Forcing skip the second encoder at
    inference, and only Multi-expert adds a large module.} How each coupling
    uses the second space~$B$ at its tuned setting; the aligning couplings
    above the rule. Added parameters: beyond the model of a single space;
    \trdiff{Training compute: per step,} relative to a single space, on
    Wan~VAE and DINOv3; Encoders: those run at inference.}
  \label{tab:coupling-summary}
  \tabsetup
  \begin{tabularx}{\linewidth}{@{}lL{1.4}L{1.0}L{1.2}Y{0.65}L{1.1}Y{0.8}Y{0.85}@{}}
    \toprule
    Coupling & $B$ in training & $B$ at inference & Action expert reads & Setting & Added parameters & \leavevmode\trdiff{Training compute}
      & Encoders \\
    \midrule
    \tabgrouprow{8}{Aligning couplings}
    REPA & target, aligned in the action-conditioning pass & not used
      & world layers on $A$ & $\lambda=8$ & ${\approx}6.4$M (projector) & 1.01 & $A$ \\
    Feature Forcing & target in both passes; slot input: prediction, zeros, or
      true $B$ (85\%, 10\%, 5\%) & predicted by one extra forward pass
      & world layers on $A$ plus predicted $B$ & $\lambda=8$ & ${\approx}6.5$M (projector, slot)
      & 1.34 & $A$ \\
    \midrule
    \tabgrouprow{8}{Input couplings}
    Fusion & input added to $A$ position by position; predicted & encoded
      & world layers on the merged tokens & $w=1$ & ${<}2$M (projections) & 1.00 & $A$, $B$ \\
    Joint Attention & input as a second token sequence; predicted & encoded
      & world layers on both sequences & $k=24$ & ${<}2$M (projections) & 1.96 & $A$, $B$ \\
    Multi-expert & input to World-$B$; predicted & encoded
      & World-$A$ and World-$B$ & $m=2$ & ${\approx}1.0$B (World-$B$) & 1.24 & $A$, $B$ \\
    \bottomrule
  \end{tabularx}
\end{table*}

\subsection{Feature Forcing}
\label{app:feature-forcing}

Dino Forcing~\cite{ghosh2026dinoforcing} predicts visual features and
conditions generation on its own prediction. Feature Forcing extends it to a
world--action model and to any second space~$B$. Relative to REPA, it adds one
input: a slot that carries a prediction of the future of~$B$ into the world
Transformer. A bias-free linear map projects the slot, the 32 PCA channels
of~$B$ or the 192 latent values of a Wan~VAE token, onto the hidden width and
adds it to the future tokens of~$A$; the current-frame tokens receive nothing. In training, each of the two passes of
a \trdiff{training step} (Appendix~\ref{app:model-training}) is preceded by an extra forward pass on
the same inputs, with an empty slot and without gradients, whose last layer
predicts the future of~$B$ through the REPA projector. The slot of the
following pass holds this stop-gradient prediction for 85\% of the samples,
zeros for 10\%, and the true future features of~$B$ for 5\%, drawn anew for
each pass; both passes are aligned to the true future of~$B$, each with half
of the weight~$\lambda$. At inference, one extra forward pass on the inputs of
the action-conditioning pass, the current frame and a pure-noise future,
predicts the future of~$B$; the action-conditioning pass then runs with this
prediction in the slot, and the action expert denoises actions from its keys
and values. No encoder of~$B$ runs, and no future state is generated
iteratively. We report the pretraining action loss of Feature Forcing as at
inference, with the predicted future of~$B$ in the slot of every sample.

\subsection{Tuning}
\label{app:coupling-calibration}

To keep tuning out of the comparison of pairs, each \rev{hyperparameter} is tuned once, on a
coupling of Wan~VAE ($A$) and DINOv3 ($B$), and reused for every pair. The
$\lambda$ of REPA and of Feature Forcing takes six settings, from 0.25 to 8, and
$w$, $k$, and $m$ take five each (\Cref{fig:coupling}, bottom). Each setting
trains from scratch for 20,000 AgiBot \trdiff{steps}, and we keep the one with the
lowest pretraining action loss, averaged over 10k--20k on validation
trajectories (Appendix~\ref{app:action-measurements}). Within one coupling,
whose settings share the same objectives, this loss is a suitable criterion,
as the diffusion loss is for image generators~\cite{ge2026chimera}: it is
continuous and resolves small differences between settings
\rev{(\Cref{fig:coupling}, bottom)}. For both aligning couplings it falls with $\lambda$
and levels off between 4 and 8; at the selected $\lambda=8$, REPA's pretraining
action loss lies 14\% below that of DINOv3 alone. The settings selected are
$\lambda=8$ for both aligning couplings, $w=1$, $k=24$, and $m=2$
(\Cref{tab:coupling-summary}), and the three input ones continue to 40,000
\trdiff{steps}.

\subsection{Learning Speed}
\label{app:learning-speed}

\begin{table*}[!t]
  \centering
  \caption{\textbf{Under randomization, Feature Forcing succeeds most often in every pair
  with \mbox{V-JEPA}~2.1 as the primary space, and no coupling of Wan~VAE with DINOv3
  reaches DINOv3 alone.} RoboTwin success (\%) in clean
  (C2C) and randomized (C2R) scenes of each pair, alone and under the five
  couplings, and latency of one policy call (ms). \mbox{V-JEPA}~2.1 paired with itself
  (C2C / C2R): REPA 84.1 / 19.5, Feature Forcing 83.9 / 31.1, Fusion 85.2 / 24.2, Joint Attention 84.2 / 22.4, Multi-expert 85.6 / 26.8. Bold:
  best success per column within a pair.}
  \label{tab:coupling-robotwin}
  \tabsetup
  \fontsize{9}{11}\selectfont
  \setlength{\tabcolsep}{3.5pt}
  \begin{tabularx}{\linewidth}{@{}l*{15}{Y{1}}@{}}
    \toprule
    & \multicolumn{3}{c}{\colgroup{\shortstack{V-JEPA~2.1\\+ Wan VAE}}}
    & \multicolumn{3}{c}{\colgroup{\shortstack{V-JEPA~2.1\\+ DINOv3}}}
    & \multicolumn{3}{c}{\colgroup{\shortstack{V-JEPA~2.1\\+ SigLIP~2}}}
    & \multicolumn{3}{c}{\colgroup{\shortstack{V-JEPA~2.1\\+ VGGT-$\Omega$}}}
    & \multicolumn{3}{c}{\colgroup{\shortstack{Wan VAE\\+ DINOv3}}} \\
    \cmidrule(lr){2-4}\cmidrule(lr){5-7}\cmidrule(lr){8-10}\cmidrule(lr){11-13}\cmidrule(l){14-16}
    & C2C & C2R & ms & C2C & C2R & ms & C2C & C2R & ms & C2C & C2R & ms & C2C & C2R & ms \\
    \midrule
    $A$ alone & 84.3 & 20.5 & 427 & 84.3 & 20.5 & 427 & 84.3 & 20.5 & 427 & 84.3 & 20.5 & 427 & 72.0 & 1.0 & 296 \\
    $B$ alone & 72.0 & 1.0 & 296 & 79.7 & 6.1 & 312 & 81.4 & 16.2 & 315 & 81.8 & 22.2 & 550 & 79.7 & \textbf{6.1} & 312 \\
    \midrule
    REPA & 85.1 & 29.4 & 458 & \textbf{87.4} & 26.8 & 439 & 85.8 & 25.4 & 458 & \textbf{86.6} & 25.5 & 449 & 77.8 & 2.2 & 286 \\
    Feature Forcing & \textbf{86.4} & \textbf{33.0} & 467 & 85.8 & \textbf{35.8} & 498 & 85.3 & \textbf{34.3} & 480 & 85.5 & \textbf{35.3} & 481 & 80.5 & 2.3 & 319 \\
    Fusion & 82.4 & 2.4 & 449 & 84.3 & 13.6 & 478 & 85.6 & 22.6 & 487 & 83.4 & 23.6 & 746 & 81.5 & 3.7 & 317 \\
    Joint Attention & 84.6 & 4.1 & 493 & 85.4 & 18.5 & 502 & \textbf{86.8} & 25.8 & 516 & 84.7 & 29.1 & 801 & 83.7 & 3.8 & 355 \\
    Multi-expert & 85.0 & 16.5 & 477 & 84.6 & 13.1 & 477 & 86.6 & 25.1 & 497 & 85.7 & 27.0 & 766 & \textbf{83.8} & 1.6 & 350 \\
    \bottomrule
  \end{tabularx}

\end{table*}

\noindent\textbf{A second space as an input does not speed up learning.}
At the same number of \trdiff{training steps}, the three input couplings, which train
without alignment supervision, stay close to the faster of their two spaces:
over the five pairs of \Cref{tab:coupling-robotwin}, their pretraining action
loss lies from 2.8\% below to 1.4\% above that of the faster space alone.
Their training compute for a given loss therefore follows their cost per \trdiff{step}:
on Wan~VAE and DINOv3, Fusion ends 0.8\% above DINOv3 alone, and Joint
Attention and Multi-expert need 1.86 and 1.07 times its training compute to
reach its 40k loss. The aligning couplings lower
the loss further, but through supervision that the other configurations do
not receive, so we do not read their loss as learning speed
(\Cref{sec:measurements}).

\subsection{RoboTwin Results by Pair}
\label{app:coupling-robotwin}

\Cref{tab:coupling-robotwin} lists the RoboTwin success plotted in
\Cref{fig:coupling-success}, adds the pair of Wan~VAE and DINOv3 on which the
\rev{hyperparameters} were tuned, and gives the end-to-end median latency of one policy call;
\mbox{V-JEPA}~2.1 alone and its REPA policies, which run the same computation,
measure 427 to 458~ms.

\subsection[LIBERO Results by Pair and Perturbation Category]{\texorpdfstring{\trdiff{LIBERO Results by Pair and Perturbation Category}}{LIBERO Results by Pair and Perturbation Category}}
\label{app:coupling-categories}

\trdiff{\Cref{tab:coupling-panel} breaks the LIBERO-Plus success of 30 combinations
of eight pairs down by perturbation category and adds success on the original
LIBERO tasks. Its swapped REPA and Feature Forcing rows align \mbox{V-JEPA}~2.1 to
Wan~VAE (\Cref{tab:coupling-complement}). With \mbox{V-JEPA}~2.1 as the primary space, every coupling
improves on it alone. As on RoboTwin, the aligning couplings exceed both spaces when the second space
is Wan~VAE or DINOv3; with \mbox{VGGT-$\Omega$}, the strongest single space on LIBERO-Plus, the input
couplings match or slightly exceed it alone, whereas the aligning couplings do not. \newdiff{Overall, the
two families differ less than on RoboTwin: with \mbox{V-JEPA}~2.1 as the primary space, the aligning
couplings succeed in 71.6\% to 77.3\% of trials and the input couplings in 74.3\% to 77.1\%.}}

\begin{table*}[!tb]
  \centering\trcolor
  \caption{\textbf{On LIBERO-Plus, 17 of the 30 combinations
  exceed both of their spaces by more than two points.} LIBERO success
  (\%) of eight pairs, alone and combined at the tuned settings, by LIBERO-Plus
  perturbation category and overall, and on the original tasks, as in
  \Cref{tab:single-space-libero}; swapped rows exchange $A$ and $B$. Parentheses: change against the
  better space alone (\textcolor[HTML]{2E7D32}{green}: higher;
  \textcolor[HTML]{C62828}{red}: lower). Bold: best per column
  within a block.}
  \label{tab:coupling-panel}
  \tabsetup
  \fontsize{9}{11}\selectfont
  \setlength{\tabcolsep}{3pt}
  \begin{tabularx}{\linewidth}{@{}>{\raggedright\arraybackslash}p{1.45in}Y{0.85}Y{0.7}Y{1.35}Y{0.7}Y{0.75}Y{0.8}Y{1.2}Y{1.4}Y{1.25}@{}}
    \toprule
    & \multicolumn{8}{c}{\colgroup{LIBERO-Plus, out of domain}} & \multicolumn{1}{c}{\colgroup{LIBERO}} \\
    \cmidrule(lr){2-9}\cmidrule(l){10-10}
    Configuration & Camera & Noise & Background & Light & Robot & Layout & Language & Overall & Original \\
    \midrule
    \tabgrouprow{10}{Wan VAE ($A$) + DINOv3 ($B$)}
    Wan VAE & 44.7 & 72.1 & 22.9 & 84.1 & 74.1 & 72.7 & 70.9 & 64.0 & 94.5 \\
    DINOv3 & \textbf{68.0} & 82.3 & 56.8 & 93.0 & 44.3 & 75.8 & 80.5 & 71.4 & 97.2 \\
    REPA & 44.3 & 68.3 & 24.2 & 87.2 & 74.5 & 74.4 & 83.1 & 66.1\,{\fontsize{7.5}{9}\selectfont\textcolor[HTML]{C62828}{($-$5.3)}} & 95.5\,{\fontsize{7.5}{9}\selectfont\textcolor[HTML]{C62828}{($-$1.7)}} \\
    Feature Forcing & 31.3 & 72.4 & 32.7 & 86.8 & \textbf{82.1} & 75.9 & 84.8 & 67.2\,{\fontsize{7.5}{9}\selectfont\textcolor[HTML]{C62828}{($-$4.2)}} & \textbf{97.8}\,{\fontsize{7.5}{9}\selectfont\textcolor[HTML]{2E7D32}{(+0.6)}} \\
    Fusion & 54.7 & 84.4 & \textbf{63.2} & 96.3 & 74.0 & \textbf{79.1} & \textbf{85.8} & 76.5\,{\fontsize{7.5}{9}\selectfont\textcolor[HTML]{2E7D32}{(+5.1)}} & 97.5\,{\fontsize{7.5}{9}\selectfont\textcolor[HTML]{2E7D32}{(+0.3)}} \\
    Joint Attention & 55.8 & \textbf{89.0} & 61.9 & \textbf{97.7} & 72.8 & \textbf{79.1} & 82.2 & \textbf{76.8}\,{\fontsize{7.5}{9}\selectfont\textcolor[HTML]{2E7D32}{(+5.4)}} & 97.6\,{\fontsize{7.5}{9}\selectfont\textcolor[HTML]{2E7D32}{(+0.4)}} \\
    Multi-expert & 59.1 & 85.6 & 50.0 & 90.9 & 72.3 & 77.4 & 83.0 & 74.4\,{\fontsize{7.5}{9}\selectfont\textcolor[HTML]{2E7D32}{(+3.0)}} & 97.7\,{\fontsize{7.5}{9}\selectfont\textcolor[HTML]{2E7D32}{(+0.5)}} \\
    \midrule
    \tabgrouprow{10}{V-JEPA~2.1 ($A$) + DINOv3 ($B$)}
    V-JEPA~2.1 & 55.7 & 84.4 & 54.6 & 97.0 & 48.4 & 77.8 & 82.4 & 71.2 & 98.0 \\
    DINOv3 & 68.0 & 82.3 & 56.8 & 93.0 & 44.3 & 75.8 & 80.5 & 71.4 & 97.2 \\
    REPA & 57.4 & 86.6 & 58.7 & \textbf{97.8} & 63.6 & 77.0 & 87.3 & \textbf{75.3}\,{\fontsize{7.5}{9}\selectfont\textcolor[HTML]{2E7D32}{(+3.9)}} & 97.6\,{\fontsize{7.5}{9}\selectfont\textcolor[HTML]{C62828}{($-$0.4)}} \\
    Feature Forcing & 43.4 & 86.1 & \textbf{67.2} & 96.8 & \textbf{66.2} & 76.9 & 85.2 & 73.9\,{\fontsize{7.5}{9}\selectfont\textcolor[HTML]{2E7D32}{(+2.5)}} & 97.6\,{\fontsize{7.5}{9}\selectfont\textcolor[HTML]{C62828}{($-$0.4)}} \\
    Fusion & 67.0 & 84.8 & 56.2 & 95.8 & 54.8 & \textbf{79.7} & 82.8 & 74.4\,{\fontsize{7.5}{9}\selectfont\textcolor[HTML]{2E7D32}{(+3.0)}} & \textbf{98.5}\,{\fontsize{7.5}{9}\selectfont\textcolor[HTML]{2E7D32}{(+0.5)}} \\
    Joint Attention & \textbf{71.4} & \textbf{89.3} & 47.7 & 96.9 & 50.8 & 77.3 & \textbf{87.4} & 74.8\,{\fontsize{7.5}{9}\selectfont\textcolor[HTML]{2E7D32}{(+3.4)}} & 98.3\,{\fontsize{7.5}{9}\selectfont\textcolor[HTML]{2E7D32}{(+0.3)}} \\
    Multi-expert & 66.9 & 86.1 & 60.6 & 93.6 & 48.6 & 78.9 & 86.1 & 74.3\,{\fontsize{7.5}{9}\selectfont\textcolor[HTML]{2E7D32}{(+2.9)}} & 97.4\,{\fontsize{7.5}{9}\selectfont\textcolor[HTML]{C62828}{($-$0.6)}} \\
    \midrule
    \tabgrouprow{10}{V-JEPA~2.1 ($A$) + VGGT-$\Omega$ ($B$)}
    V-JEPA~2.1 & 55.7 & 84.4 & 54.6 & 97.0 & 48.4 & 77.8 & 82.4 & 71.2 & 98.0 \\
    VGGT-$\Omega$ & 64.9 & 84.6 & \textbf{84.6} & 89.6 & 44.5 & 80.1 & 85.1 & 75.2 & 97.8 \\
    REPA & 52.5 & 86.6 & 63.0 & 95.2 & 65.8 & 76.9 & \textbf{87.2} & 75.0\,{\fontsize{7.5}{9}\selectfont\textcolor[HTML]{C62828}{($-$0.2)}} & 97.5\,{\fontsize{7.5}{9}\selectfont\textcolor[HTML]{C62828}{($-$0.5)}} \\
    Feature Forcing & 38.1 & 84.3 & 68.4 & 96.8 & \textbf{66.3} & 75.0 & 78.4 & 71.6\,{\fontsize{7.5}{9}\selectfont\textcolor[HTML]{C62828}{($-$3.6)}} & 97.4\,{\fontsize{7.5}{9}\selectfont\textcolor[HTML]{C62828}{($-$0.6)}} \\
    Fusion & 67.9 & 88.9 & 66.0 & \textbf{99.0} & 51.2 & \textbf{83.1} & 85.3 & 77.0\,{\fontsize{7.5}{9}\selectfont\textcolor[HTML]{2E7D32}{(+1.8)}} & \textbf{99.0}\,{\fontsize{7.5}{9}\selectfont\textcolor[HTML]{2E7D32}{(+1.0)}} \\
    Joint Attention & \textbf{69.7} & 89.7 & 65.2 & 98.1 & 45.9 & 81.6 & 80.0 & 75.4\,{\fontsize{7.5}{9}\selectfont\textcolor[HTML]{2E7D32}{(+0.2)}} & 98.0\,{\fontsize{7.5}{9}\selectfont(0.0)} \\
    Multi-expert & 67.9 & \textbf{90.6} & 72.6 & 97.6 & 51.8 & 79.5 & 83.7 & \textbf{77.1}\,{\fontsize{7.5}{9}\selectfont\textcolor[HTML]{2E7D32}{(+1.9)}} & 98.5\,{\fontsize{7.5}{9}\selectfont\textcolor[HTML]{2E7D32}{(+0.5)}} \\
    \midrule
    \tabgrouprow{10}{Wan VAE ($A$) + VGGT-$\Omega$ ($B$)}
    Wan VAE & 44.7 & 72.1 & 22.9 & 84.1 & 74.1 & 72.7 & 70.9 & 64.0 & 94.5 \\
    VGGT-$\Omega$ & \textbf{64.9} & 84.6 & \textbf{84.6} & 89.6 & 44.5 & 80.1 & 85.1 & 75.2 & 97.8 \\
    REPA & 30.8 & 62.5 & 15.1 & 86.3 & 72.3 & 73.2 & 80.4 & 61.0\,{\fontsize{7.5}{9}\selectfont\textcolor[HTML]{C62828}{($-$14.2)}} & 94.8\,{\fontsize{7.5}{9}\selectfont\textcolor[HTML]{C62828}{($-$3.0)}} \\
    Feature Forcing & 28.5 & 74.8 & 30.1 & 81.5 & \textbf{80.8} & 78.8 & 80.0 & 65.7\,{\fontsize{7.5}{9}\selectfont\textcolor[HTML]{C62828}{($-$9.5)}} & 97.7\,{\fontsize{7.5}{9}\selectfont\textcolor[HTML]{C62828}{($-$0.1)}} \\
    Fusion & 55.8 & 84.5 & 66.9 & 96.0 & 74.8 & 80.5 & 85.1 & 77.3\,{\fontsize{7.5}{9}\selectfont\textcolor[HTML]{2E7D32}{(+2.1)}} & \textbf{98.4}\,{\fontsize{7.5}{9}\selectfont\textcolor[HTML]{2E7D32}{(+0.6)}} \\
    Joint Attention & 60.7 & \textbf{89.3} & 75.8 & \textbf{96.4} & 74.8 & \textbf{82.0} & \textbf{86.1} & \textbf{80.2}\,{\fontsize{7.5}{9}\selectfont\textcolor[HTML]{2E7D32}{(+5.0)}} & 98.1\,{\fontsize{7.5}{9}\selectfont\textcolor[HTML]{2E7D32}{(+0.3)}} \\
    Multi-expert & 53.6 & 85.7 & 54.1 & 94.1 & 74.3 & 78.0 & 82.0 & 74.6\,{\fontsize{7.5}{9}\selectfont\textcolor[HTML]{C62828}{($-$0.6)}} & 97.9\,{\fontsize{7.5}{9}\selectfont\textcolor[HTML]{2E7D32}{(+0.1)}} \\
    \bottomrule
  \end{tabularx}

\end{table*}

\begin{table*}[!tb]
  \ContinuedFloat
  \centering\trcolor
  \caption[]{\textbf{On LIBERO-Plus, 17 of the 30 combinations exceed both of their spaces by more than two
  points} (continued).}
  \tabsetup
  \fontsize{9}{11}\selectfont
  \setlength{\tabcolsep}{3pt}
  \begin{tabularx}{\linewidth}{@{}>{\raggedright\arraybackslash}p{1.45in}Y{0.85}Y{0.7}Y{1.35}Y{0.7}Y{0.75}Y{0.8}Y{1.2}Y{1.4}Y{1.25}@{}}
    \toprule
    & \multicolumn{8}{c}{\colgroup{LIBERO-Plus, out of domain}} & \multicolumn{1}{c}{\colgroup{LIBERO}} \\
    \cmidrule(lr){2-9}\cmidrule(l){10-10}
    Configuration & Camera & Noise & Background & Light & Robot & Layout & Language & Overall & Original \\
    \midrule
    \tabgrouprow{10}{Wan VAE ($A$) + V-JEPA~2.1 ($B$)}
    Wan VAE & 44.7 & 72.1 & 22.9 & 84.1 & 74.1 & 72.7 & 70.9 & 64.0 & 94.5 \\
    V-JEPA~2.1 & 55.7 & 84.4 & 54.6 & 97.0 & 48.4 & 77.8 & 82.4 & 71.2 & 98.0 \\
    REPA & 46.3 & 67.4 & 18.6 & 77.8 & \textbf{77.0} & 72.1 & 70.2 & 62.6\,{\fontsize{7.5}{9}\selectfont\textcolor[HTML]{C62828}{($-$8.6)}} & 95.1\,{\fontsize{7.5}{9}\selectfont\textcolor[HTML]{C62828}{($-$2.9)}} \\
    REPA, swapped & 46.5 & 85.3 & 69.0 & 98.1 & 72.6 & 79.9 & 84.5 & 75.9\,{\fontsize{7.5}{9}\selectfont\textcolor[HTML]{2E7D32}{(+4.7)}} & 98.1\,{\fontsize{7.5}{9}\selectfont\textcolor[HTML]{2E7D32}{(+0.1)}} \\
    Feature Forcing, swapped & 48.3 & 88.4 & \textbf{73.9} & 97.0 & 73.7 & 79.5 & 84.8 & 77.3\,{\fontsize{7.5}{9}\selectfont\textcolor[HTML]{2E7D32}{(+6.1)}} & 97.8\,{\fontsize{7.5}{9}\selectfont\textcolor[HTML]{C62828}{($-$0.2)}} \\
    Fusion & 57.5 & 88.1 & 51.6 & 94.7 & 72.3 & 79.6 & 82.6 & 75.5\,{\fontsize{7.5}{9}\selectfont\textcolor[HTML]{2E7D32}{(+4.3)}} & 97.3\,{\fontsize{7.5}{9}\selectfont\textcolor[HTML]{C62828}{($-$0.7)}} \\
    Joint Attention & \textbf{59.0} & \textbf{92.7} & 63.9 & \textbf{99.6} & 75.7 & \textbf{80.7} & 83.7 & \textbf{79.2}\,{\fontsize{7.5}{9}\selectfont\textcolor[HTML]{2E7D32}{(+8.0)}} & \textbf{98.2}\,{\fontsize{7.5}{9}\selectfont\textcolor[HTML]{2E7D32}{(+0.2)}} \\
    Multi-expert & 55.0 & 86.8 & 51.2 & 95.5 & 72.7 & 76.2 & \textbf{85.2} & 74.9\,{\fontsize{7.5}{9}\selectfont\textcolor[HTML]{2E7D32}{(+3.7)}} & 98.0\,{\fontsize{7.5}{9}\selectfont(0.0)} \\
    Multi-expert, swapped & 54.2 & 84.6 & 54.5 & 97.5 & 74.0 & 78.9 & 84.3 & 75.4\,{\fontsize{7.5}{9}\selectfont\textcolor[HTML]{2E7D32}{(+4.2)}} & 97.3\,{\fontsize{7.5}{9}\selectfont\textcolor[HTML]{C62828}{($-$0.7)}} \\
    \midrule
    \tabgrouprow{10}{Wan VAE ($A$) + SigLIP~2 ($B$)}
    Wan VAE & 44.7 & 72.1 & 22.9 & 84.1 & 74.1 & 72.7 & 70.9 & 64.0 & 94.5 \\
    SigLIP~2 & \textbf{46.7} & 84.1 & \textbf{88.1} & \textbf{98.1} & 47.8 & \textbf{77.4} & \textbf{83.1} & 73.4 & \textbf{97.9} \\
    Fusion & 39.6 & \textbf{88.5} & 70.4 & 95.7 & \textbf{75.5} & 76.7 & 82.4 & \textbf{74.9}\,{\fontsize{7.5}{9}\selectfont\textcolor[HTML]{2E7D32}{(+1.5)}} & 97.7\,{\fontsize{7.5}{9}\selectfont\textcolor[HTML]{C62828}{($-$0.2)}} \\
    \midrule
    \tabgrouprow{10}{V-JEPA~2.1 ($A$) + SigLIP~2 ($B$)}
    V-JEPA~2.1 & 55.7 & 84.4 & 54.6 & 97.0 & 48.4 & 77.8 & 82.4 & 71.2 & 98.0 \\
    SigLIP~2 & 46.7 & 84.1 & \textbf{88.1} & 98.1 & 47.8 & 77.4 & 83.1 & 73.4 & 97.9 \\
    Fusion & \textbf{59.5} & \textbf{88.2} & 72.7 & \textbf{98.7} & \textbf{52.1} & \textbf{80.1} & \textbf{86.5} & \textbf{76.1}\,{\fontsize{7.5}{9}\selectfont\textcolor[HTML]{2E7D32}{(+2.7)}} & \textbf{98.3}\,{\fontsize{7.5}{9}\selectfont\textcolor[HTML]{2E7D32}{(+0.3)}} \\
    \midrule
    \tabgrouprow{10}{DINOv3 ($A$) + SigLIP~2 ($B$)}
    DINOv3 & \textbf{68.0} & 82.3 & 56.8 & 93.0 & 44.3 & 75.8 & 80.5 & 71.4 & 97.2 \\
    SigLIP~2 & 46.7 & \textbf{84.1} & \textbf{88.1} & \textbf{98.1} & 47.8 & \textbf{77.4} & 83.1 & \textbf{73.4} & \textbf{97.9} \\
    Fusion & 62.4 & 79.2 & 65.2 & 92.9 & \textbf{52.8} & 76.9 & \textbf{87.2} & \textbf{73.4}\,{\fontsize{7.5}{9}\selectfont(0.0)} & 97.6\,{\fontsize{7.5}{9}\selectfont\textcolor[HTML]{C62828}{($-$0.3)}} \\
    \bottomrule
  \end{tabularx}

\end{table*}

\section{Pretraining}
\label{app:pretraining}

\noindent\textbf{Actions and proprioception.} For each arm, the action is the
end-effector position and 6D rotation relative to the pose observed at the
start of the chunk, expressed in that pose's frame, together with the
gripper opening; such relative poses do not depend on a robot's
base frame, so one convention serves all ten embodiments.
Proprioception holds absolute end-effector poses and gripper openings;
both are scaled to $[-1,1]$ with ranges from training windows of each
robot setup, actions per chunk step. As on AgiBot, a window spans 33 frames at
30\,Hz with 32 action steps, and its three cameras share one canvas
(Appendix~\ref{app:state-construction}); 15\,Hz recordings are resampled,
and each embodiment contributes windows in proportion to its hours.

\noindent\textbf{Training.} Wan~VAE keeps its native latents, \mbox{V-JEPA}~2.1 is projected
by the PCA of \Cref{sec:interfaces}, refitted on 50,000
pretraining windows, and Feature Forcing keeps the alignment weight tuned in
\Cref{sec:coupling} ($\lambda=8$).
The three models share \newdiff{a global batch of 512 windows until 270,000 steps and 1,024 windows thereafter, with} one learning-rate schedule: $10^{-4}$ after 5,000
\trdiff{warmup steps}, constant until \newdiff{450,000 steps}, then decayed linearly to
$10^{-6}$ at \newdiff{500,000}.

\noindent\textbf{Fine-tuning.} On RoboTwin~2.0, each pretrained model is fine-tuned
\rev{following the practice of OpenWAM~\cite{wang2026openwam} and SLA~\cite{li2026sla}, with a fresh
optimizer, \newdiff{color-jitter augmentation,} and the learning-rate schedule of
\Cref{tab:training-settings}, for} 30,000 \trdiff{steps} of 256
windows from the clean demonstrations, at RoboTwin's native 50\,Hz rather than the 30\,Hz of
pretraining. All weights trained in pretraining carry over except the
proprioception encoder, which is newly initialized; for Feature Forcing, they
include the REPA projector and the slot's linear map
(Appendix~\ref{app:feature-forcing}). Actions and proprioception follow the pretraining
convention above; actions are standardized per chunk step to zero mean and
unit variance, with statistics fitted once on the demonstrations and shared by
the three models. At evaluation, the predicted relative targets are composed
with the pose observed at the start of each chunk.
On LIBERO and RoboCasa\newdiff{-Panda}, both single-arm benchmarks, each pretrained model
predicts the benchmark's native 7-dimensional end-effector and gripper actions
through its action head, again with a newly initialized proprioception encoder \newdiff{and color-jitter
augmentation}, and actions and proprioception are scaled to $[-1,1]$ by their range in the
demonstrations. LIBERO and RoboCasa fine-tuning run for 21,700 and 30,000
\trdiff{steps} of 128 windows, the latter on the 1,199 demonstrations of 24
kitchen tasks released with Cosmos Policy~\cite{kim2026cosmospolicy}.
LIBERO-PRO~\cite{zhou2025liberopro} evaluates each LIBERO policy on \newdiff{50 trials} for each of
the 40 tasks under each \newdiff{perturbation. \Cref{tab:pretraining-before-after} averages the object,
position, semantic, and task perturbations (8,000 trials), the four on which the models trained on the
benchmark alone were evaluated. Under all five, with the environment perturbation (10,000 trials), the
pretrained Wan~VAE, \mbox{V-JEPA}~2.1, and coupled models succeed in 55.3\%, 53.1\%, and 57.0\%.}
RoboCasa is
evaluated as in Cosmos Policy, on 50 episodes per task for each of three seeds; three of these 3,600
episodes fail to load for every model and are left out. On the bimanual RoboDojo
\trdiff{benchmark}~\cite{chen2026robodojo}, each pretrained model is fine-tuned following
OpenWAM~\cite{wang2026openwam} on the 3,500 simulated demonstrations of 35 tasks, with \newdiff{the
same total number of training windows} (15,000 \trdiff{steps} of 1,024 \newdiff{windows versus}
60,000 of 256) and actions in the pretraining convention. It is deployed as on RoboTwin and scored
\newdiff{under the official RoboDojo simulation evaluation protocol} on the 54 runnable tasks with
three seeds (6,300 episodes) by the leaderboard's overall score, the mean of its five dimensions.

\noindent\textbf{\newdiff{Prior methods.}} \newdiff{In \Cref{fig:pretraining-sota}, the published
RoboTwin and RoboDojo results come from PrismWAM~\cite{xin2026prismwam} (their Table~1) except as noted
below: Spatial Forcing, GigaBrain-0.7~\cite{gigabrain2026gigabrain07}, and
UniWAM~\cite{song2026uniwam} on RoboTwin come from SLA~\cite{li2026sla} (their Table~3), while
MachEmbodied-U0~\cite{wen2026machembodied} (17.8) and Xiaomi-Robotics-1~\cite{xiaomi2026robotics1}
(20.1) come from the RoboDojo leaderboard. On RoboDojo, whose five-dimension score includes a memory
dimension, the panel compares memory-free policies, those acting on the current RGB observation
alone, and leaves out memory-augmented policies, depth-based models, and agent-track systems. The RoboCasa results come from SLA~\cite{li2026sla}
(their Table~4), except $\pi_{0.5}$ and GR00T-N1.6~\cite{nvidia2025gr00tn16}, which come from
Xiaomi-Robotics-1~\cite{xiaomi2026robotics1} (their Table~2);} \trdiff{GR00T-N1, DreamGen, FLARE, $\pi_0$,
\newdiff{$\pi_{0.5}$,} GR00T-N1.5, \newdiff{GR00T-N1.6,} and Video Policy train on 300 demonstrations
per task, UWM on 1,000, and \newdiff{Cosmos Policy and our models on 50}. On LIBERO-Plus, the results
of Fast-WAM and $\pi_{0.5}$ come from MiniWAM~\cite{chen2026miniwam} and those of StarVLA,
\newdiff{ImageWAM~\cite{zhang2026imagewam},} Cosmos Policy\newdiff{, and
$\pi$-JEPA-WAM~\cite{lin2026jepawam}} from La-JEPA~\cite{clemente2026lajepa}, both evaluated with the
original instructions; the remaining published results ($\dagger$ in \Cref{fig:pretraining-sota}, from
PrismWAM Table~2) use the released instructions (Appendix~\ref{app:released-instructions}).}

\noindent\textbf{\newdiff{Real robots.}} \newdiff{We evaluate on two dual-arm platforms
(\Cref{fig:real-robot-photos}).} The \newdiff{Franka} platform has two Franka Research~3 arms with
Robotiq 2F-85 grippers, two wrist RealSense D405 cameras, and a third-view RealSense D435; its
embodiment is absent from pretraining. \newdiff{For test-tube insertion,} each pretrained model is
fine-tuned for 10,000 \trdiff{steps of 128 windows} on 46 demonstrations \newdiff{(36,818 frames at
30\,Hz)} in the pretraining relative end-effector convention, and \trdiff{the final checkpoint} is
tested for \newdiff{20 trials each} from demonstrated (in domain) and new (out of domain) positions.
\newdiff{The second platform is a tabletop dual-arm ARX~X5 with two wrist cameras and one
third-person camera (Jieruiweitong DCXG20030). The pretraining data include end-effector
trajectories of the ARX~Lift2, but on this platform the policies control joints: the action holds
the arm joint positions relative to the start of the chunk and the absolute gripper openings, 14 of
the 26 action dimensions, standardized per chunk step, and the 14-dimensional proprioception encoder
is newly initialized. The three models train on the same 488 towel-folding trajectories, 190 human
demonstrations and 298 human-corrected ones (413,327 frames at 30\,Hz). Each pretrained model is
fine-tuned for 24,000 steps of 128 windows, about seven epochs, and predicts 32-step chunks in
ten denoising steps. At evaluation,
each model runs three 400-second rollouts at 30\,Hz, each of 1,000 chunks of 12 executed actions,
while an operator keeps tossing crumpled towels onto the mat. Completed folds over the three rollouts are 5
(2, 1, 2) for Wan~VAE, 7 (2, 3, 2) for \mbox{V-JEPA}~2.1, and 8 (3, 2, 3) for the coupled
model.}

\noindent\trdiff{\textbf{Before and after pretraining.} \Cref{tab:pretraining-before-after} compares
the three models trained on each benchmark alone with the same models fine-tuned after pretraining.
The two halves differ in recipe: trained alone, each model follows \Cref{tab:training-settings} (on
RoboCasa, 30,000 steps of 128 windows), whereas fine-tuning \newdiff{adds color-jitter augmentation
and} uses 256 windows per step and relative actions on RoboTwin and 21,700 steps on LIBERO. Pretraining
raises every model on every benchmark and \newdiff{brings the two single spaces closer:
\mbox{V-JEPA}~2.1's lead in RoboTwin's randomized scenes narrows from 19.5 to 5.3 points, and on
RoboCasa, LIBERO-PRO, and the original LIBERO tasks Wan~VAE is now 0.3 to 1.3 points ahead.}
Trained on a benchmark alone, the coupled model improves on
\mbox{V-JEPA}~2.1 in both RoboTwin conditions and on LIBERO-Plus but falls 0.2 to 2.4 points short
of it on the original LIBERO tasks,
LIBERO-PRO, and RoboCasa; after pretraining, \newdiff{it matches \mbox{V-JEPA}~2.1 in both RoboTwin
conditions and exceeds both single spaces in the other four rows, by 0.2 to 8.3 points.}}

\begin{table}[!htbp]
  \centering\trcolor
  \caption{\textbf{Success before and after pretraining.} Success (\%) of the three models of \Cref{sec:transfer}, trained on
  each benchmark alone and fine-tuned on it after pretraining. Coupled:
  \mbox{V-JEPA}~2.1 with Wan~VAE by Feature Forcing. \newdiff{LIBERO-Plus uses the original task instructions (Appendix~\ref{app:model-training}) in both regimes.} Bold: best in each row.}
  \label{tab:pretraining-before-after}
  \tabsetup
  \setlength{\tabcolsep}{5pt}
  \begin{tabular}{@{}lcccccc@{}}
    \toprule
    & \multicolumn{3}{c}{\colgroup{Trained on the benchmark alone}}
      & \multicolumn{3}{c}{\colgroup{Pretrained, then fine-tuned}} \\
    \cmidrule(lr){2-4}\cmidrule(l){5-7}
    & Wan VAE & V-JEPA~2.1 & Coupled & Wan VAE & V-JEPA~2.1 & Coupled \\
    \midrule
    RoboTwin~2.0, clean (C2C) & 72.0 & 84.3 & 86.4 & \newdiff{85.8} & \newdiff{89.0} & \newdiff{\textbf{89.1}} \\
    RoboTwin~2.0, randomized (C2R) & 1.0 & 20.5 & 33.0 & \newdiff{61.8} & \newdiff{\textbf{67.1}} & \newdiff{67.0} \\
    LIBERO, original tasks & 94.5 & 98.0 & 97.8 & \newdiff{98.7} & 98.4 & \textbf{98.9} \\
    LIBERO-Plus & \newdiff{64.0} & \newdiff{71.2} & \newdiff{77.3} & \newdiff{77.5} & \newdiff{78.8} & \newdiff{\textbf{87.1}} \\
    LIBERO-PRO & 42.6 & 49.2 & 48.5 & \newdiff{56.6} & \newdiff{55.5} & \newdiff{\textbf{58.0}} \\
    RoboCasa\newdiff{-Panda}, 24 tasks & 30.7 & 46.8 & 44.4 & \newdiff{64.1} & \newdiff{62.8} & \newdiff{\textbf{70.0}} \\
    \bottomrule
  \end{tabular}

\end{table}

\clearpage
\section[LIBERO-Plus with the Released Instructions]{\texorpdfstring{\trdiff{LIBERO-Plus with the Released Instructions}}{LIBERO-Plus with the Released Instructions}}
\label{app:released-instructions}

\trdiff{\Cref{tab:single-space-libero-released,tab:coupling-panel-released} repeat
\Cref{tab:single-space-libero,tab:coupling-panel} with the released LIBERO-Plus instructions
(Appendix~\ref{app:model-training}) for comparison with prior results.}

\begin{table}[!htbp]
  \centering\trcolor
  \caption{\textbf{With the released instructions, representation latents also succeed more often than
  reconstruction latents.} As in \Cref{tab:single-space-libero}, with the instructions of the released
  LIBERO-Plus evaluator. Bold: best per column.}
  \label{tab:single-space-libero-released}
  \tabsetup
  \begin{tabular}{@{}llccccccccc@{}}
    \toprule
    & & \multicolumn{8}{c}{\colgroup{LIBERO-Plus, out of domain}} & \colgroup{LIBERO} \\
    \cmidrule(lr){3-10}\cmidrule(l){11-11}
    & Space & Camera & Noise & Background & Light & Robot & Layout & Language
      & Overall & Original \\
    \midrule
    \rowgroup{2}{Recon.} & Wan VAE & 21.6 & 40.6 & 16.8 & 68.0 & \textbf{48.4} & 64.7 & 70.4 & 47.6 & 94.5 \\
    & FLUX.2 AE & 28.7 & 37.9 & 21.0 & 76.8 & 32.6 & 59.4 & 74.7 & 47.1 & 95.2 \\
    \midrule
    \rowgroup{4}{Represent.} & SigLIP~2 & 24.2 & 60.8 & 77.8 & \textbf{94.0} & 29.6 & 69.6 & 83.1 & 60.5 & 97.9 \\
    & DINOv3 & \textbf{48.2} & 54.0 & 48.7 & 87.8 & 28.1 & 68.4 & 79.2 & 58.4 & 97.2 \\
    & VGGT-$\Omega$ & 45.9 & \textbf{61.5} & \textbf{78.8} & 93.5 & 31.0 & \textbf{74.0} & \textbf{84.4} & \textbf{65.2} & 97.8 \\
    & V-JEPA~2.1 & 28.5 & 59.3 & 41.6 & 90.9 & 33.0 & 71.1 & 82.3 & 57.3 & \textbf{98.0} \\
    \bottomrule
  \end{tabular}

\end{table}

\begin{table*}[!htbp]
  \centering\trcolor
  \caption{\textbf{With the released instructions, 17 of the 30 combinations also exceed both of their
  spaces by more than two points.} As in \Cref{tab:coupling-panel}, with the instructions of the released
  LIBERO-Plus evaluator.}
  \label{tab:coupling-panel-released}
  \tabsetup
  \fontsize{9}{11}\selectfont
  \setlength{\tabcolsep}{3pt}
  \begin{tabularx}{\linewidth}{@{}>{\raggedright\arraybackslash}p{1.45in}Y{0.85}Y{0.7}Y{1.35}Y{0.7}Y{0.75}Y{0.8}Y{1.2}Y{1.4}Y{1.25}@{}}
    \toprule
    & \multicolumn{8}{c}{\colgroup{LIBERO-Plus, out of domain}} & \multicolumn{1}{c}{\colgroup{LIBERO}} \\
    \cmidrule(lr){2-9}\cmidrule(l){10-10}
    Configuration & Camera & Noise & Background & Light & Robot & Layout & Language & Overall & Original \\
    \midrule
    \tabgrouprow{10}{Wan VAE ($A$) + DINOv3 ($B$)}
    Wan VAE & 21.6 & 40.6 & 16.8 & 68.0 & 48.4 & 64.7 & 70.4 & 47.6 & 94.5 \\
    DINOv3 & \textbf{48.2} & 54.0 & 48.7 & 87.8 & 28.1 & 68.4 & 79.2 & 58.4 & 97.2 \\
    REPA & 27.3 & 49.5 & 16.9 & 77.1 & 58.6 & 70.4 & 83.6 & 55.4\,{\fontsize{7.5}{9}\selectfont\textcolor[HTML]{C62828}{($-$3.0)}} & 95.5\,{\fontsize{7.5}{9}\selectfont\textcolor[HTML]{C62828}{($-$1.7)}} \\
    Feature Forcing & 18.4 & 53.2 & 26.9 & 77.1 & \textbf{67.1} & 64.6 & 85.0 & 56.3\,{\fontsize{7.5}{9}\selectfont\textcolor[HTML]{C62828}{($-$2.1)}} & \textbf{97.8}\,{\fontsize{7.5}{9}\selectfont\textcolor[HTML]{2E7D32}{(+0.6)}} \\
    Fusion & 38.9 & 65.4 & \textbf{52.6} & \textbf{94.8} & 54.1 & 72.9 & \textbf{85.3} & \textbf{65.6}\,{\fontsize{7.5}{9}\selectfont\textcolor[HTML]{2E7D32}{(+7.2)}} & 97.5\,{\fontsize{7.5}{9}\selectfont\textcolor[HTML]{2E7D32}{(+0.3)}} \\
    Joint Attention & 29.6 & \textbf{65.8} & 52.2 & 94.3 & 45.5 & 73.6 & 82.2 & 62.4\,{\fontsize{7.5}{9}\selectfont\textcolor[HTML]{2E7D32}{(+4.0)}} & 97.6\,{\fontsize{7.5}{9}\selectfont\textcolor[HTML]{2E7D32}{(+0.4)}} \\
    Multi-expert & 45.0 & 62.1 & 44.7 & 87.1 & 50.9 & \textbf{75.3} & 82.0 & 63.7\,{\fontsize{7.5}{9}\selectfont\textcolor[HTML]{2E7D32}{(+5.3)}} & 97.7\,{\fontsize{7.5}{9}\selectfont\textcolor[HTML]{2E7D32}{(+0.5)}} \\
    \midrule
    \tabgrouprow{10}{V-JEPA~2.1 ($A$) + DINOv3 ($B$)}
    V-JEPA~2.1 & 28.5 & 59.3 & 41.6 & 90.9 & 33.0 & 71.1 & 82.3 & 57.3 & 98.0 \\
    DINOv3 & 48.2 & 54.0 & 48.7 & 87.8 & 28.1 & 68.4 & 79.2 & 58.4 & 97.2 \\
    REPA & 43.3 & 77.8 & 49.9 & 96.0 & 47.9 & 73.8 & \textbf{87.6} & 67.6\,{\fontsize{7.5}{9}\selectfont\textcolor[HTML]{2E7D32}{(+9.2)}} & 97.6\,{\fontsize{7.5}{9}\selectfont\textcolor[HTML]{C62828}{($-$0.4)}} \\
    Feature Forcing & 37.7 & \textbf{80.4} & \textbf{64.5} & \textbf{96.8} & \textbf{59.4} & \textbf{76.2} & 85.2 & \textbf{70.6}\,{\fontsize{7.5}{9}\selectfont\textcolor[HTML]{2E7D32}{(+12.2)}} & 97.6\,{\fontsize{7.5}{9}\selectfont\textcolor[HTML]{C62828}{($-$0.4)}} \\
    Fusion & 41.8 & 57.3 & 42.1 & 94.4 & 36.6 & 72.8 & 84.0 & 60.7\,{\fontsize{7.5}{9}\selectfont\textcolor[HTML]{2E7D32}{(+2.3)}} & \textbf{98.5}\,{\fontsize{7.5}{9}\selectfont\textcolor[HTML]{2E7D32}{(+0.5)}} \\
    Joint Attention & \textbf{49.2} & 65.5 & 38.2 & 91.8 & 32.6 & 70.8 & 87.0 & 62.0\,{\fontsize{7.5}{9}\selectfont\textcolor[HTML]{2E7D32}{(+3.6)}} & 98.3\,{\fontsize{7.5}{9}\selectfont\textcolor[HTML]{2E7D32}{(+0.3)}} \\
    Multi-expert & 45.7 & 66.4 & 50.7 & 88.8 & 32.0 & 74.4 & 86.4 & 62.9\,{\fontsize{7.5}{9}\selectfont\textcolor[HTML]{2E7D32}{(+4.5)}} & 97.4\,{\fontsize{7.5}{9}\selectfont\textcolor[HTML]{C62828}{($-$0.6)}} \\
    \midrule
    \tabgrouprow{10}{V-JEPA~2.1 ($A$) + VGGT-$\Omega$ ($B$)}
    V-JEPA~2.1 & 28.5 & 59.3 & 41.6 & 90.9 & 33.0 & 71.1 & 82.3 & 57.3 & 98.0 \\
    VGGT-$\Omega$ & \textbf{45.9} & 61.5 & \textbf{78.8} & 93.5 & 31.0 & 74.0 & 84.4 & \textbf{65.2} & 97.8 \\
    REPA & 33.7 & \textbf{65.2} & 55.7 & 88.5 & 48.1 & 68.6 & \textbf{87.2} & 63.1\,{\fontsize{7.5}{9}\selectfont\textcolor[HTML]{C62828}{($-$2.1)}} & 97.5\,{\fontsize{7.5}{9}\selectfont\textcolor[HTML]{C62828}{($-$0.5)}} \\
    Feature Forcing & 27.8 & 61.1 & 56.8 & 85.9 & \textbf{50.5} & 62.8 & 78.5 & 59.5\,{\fontsize{7.5}{9}\selectfont\textcolor[HTML]{C62828}{($-$5.7)}} & 97.4\,{\fontsize{7.5}{9}\selectfont\textcolor[HTML]{C62828}{($-$0.6)}} \\
    Fusion & 43.5 & 64.3 & 53.2 & 94.8 & 35.5 & \textbf{76.6} & 85.4 & 63.9\,{\fontsize{7.5}{9}\selectfont\textcolor[HTML]{C62828}{($-$1.3)}} & \textbf{99.0}\,{\fontsize{7.5}{9}\selectfont\textcolor[HTML]{2E7D32}{(+1.0)}} \\
    Joint Attention & 43.4 & 64.1 & 56.1 & \textbf{95.0} & 30.5 & 71.3 & 79.6 & 61.7\,{\fontsize{7.5}{9}\selectfont\textcolor[HTML]{C62828}{($-$3.5)}} & 98.0\,{\fontsize{7.5}{9}\selectfont(0.0)} \\
    Multi-expert & 43.3 & 62.4 & 62.3 & 92.9 & 33.5 & 71.5 & 84.4 & 63.1\,{\fontsize{7.5}{9}\selectfont\textcolor[HTML]{C62828}{($-$2.1)}} & 98.5\,{\fontsize{7.5}{9}\selectfont\textcolor[HTML]{2E7D32}{(+0.5)}} \\
    \bottomrule
  \end{tabularx}

\end{table*}

\begin{table*}[!htbp]
  \ContinuedFloat
  \centering\trcolor
  \caption[]{\textbf{With the released instructions, 17 of the 30 combinations also exceed both of their
  spaces by more than two points} (continued).}
  \tabsetup
  \fontsize{9}{11}\selectfont
  \setlength{\tabcolsep}{3pt}
  \begin{tabularx}{\linewidth}{@{}>{\raggedright\arraybackslash}p{1.45in}Y{0.85}Y{0.7}Y{1.35}Y{0.7}Y{0.75}Y{0.8}Y{1.2}Y{1.4}Y{1.25}@{}}
    \toprule
    & \multicolumn{8}{c}{\colgroup{LIBERO-Plus, out of domain}} & \multicolumn{1}{c}{\colgroup{LIBERO}} \\
    \cmidrule(lr){2-9}\cmidrule(l){10-10}
    Configuration & Camera & Noise & Background & Light & Robot & Layout & Language & Overall & Original \\
    \midrule
    \tabgrouprow{10}{Wan VAE ($A$) + VGGT-$\Omega$ ($B$)}
    Wan VAE & 21.6 & 40.6 & 16.8 & 68.0 & 48.4 & 64.7 & 70.4 & 47.6 & 94.5 \\
    VGGT-$\Omega$ & \textbf{45.9} & 61.5 & \textbf{78.8} & \textbf{93.5} & 31.0 & 74.0 & 84.4 & 65.2 & 97.8 \\
    REPA & 15.8 & 41.7 & 15.1 & 82.9 & 50.8 & 60.7 & 79.6 & 49.5\,{\fontsize{7.5}{9}\selectfont\textcolor[HTML]{C62828}{($-$15.7)}} & 94.8\,{\fontsize{7.5}{9}\selectfont\textcolor[HTML]{C62828}{($-$3.0)}} \\
    Feature Forcing & 12.6 & 42.0 & 24.1 & 70.8 & \textbf{57.1} & 65.5 & 79.4 & 50.3\,{\fontsize{7.5}{9}\selectfont\textcolor[HTML]{C62828}{($-$14.9)}} & 97.7\,{\fontsize{7.5}{9}\selectfont\textcolor[HTML]{C62828}{($-$0.1)}} \\
    Fusion & 37.3 & 63.8 & 59.6 & 87.5 & 55.9 & \textbf{74.5} & 85.4 & 65.5\,{\fontsize{7.5}{9}\selectfont\textcolor[HTML]{2E7D32}{(+0.3)}} & \textbf{98.4}\,{\fontsize{7.5}{9}\selectfont\textcolor[HTML]{2E7D32}{(+0.6)}} \\
    Joint Attention & 44.2 & \textbf{67.0} & 68.4 & 92.3 & 55.0 & 71.5 & \textbf{85.8} & \textbf{68.1}\,{\fontsize{7.5}{9}\selectfont\textcolor[HTML]{2E7D32}{(+2.9)}} & 98.1\,{\fontsize{7.5}{9}\selectfont\textcolor[HTML]{2E7D32}{(+0.3)}} \\
    Multi-expert & 37.6 & 61.3 & 47.1 & 84.6 & 51.1 & 72.7 & 81.5 & 61.9\,{\fontsize{7.5}{9}\selectfont\textcolor[HTML]{C62828}{($-$3.3)}} & 97.9\,{\fontsize{7.5}{9}\selectfont\textcolor[HTML]{2E7D32}{(+0.1)}} \\
    \midrule
    \tabgrouprow{10}{Wan VAE ($A$) + V-JEPA~2.1 ($B$)}
    Wan VAE & 21.6 & 40.6 & 16.8 & 68.0 & 48.4 & 64.7 & 70.4 & 47.6 & 94.5 \\
    V-JEPA~2.1 & 28.5 & 59.3 & 41.6 & 90.9 & 33.0 & 71.1 & 82.3 & 57.3 & 98.0 \\
    REPA & 24.6 & 37.2 & 13.9 & 68.8 & 49.4 & 59.6 & 69.4 & 46.5\,{\fontsize{7.5}{9}\selectfont\textcolor[HTML]{C62828}{($-$10.8)}} & 95.1\,{\fontsize{7.5}{9}\selectfont\textcolor[HTML]{C62828}{($-$2.9)}} \\
    REPA, swapped & 33.0 & 69.8 & 61.6 & 95.4 & \textbf{57.7} & \textbf{75.1} & 84.6 & 67.2\,{\fontsize{7.5}{9}\selectfont\textcolor[HTML]{2E7D32}{(+9.9)}} & 98.1\,{\fontsize{7.5}{9}\selectfont\textcolor[HTML]{2E7D32}{(+0.1)}} \\
    Feature Forcing, swapped & 33.8 & \textbf{71.4} & \textbf{67.0} & \textbf{95.8} & \textbf{57.7} & \textbf{75.1} & 84.5 & \textbf{68.2}\,{\fontsize{7.5}{9}\selectfont\textcolor[HTML]{2E7D32}{(+10.9)}} & 97.8\,{\fontsize{7.5}{9}\selectfont\textcolor[HTML]{C62828}{($-$0.2)}} \\
    Fusion & \textbf{39.5} & 64.9 & 42.6 & 92.4 & 56.5 & 73.7 & 83.0 & 64.4\,{\fontsize{7.5}{9}\selectfont\textcolor[HTML]{2E7D32}{(+7.1)}} & 97.3\,{\fontsize{7.5}{9}\selectfont\textcolor[HTML]{C62828}{($-$0.7)}} \\
    Joint Attention & 38.2 & 64.9 & 51.8 & 90.9 & 49.5 & 72.9 & 84.1 & 64.0\,{\fontsize{7.5}{9}\selectfont\textcolor[HTML]{2E7D32}{(+6.7)}} & \textbf{98.2}\,{\fontsize{7.5}{9}\selectfont\textcolor[HTML]{2E7D32}{(+0.2)}} \\
    Multi-expert & 29.5 & 62.3 & 42.0 & 91.6 & 50.5 & 72.2 & \textbf{85.3} & 61.4\,{\fontsize{7.5}{9}\selectfont\textcolor[HTML]{2E7D32}{(+4.1)}} & 98.0\,{\fontsize{7.5}{9}\selectfont(0.0)} \\
    Multi-expert, swapped & 36.8 & 61.6 & 43.5 & 88.7 & 51.9 & 70.2 & 84.4 & 62.1\,{\fontsize{7.5}{9}\selectfont\textcolor[HTML]{2E7D32}{(+4.8)}} & 97.3\,{\fontsize{7.5}{9}\selectfont\textcolor[HTML]{C62828}{($-$0.7)}} \\
    \midrule
    \tabgrouprow{10}{Wan VAE ($A$) + SigLIP~2 ($B$)}
    Wan VAE & 21.6 & 40.6 & 16.8 & 68.0 & 48.4 & 64.7 & 70.4 & 47.6 & 94.5 \\
    SigLIP~2 & \textbf{24.2} & 60.8 & \textbf{77.8} & \textbf{94.0} & 29.6 & \textbf{69.6} & \textbf{83.1} & 60.5 & \textbf{97.9} \\
    Fusion & 22.8 & \textbf{64.1} & 59.4 & 88.0 & \textbf{49.9} & 66.7 & 82.8 & \textbf{60.8}\,{\fontsize{7.5}{9}\selectfont\textcolor[HTML]{2E7D32}{(+0.3)}} & 97.7\,{\fontsize{7.5}{9}\selectfont\textcolor[HTML]{C62828}{($-$0.2)}} \\
    \midrule
    \tabgrouprow{10}{V-JEPA~2.1 ($A$) + SigLIP~2 ($B$)}
    V-JEPA~2.1 & 28.5 & 59.3 & 41.6 & 90.9 & 33.0 & 71.1 & 82.3 & 57.3 & 98.0 \\
    SigLIP~2 & 24.2 & 60.8 & \textbf{77.8} & \textbf{94.0} & 29.6 & 69.6 & 83.1 & 60.5 & 97.9 \\
    Fusion & \textbf{37.3} & \textbf{66.5} & 64.8 & 93.3 & \textbf{36.8} & \textbf{75.1} & \textbf{87.0} & \textbf{64.6}\,{\fontsize{7.5}{9}\selectfont\textcolor[HTML]{2E7D32}{(+4.1)}} & \textbf{98.3}\,{\fontsize{7.5}{9}\selectfont\textcolor[HTML]{2E7D32}{(+0.3)}} \\
    \midrule
    \tabgrouprow{10}{DINOv3 ($A$) + SigLIP~2 ($B$)}
    DINOv3 & \textbf{48.2} & 54.0 & 48.7 & 87.8 & 28.1 & 68.4 & 79.2 & 58.4 & 97.2 \\
    SigLIP~2 & 24.2 & 60.8 & \textbf{77.8} & 94.0 & 29.6 & 69.6 & 83.1 & 60.5 & \textbf{97.9} \\
    Fusion & 48.0 & \textbf{66.8} & 62.1 & \textbf{94.3} & \textbf{41.6} & \textbf{71.9} & \textbf{87.4} & \textbf{66.5}\,{\fontsize{7.5}{9}\selectfont\textcolor[HTML]{2E7D32}{(+6.0)}} & 97.6\,{\fontsize{7.5}{9}\selectfont\textcolor[HTML]{C62828}{($-$0.3)}} \\
    \bottomrule
  \end{tabularx}

\end{table*}

\end{document}